\documentclass[3p,authoryear]{elsarticle}

\usepackage{amssymb}
\usepackage{amsmath}

\usepackage{booktabs}
\usepackage{tabularx}
\usepackage{graphicx}
\usepackage{xcolor}

\usepackage{microtype}
\usepackage{array}
\usepackage{ragged2e}
\newcolumntype{Y}{>{\RaggedRight\arraybackslash}X}
\usepackage{threeparttable}
\usepackage{makecell}

\usepackage[section]{placeins}

\usepackage{etoolbox}
\pretocmd{\subsection}{\FloatBarrier}{}{}

\usepackage{float}
\usepackage[T1]{fontenc}
\usepackage{lmodern}
\usepackage{hyphenat}
\usepackage{subcaption}
\usepackage{pdflscape}
\usepackage{url}
\usepackage{xurl}
\AtBeginEnvironment{thebibliography}{\sloppy\raggedright}

\newif\ifmarkup
\markupfalse
\newcommand{\rev}[1]{\ifmarkup\textcolor{blue}{#1}\else#1\fi}

\journal{ISPRS Journal of Photogrammetry and Remote Sensing}

\makeatletter
\def\ps@pprintTitle{%
  \let\@oddhead\@empty \let\@evenhead\@empty
  \def\@oddfoot{\parbox[t]{\textwidth}{\footnotesize\raggedright Accepted manuscript. Accepted for publication in \emph{ISPRS Journal of Photogrammetry and Remote Sensing}. \copyright~2026. This manuscript version is made available under the CC-BY-NC-ND 4.0 license \url{https://creativecommons.org/licenses/by-nc-nd/4.0/}}}%
  \let\@evenfoot\@oddfoot}
\makeatother

\begin{document}

\begin{frontmatter}

\title{High-resolution terrain mapping from global elevation products using geospatial foundation model embeddings}

\author[aff1]{Jimin Hwang}
\author[aff1]{Hunsoo Song\corref{cor1}}
\ead{hunsoo.song@cbnu.ac.kr}
\cortext[cor1]{Corresponding author}

\affiliation[aff1]{organization={School of Civil Engineering, Chungbuk National University},
            city={Cheongju},
            postcode={28644},
            country={Republic of Korea}}

\begin{abstract}
Widely available global elevation products such as Copernicus DEM GLO-30 provide broad coverage, but often retain digital surface model (DSM)-like biases over vegetation and built structures, limiting their use as bare-earth digital terrain models (DTMs). This study tests whether geospatial foundation model embeddings can serve as transferable auxiliary context for refining such products, and whether their utility depends on fusion design. Using released AlphaEarth embeddings as the evaluated foundation model representation, we formulate GLO-30-to-terrain refinement as residual learning across 113 areas of interest in the conterminous United States, with a 10\,m bare-earth DTM from the U.S. Geological Survey 3D Elevation Program (3DEP) as reference. We compare AlphaEarth with conventional Sentinel-1/2 composites under an AOI-level random split and a Leave-One-Ecoregion-Out (LOEO) geographic transfer protocol, using three matched fusion designs: naive early concatenation, dual-branch bottleneck concatenation, and DualBranch-FiLM, a DEM-centric feature-wise linear modulation architecture that conditions the elevation pathway with auxiliary features. Under DualBranch-FiLM, AlphaEarth reduces random-split RMSE from 2.35\,m with Sentinel-1/2 to 1.95\,m and lowers LOEO macro-averaged RMSE from 3.14\,m to 2.61\,m. The same configuration also yields the lowest terrain-derivative errors, indicating that elevation improvements are accompanied by better topographic fidelity. Stratified analyses show that improvements are concentrated in dense-canopy, impervious, and steep-slope regimes, where DSM-like biases are expected to be strongest. These results suggest that AlphaEarth embeddings can support scalable DSM-to-DTM refinement when integrated through a DEM-centric modulation architecture; whether similar benefits extend to other foundation model embeddings remains to be tested.
\end{abstract}


\end{frontmatter}

\section{Introduction}
\label{sec:introduction}

High-resolution, terrain-accurate digital terrain models (DTMs), representing bare-earth elevation with non-terrain features such as vegetation canopy and buildings removed, underpin a wide range of environmental and sustainability applications, including hydrologic and flood modeling \citep{saksena2015_dem_flood,jung2015_floodplain_dem}, landslide hazard assessment \citep{reichenbach2018_landslide_susceptibility_review,brock2020_dem_quality_landslide_susceptibility}, ecosystem monitoring \citep{moore1991_digital_terrain_modelling_review}, and infrastructure planning \citep{gomes_pereira1999_laser_dtm_road_planning}.
However, DTMs at meter- to decameter-scale resolution are not consistently available with broad geographic coverage.
In practice, the most reliable DTMs are typically produced from airborne light detection and ranging (LiDAR) surveys followed by ground-filtering workflows \citep{meng2010_ground_filtering_review,sithole2004_filter_comparison}.
Yet, these acquisitions are resource-intensive and expensive, resulting in spatially sparse and uneven coverage \citep{sugarbaker2014_3dep_circular1399}.
This mismatch between the resolution and terrain fidelity required by many applications and the practical availability of such data limits large-area environmental analyses and operational decision-making.

In contrast, global elevation products, often distributed under the umbrella term ``digital elevation model'' (DEM), provide broad and relatively consistent geographic coverage \citep{rodriguez2006_srtm_perf}.
In this usage, the term DEM is often used as a broad product label and does not necessarily indicate whether the elevation surface represents bare-earth terrain or includes above-ground features.
However, over vegetated and built environments, many widely used global DEMs behave more like digital surface models (DSMs), which represent the upper surface including vegetation canopy and built structures rather than only bare-earth terrain, thereby introducing a positive bias relative to bare-earth terrain \citep{simard2024_radar_dem_evaluation,hawker2022_fabdem}.
Moreover, these products are commonly provided at tens-of-meters grid spacing (e.g., $30\,\mathrm{m}$), which can be restrictive for applications that require fine-scale bare-earth topographic detail \citep{copdem_producthandbook_i5}.
Consequently, there is a practical need to refine globally available DSM-like elevation products into higher-resolution, terrain-consistent DTMs.

This refinement task combines several aspects of terrain recovery: removing non-terrain features such as vegetation and buildings (i.e., ground filtering) \citep{meng2010_ground_filtering_review,sithole2004_filter_comparison}, reducing systematic vertical biases in existing elevation products (i.e., DEM correction) \citep{okolie2023_dem_correction}, and enhancing spatial resolution (i.e., super-resolution) \citep{demiray2021_dsrgan}.
Although existing filtering, DEM-correction, and super-resolution approaches all improve elevation products, they have typically addressed different aspects of the problem. Classical filtering focuses on separating terrain from above-ground objects in dense observations; DEM correction reduces vertical biases or systematic artifacts in existing elevation products; and super-resolution focuses on recovering finer spatial detail. In coarse DSM-like global products, however, canopy and building effects can be mixed within grid cells, so the task requires both reducing surface-related vertical biases and recovering finer terrain structure.
As reviewed in Section~\ref{subsec:rw_terrain_recovery}, recent terrain-recovery studies increasingly use learning-based models and auxiliary geospatial information to address these limitations.
A common strategy is to fuse elevation data with Earth observation imagery, such as Sentinel-1 synthetic aperture radar (SAR) and Sentinel-2 optical composites, which provide land-cover and built-structure cues \citep{frantz2021_building_height_s1s2,perez2022_veg_height_s2,yao2024_terrain_icesat2_s1s2}.
However, sensor-native imagery is subject to nuisance variability---including acquisition geometry, seasonality, and atmospheric conditions---which can compromise robustness across heterogeneous regions \citep{yin2022_siac}.
This motivates exploring more abstract auxiliary representations.

One promising source of such context is geospatial foundation models, which learn compact embeddings via large-scale pretraining on multi-sensor, multi-temporal observations \citep{janowicz2025_geofm}. These embeddings may provide cues about vegetation and built environments while being less sensitive to sensor-specific nuisance factors than raw imagery \citep{brown2025_alphaearth_foundations}. Yet, for terrain modeling, it remains unclear (i) whether embedding-based auxiliary context improves DSM-to-DTM refinement relative to conventional imagery-based inputs; (ii) whether such improvements hold under explicit geographic and environmental domain shifts; (iii) under which terrain and land-cover regimes these benefits are most pronounced; and (iv) how such high-dimensional auxiliary context can be effectively integrated into elevation refinement networks.

In this work, we evaluate pretrained Earth-observation representations ---AlphaEarth (AE) embeddings \citep{brown2025_alphaearth_foundations}--- as auxiliary context for DSM-to-DTM refinement. Using Copernicus DEM GLO-30 ($30\,\mathrm{m}$ grid spacing) as a globally available DSM-like input and a $10\,\mathrm{m}$ bare-earth terrain reference from the U.S. Geological Survey (USGS) 3D Elevation Program (3DEP) as target, we conduct a large-scale evaluation across the conterminous United States (CONUS). We compare AlphaEarth embeddings against conventional Sentinel-1/2 auxiliary inputs not only in held-out AOIs but also under explicit geographic transfer across diverse ecoregions. We further test whether the value of foundation model representations depends on how they are fused with elevation data, and whether their gains are concentrated in terrain and land-cover regimes where DSM-like bias is physically expected to be strongest. An overview of the data sources, the terrain-recovery models, the experimental design, and the main findings is shown in Fig.~\ref{fig:framework}.

The main contributions of this study are as follows:
\begin{itemize}
    \item We provide a controlled CONUS-scale evaluation showing that the released AlphaEarth embeddings improve DSM-to-DTM refinement more consistently than sensor-native Sentinel-1/2 composites under both held-out AOIs and ecoregion-level geographic transfer.
    \item We show that the utility of high-dimensional foundation model embeddings is fusion-dependent: a geometry-preserving DEM-centric design is substantially more effective than naive early concatenation.
    \item Additionally, we identify the terrain and land-cover regimes in which embedding-based context yields the largest gains, providing interpretable evidence for when and where foundation model auxiliaries are most beneficial.
\end{itemize}

{
\begin{landscape}
\begin{figure}[p]
    \centering
    \includegraphics[width=\linewidth,keepaspectratio]{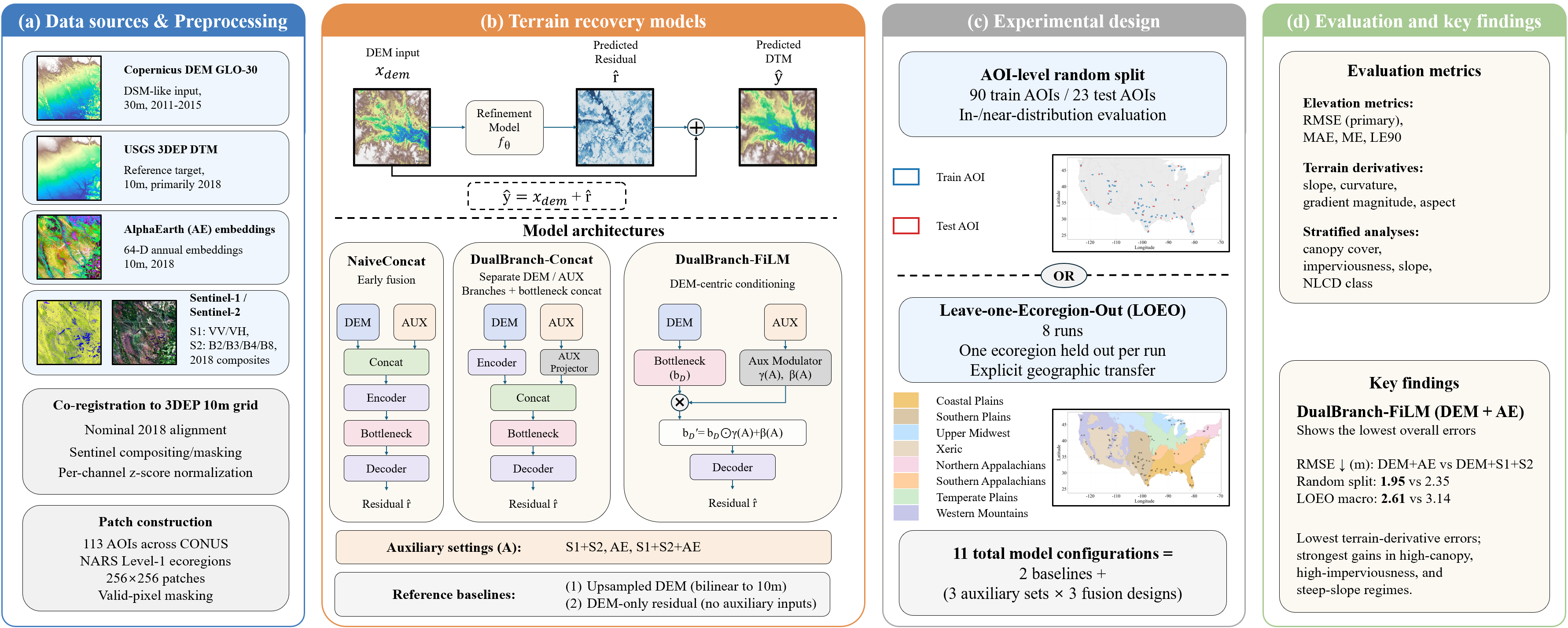}
\caption{Overview of the experimental framework for DSM-to-DTM refinement with auxiliary context. (a)~Copernicus DEM GLO-30 is used as the DSM-like input, USGS 3DEP DTM as the $10\,\mathrm{m}$ terrain reference, and AlphaEarth embeddings and Sentinel-1/2 composites as auxiliary context. All layers are co-registered to the 3DEP $10\,\mathrm{m}$ grid and tiled into $256\times256$ patches over 113 CONUS AOIs. (b)~Terrain-recovery models predict a residual $\hat{r}$ that is added to the input DEM, $\hat{y}=x_{\mathrm{dem}}+\hat{r}$, using NaiveConcat, DualBranch-Concat, or the DEM-centric DualBranch-FiLM. (c)~The evaluation uses an AOI-level random split and a leave-one-ecoregion-out (LOEO) protocol across National Aquatic Resource Surveys (NARS) Level-1 ecoregions. (d)~Performance is assessed using elevation-error metrics, terrain-derivative metrics, and stratified analyses; the main findings summarize the overall advantage of DualBranch-FiLM with AlphaEarth and the regimes where the largest gains occur.}
\label{fig:framework}
\end{figure}
\end{landscape}
}

\section{Related work}
\label{sec:related_work}

This section surveys three research areas that inform our approach: existing methods for terrain recovery from surface-model-like elevation products, geospatial foundation models and their downstream applications, and multi-modal fusion strategies for elevation refinement.

\subsection{Terrain recovery from DSM-like elevation products: filtering, correction, and super-resolution}
\label{subsec:rw_terrain_recovery}

Recovering high-resolution bare-earth terrain from DSM-like global elevation products lies at the intersection of three related but distinct research lines: ground filtering, DEM correction, and DEM super-resolution. Ground filtering aims to separate terrain from above-ground objects in LiDAR point clouds or high-resolution DSMs; DEM correction seeks to reduce systematic elevation biases in existing elevation products; and DEM super-resolution or downscaling aims to recover finer gridded topographic detail. The task considered in this study involves all three aspects, because the input is a coarse, globally available DSM-like elevation product, whereas the desired output is a higher-resolution, terrain-consistent DTM.

Classical ground filtering has been extensively studied for airborne LiDAR point clouds and high-resolution DSMs. Representative approaches include slope-based filtering \citep{vosselman2000_slope_based_filter}, progressive morphological filtering \citep{zhang2003_progressive_morphological_filter}, progressive TIN densification \citep{axelsson2000_tin_densification}, improved morphological and cloth-simulation filters \citep{pingel2013_improved_morphological_filter,zhang2016_cloth_simulation_filter}, and segment-, scan-line-, or object-based variants \citep{wang2016_scanline_groundfilter,song2023_objectbased_groundfilter}. More recently, data-driven ground filtering has also been explored through large annotated ALS benchmarks and learning-based DTM extraction models \citep{qin2021_opengf,le2022_als2dtm}. Despite these methodological differences, most ground-filtering methods rely on dense three-dimensional observations in which local height discontinuities, object boundaries, multiple returns, or sufficient ground samples remain observable \citep{meng2010_ground_filtering_review,sithole2004_filter_comparison}. In low-resolution global DSM-like products, however, terrain, canopy, and built structures can be spatially aggregated within coarse grid cells, so the point-level measurements and object-boundary cues used by many filters are often no longer directly available~\citep{meng2010_ground_filtering_review,sithole2004_filter_comparison,hawker2022_fabdem}. Therefore, coarse-resolution DSM-to-DTM refinement is better viewed as a more under-constrained terrain-recovery problem than a straightforward extension of conventional ground filtering.

A second line of work has focused on correcting existing global or regional DEM products. Such methods reduce elevation errors caused by vegetation, buildings, radar penetration, geolocation differences, or other systematic artifacts using ancillary predictors, statistical models, machine learning, or external elevation observations. Examples include global DEM correction products such as MERIT DEM \citep{yamazaki2017_merit_dem}, neural-network-based correction of SRTM for coastal applications \citep{kulp2018_coastaldem}, and FABDEM, which removes forest and building artifacts from the Copernicus DEM using a machine-learning pipeline trained with ICESat-2 and ancillary data \citep{hawker2022_fabdem}. Regional machine-learning correction studies have also used land-cover, terrain, and urban-structure predictors to reduce vertical errors in medium-resolution DEMs such as Copernicus GLO-30 and AW3D \citep{okolie2023_dem_correction}. These studies demonstrate that vertical biases in existing DEM products can be substantially reduced. However, they generally produce corrected DEMs at the native or near-native grid spacing of the input product, rather than a finer-resolution DTM. Thus, DEM correction mainly addresses the vertical-bias component of terrain recovery, while leaving the spatial-detail component to downscaling or super-resolution methods.

A third line of work has addressed DEM super-resolution or downscaling, where the objective is to reduce grid spacing and recover finer topographic detail. Traditional approaches rely on resampling or interpolation methods, including bilinear, bicubic, spline-based, inverse-distance, or geostatistical interpolation \citep{chaplot2006_dem_interpolation}. More recent learning-based methods use CNNs, GANs, transformers, or image-guided architectures to reconstruct high-resolution DEMs from lower-resolution inputs \citep{demiray2021_dsrgan,zhang2022_terrain_feature_aware_dem_sr,zheng2023_dem_sr_transformer,paul2023_image_guided_dem_sr}. These methods can sharpen gridded topographic detail, but many are trained on synthetically degraded high-resolution DEM/DTM data or focus on spatial reconstruction of elevation rasters, rather than explicitly separating bare-earth terrain from vegetation and building surfaces. Consequently, DEM super-resolution alone does not necessarily remove positive surface biases in DSM-like global products.

Recent learning-based DSM-to-DTM and related elevation-estimation studies have begun to bridge these lines of work by formulating terrain or height recovery as image-to-image or auxiliary-guided prediction. For example, encoder--decoder networks have been used for DSM-to-DTM conversion in complex urban and mountainous scenes \citep{bittner2023_dsm2dtm}. In related height- and terrain-estimation tasks, Sentinel-1 SAR, Sentinel-2 optical imagery, and ICESat-2 altimetry have been used to provide cues about buildings, vegetation, and terrain conditions \citep{frantz2021_building_height_s1s2,perez2022_veg_height_s2,yao2024_terrain_icesat2_s1s2}. However, these auxiliary variables are usually sensor-native observations or task-specific ancillary layers, and can remain sensitive to acquisition geometry, seasonality, atmospheric effects, cloud and shadow masking, and site-specific preprocessing choices \citep{kou2020_pda_season_domain_adaptation,yin2022_siac}. This motivates the use of more abstract auxiliary representations that may encode land-cover, vegetation, built-environment, and terrain-related context while being less directly tied to the nuisance variability of individual sensor observations.

Overall, existing filtering, correction, and super-resolution methods provide important foundations for terrain recovery from DSM-like products. However, the auxiliary information used in terrain-oriented elevation refinement has largely consisted of sensor-native observations, altimetry samples, or task-specific ancillary variables. What remains less examined is whether pretrained geospatial foundation model embeddings can serve as transferable auxiliary context for DSM-to-DTM refinement, particularly in comparison with conventional sensor-native inputs. This gap motivates our evaluation of AlphaEarth embeddings and Sentinel-1/2 auxiliary composites under matched fusion architectures and explicit geographic transfer protocols.

\subsection{Geospatial foundation models}
\label{subsec:rw_geofm}

Geospatial foundation models learn compact, transferable representations from large-scale, multi-sensor, and multi-temporal Earth observation data through self-supervised pretraining \citep{janowicz2025_geofm,huo2025_rs_foundation_survey}. By encoding semantic and structural regularities across diverse acquisition conditions, such models produce spatially explicit embedding vectors that can serve as general-purpose input features for a variety of downstream tasks. A growing number of foundation models target Earth observation, including masked autoencoder approaches for multispectral and temporal satellite imagery \citep{cong2022_satmae,szwarcman2024_prithvi_eo2,reed2023_scalemae,hong2024_spectralgpt}, vision transformer architectures for multi-modal remote sensing \citep{guo2024_skysense}, and embedding field models for global mapping from sparse labels \citep{brown2025_alphaearth_foundations}.

For downstream applications, pretrained geospatial foundation models and their representations have shown promise across label-efficient Earth-observation mapping tasks \citep{jakubik2023_prithvi,tseng2023_presto}. However, their use in terrain-oriented regression tasks---specifically, for refining elevation products---remains largely unexplored. This gap is particularly relevant for DSM-to-DTM refinement, where auxiliary information must provide context about vegetation, built environments, and terrain conditions while remaining transferable across heterogeneous geographic settings.

The present study addresses this gap by evaluating AlphaEarth embeddings \citep{brown2025_alphaearth_foundations} as auxiliary context for DSM-to-DTM refinement. We focus on AlphaEarth because it provides globally available, analysis-ready annual embeddings at $10\,\mathrm{m}$ resolution through Google Earth Engine. In this setting, the embeddings are treated as spatially dense contextual features supplied alongside the elevation input, enabling a controlled comparison with conventional Sentinel-1/2 auxiliary composites under matched terrain-refinement settings. Because these pretrained representations are high-dimensional and differ substantially from sensor-native observations, their integration with elevation-focused networks is further considered in the following section.

\subsection{Multi-modal fusion for elevation refinement}
\label{subsec:rw_fusion}

Integrating auxiliary information with elevation data has been shown to improve terrain reconstruction accuracy \citep{ruizlendinez2023_dl4dem_review}. In remote sensing, multi-modal fusion is commonly implemented through input-level stacking, feature-level fusion, or multi-branch architectures, depending on whether modalities are treated as directly complementary observations or as contextual information for a primary signal \citep{audebert2018beyond,li2022deep,pan2025vision}. For elevation refinement, this distinction is important because the DEM provides the primary geometric signal, whereas auxiliary imagery or embeddings provide contextual cues about land cover, vegetation, and built structures.

The simplest fusion strategy is early, input-level concatenation, in which the DEM and auxiliary channels are stacked and processed by a shared encoder \citep{audebert2018beyond,li2022deep}. This design is straightforward and commonly used as a baseline, but it requires the same encoder to learn both terrain geometry and auxiliary-context interpretation. This can become less effective when the auxiliary input is high-dimensional or semantically heterogeneous, as is often the case for pretrained foundation-model embeddings whose channels represent latent contextual features rather than sensor-native spectral or backscatter bands \citep{janowicz2025_geofm,brown2025_alphaearth_foundations}.

A second strategy is feature-level or multi-branch fusion, in which the elevation and auxiliary inputs are processed through modality-specific pathways and merged at an intermediate representation level \citep{audebert2018beyond,li2022deep,pan2025vision}. These pathways may range from full modality-specific encoders to lightweight projection blocks that align auxiliary features with the spatial resolution and channel dimension of the primary representation. In our setting, this family of designs motivates a dual-branch bottleneck-concatenation control that preserves a DEM-centered feature pathway while introducing auxiliary information at the bottleneck. This control helps separate the effect of using modality-specific branches from the effect of the particular fusion operator.

A third strategy treats the auxiliary modality as conditional context rather than as a feature stream to be directly merged with the DEM. Feature-wise linear modulation (FiLM) and related conditioning mechanisms allow a secondary input to modulate the features of a primary pathway through learned scale and shift parameters \citep{devries2017_modulating_early_visual,perez2018_film}. This formulation is well aligned with our terrain-refinement setting, where the DEM should remain the primary geometric pathway and auxiliary embeddings should condition, rather than replace, the terrain representation.

Together, these three fusion families motivate the three matched architectures evaluated in this study: NaiveConcat as an early-fusion baseline, DualBranch-Concat as a non-modulatory feature-level fusion control with an auxiliary projection block, and DualBranch-FiLM as a DEM-centric conditional-modulation design. Their detailed implementations are described in Section~\ref{subsec:fusion_architectures}.

\section{Study area, datasets, and experimental design}
\label{sec:study_data_design}

This section describes the study area, datasets, and experimental design used in our DSM-to-DTM refinement experiments. We first summarize the elevation products and auxiliary sources, then detail preprocessing to co-register all layers to the 3DEP $10\,\mathrm{m}$ grid and construct validity-masked patches. We finally define evaluation protocols and metrics for both AOI-level random splits and leave-one-ecoregion-out (LOEO) generalization tests. Table~\ref{tab:setting_overview} summarizes the elevation products and auxiliary context layers used in the experiments.

\subsection{Study region and AOI selection}
\label{subsec:study_region_aoi}

Our study domain is the conterminous United States (CONUS). Within this domain, we assembled a set of 113 areas of interest (AOIs) as analysis units for patch construction, training, and evaluation. The AOI set was constructed to support paired comparisons between representation-centric auxiliary context (AlphaEarth embeddings) and sensor-native auxiliary context (Sentinel-1/2 composites) under a common DSM-like elevation input, terrain reference, model backbone, and evaluation protocol.

We selected 2018 as the nominal alignment and AOI-selection year as a practical compromise among three considerations: temporal proximity to the primary 2011--2015 TanDEM-X acquisition period underlying Copernicus DEM GLO-30, common availability of Sentinel-1/2 composites and AlphaEarth annual embeddings, and broad 3DEP LiDAR source metadata coverage across CONUS during this period. Starting from 3DEP spatial metadata records associated with this nominal year, we used the corresponding source-project coverage areas as the initial AOI sampling frame. We then screened these coverage areas to exclude locations outside the CONUS analysis domain, areas likely affected by persistent snow or ice, and substantial overlaps among project coverages.

Within the screened 3DEP project coverage areas, AOIs were placed as square regions of approximately $1{,}000\,\mathrm{km}^2$ whenever feasible. For sufficiently large project coverage areas, two spatially separated AOIs were placed to improve geographic coverage; when the target square could not be placed, the available project coverage area was retained. Placement used a fixed random seed and did not condition on land-cover, slope, or urban-fraction information used in later stratified analyses. This procedure yielded 113 AOIs. For supervision, we clipped the Google Earth Engine \texttt{USGS/3DEP/10m} seamless terrain raster to each AOI and used it as the $10\,\mathrm{m}$ DTM reference. Any local differences in 3DEP source timing or processing are therefore part of the common reference raster and are shared across all model configurations evaluated within each AOI. Further details on AOI generation and 3DEP metadata are provided in \ref{app:3dep_provenance}.

\begin{landscape}
\begin{figure}[p]
    \centering
    \includegraphics[width=\linewidth,keepaspectratio]{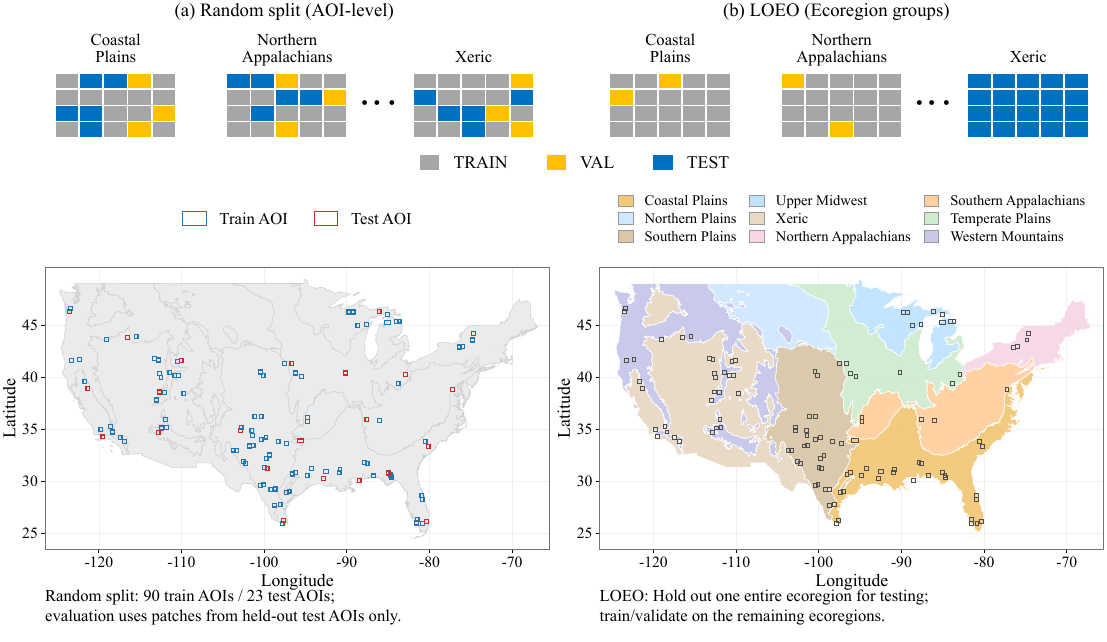}
    \caption{Study regions and evaluation protocols. (a) AOI-level random split across CONUS (train/test AOIs). (b) Ecoregion-based spatial holdout (LOEO) using eight NARS Level-1 ecoregion groups, with one group held out for testing per run. The random split evaluates in-/near-distribution performance on a fixed held-out AOI test set (enabling paired and stratified analyses), while the LOEO protocol evaluates explicit geographic transferability by isolating an entire ecoregion during training. (Map lines delineate study areas and do not necessarily depict accepted national boundaries.)}
    \label{fig:protocol_maps}
\end{figure}
\end{landscape}

To support explicit geographic generalization tests, we group AOIs by NARS (National Aquatic Resource Surveys) Level-1 ecoregions \citep{epa_nars_ecoregions_page,omernik1987_ecoregions_conus,omernik_griffith2014_ecoregions_framework}. The resulting AOIs span eight of the nine CONUS NARS Level-1 ecoregion groups (Table~\ref{tab:methods_aoi_ecoregion_counts}). For the Leave-One-Ecoregion-Out (LOEO) protocol, one entire ecoregion group is held out per run, and models are trained on the remaining groups (Section~\ref{subsec:exp_eval}). The Northern Plains ecoregion is excluded because no AOIs within it satisfy the multi-sensor availability and masking criteria. Fig.~\ref{fig:protocol_maps} visualizes the spatial distribution of AOIs and the evaluation protocols, and Table~\ref{tab:methods_aoi_ecoregion_counts} reports AOI counts by ecoregion and random-split assignment.

{\begin{table*}[!htb]

\caption{Data sources used in the DSM (digital surface model)-to-DTM (digital terrain model) refinement experiments. All layers are co-registered and resampled to the USGS 3DEP 10\,m DTM grid. We use 2018 as the nominal alignment year for 3DEP DTM supervision, AlphaEarth embeddings, and Sentinel composites.}
\label{tab:setting_overview}
\small
\setlength{\tabcolsep}{3pt}
\renewcommand{\arraystretch}{1.10}

\begin{threeparttable}
\centering

\begin{tabularx}{\textwidth}{Y Y c Y c}
\toprule
\multicolumn{5}{c}{\textbf{(a) Elevation products}}\\
\midrule
\textbf{Product} & \textbf{Role} & \textbf{Grid} & \textbf{Acquisition} & \textbf{Time} \\
\midrule
\makecell[l]{Copernicus DEM\\GLO-30} &
Input (DSM-like) &
30\,m &
\makecell[l]{TanDEM-X InSAR\\DSM\tnote{a}} &
2011--2015\tnote{a} \\

\makecell[l]{USGS 3DEP\\DTM} &
Target (DTM) &
10\,m &
\makecell[l]{Airborne LiDAR\\bare-earth DTM} &
2018\tnote{b} \\
\bottomrule
\end{tabularx}

\vspace{6pt}

\begin{tabularx}{\textwidth}{Y Y c}
\toprule
\multicolumn{3}{c}{\textbf{(b) Auxiliary context layers}}\\
\midrule
\textbf{Source} & \textbf{Inputs} & \textbf{Year used} \\
\midrule
AlphaEarth embeddings &
64-channel foundation model embeddings &
2018 (annual) \\

Sentinel-1 (S1) &
VV/VH C-band SAR backscatter\tnote{c} &
2018 (composite) \\

Sentinel-2 (S2) &
B2/B3/B4/B8 optical surface reflectance\tnote{d} &
2018 (composite) \\
\bottomrule
\end{tabularx}

\begin{tablenotes}[flushleft]\footnotesize
\item[a] Copernicus DEM is primarily based on TanDEM-X acquisitions during 2011--2015; earlier dates may occur due to gap filling with older DEMs.
\item[b] 2018 is used as the nominal temporal alignment and candidate-selection year. The 3DEP reference used for supervision is the GEE \texttt{USGS/3DEP/10m} seamless terrain raster clipped to each AOI and is not filtered to a single acquisition year; see \ref{app:3dep_provenance}.
\item[c] Sentinel-1 native posting/resolution depends on the selected product; in this study we build composites from 2018 acquisitions and resample to the common 10\,m working grid.
\item[d] Sentinel-2 composites are built from 2018 acquisitions; we use 10\,m bands (B2/B3/B4/B8) and resample all layers to the common 10\,m working grid.
\end{tablenotes}

\end{threeparttable}
\end{table*}
}

\begin{table}[h]
\centering
\caption{AOI counts by NARS Level-1 ecoregion group \citep{epa_nars_ecoregions_page,omernik1987_ecoregions_conus,omernik_griffith2014_ecoregions_framework} and the AOI-level random split used for in-/near-distribution evaluation. ``All'' counts sum to the total 113 AOIs.}
\label{tab:methods_aoi_ecoregion_counts}
\normalsize
\begin{tabular}{lccc}
\toprule
Ecoregion group (NARS L1) & All & \shortstack{Train\\(random split)} & \shortstack{Test\\(random split)} \\
\midrule
Coastal Plains          & 29 & 22 & 7 \\
Southern Plains         & 28 & 26 & 2 \\
Xeric                   & 19 & 14 & 5 \\
Western Mountains       & 13 & 11 & 2 \\
Upper Midwest           &  9 &  8 & 1 \\
Temperate Plains        &  6 &  3 & 3 \\
Southern Appalachians   &  5 &  3 & 2 \\
Northern Appalachians   &  4 &  3 & 1 \\
\midrule
\textbf{Total}          & \textbf{113} & \textbf{90} & \textbf{23} \\
\bottomrule
\end{tabular}
\end{table}

\subsection{Elevation products and auxiliary context}
\label{subsec:data_sources}

Throughout the paper, we refer to GLO-30 as the input DEM (DSM-like in many landscapes) and to 3DEP as the target DTM (bare-earth terrain).

\subsubsection{DSM-like elevation input}
\label{subsec:dem_input}
We use Copernicus DEM GLO-30 (GLO-30; $30\,\mathrm{m}$ grid spacing) as the globally available elevation input \citep{copernicus_dem_dataset}.
Although labeled as a ``DEM,'' GLO-30 behaves as a surface model (DSM) in vegetated and built environments, where canopy and buildings introduce a positive elevation bias relative to bare-earth terrain \citep{hawker2022_fabdem,ruizlendinez2023_dl4dem_review}.

\subsubsection{Terrain reference}
\label{subsec:dtm_target}
As reference supervision, we use the USGS 3D Elevation Program (3DEP) $10\,\mathrm{m}$ DTM product derived from airborne LiDAR and associated processing workflows \citep{sugarbaker2014_3dep_circular1399}.
The $10\,\mathrm{m}$ 3DEP grid defines the target representation and the spatial reference used to harmonize all modalities (Section~\ref{subsec:preprocess_harmonization}).

\subsubsection{Auxiliary context layers}
\label{subsec:aux_inputs}
To provide contextual cues for the DSM-to-DTM refinement, we consider three auxiliary sources:
(i) AlphaEarth annual embeddings (64 channels; nominal $10\,\mathrm{m}$) from the Google Earth Engine Satellite Embedding~V1 collection \citep{brown2025_alphaearth_foundations,gee_satellite_embedding_v1_annual};
(ii) Sentinel-1 (S1) GRD backscatter (VV/VH; IW mode) \citep{torres2012_sentinel1_mission}; and
(iii) Sentinel-2 (S2) surface reflectance (Harmonized; B2/B3/B4/B8) \citep{drusch2012_sentinel2_mission}.
\rev{A representative visualization of the AlphaEarth embedding used in this study is provided in Fig.~\ref{fig:ae_layers}.} All auxiliary layers were accessed through Google Earth Engine for the nominal 2018 alignment year; the associated preprocessing procedures are detailed in Section~\ref{subsec:preprocess_harmonization}.
These layers condition the refinement model, enabling controlled comparisons between representation-centric and sensor-native context under a common architecture and evaluation framework.

\subsection{Preprocessing and patch construction}

\label{subsec:preprocess}
\subsubsection{Temporal harmonization, compositing, and co-registration}
\label{subsec:preprocess_harmonization}

Elevation products and auxiliary modalities are not strictly coincident in time. Following the nominal alignment year defined in Section~\ref{subsec:study_region_aoi}, we constructed a common set of 2018 auxiliary inputs, consisting of AlphaEarth annual embeddings and Sentinel-1/2 annual composites. These inputs were paired with the seamless \texttt{USGS/3DEP/10m} terrain raster clipped to each AOI as the supervision target. Accordingly, the 2018 alignment should be understood as nominal temporal harmonization rather than pixel-level temporal synchronization among GLO-30, the auxiliary layers, and the 3DEP reference. Further details on the alignment-year rationale and 3DEP source metadata are provided in \ref{app:3dep_provenance}.

All layers were converted to metric units and co-registered to the USGS 3DEP $10\,\mathrm{m}$ grid (i.e., the 3DEP CRS and grid geometry), so that training and evaluation were performed in the target terrain reference frame \citep{sugarbaker2014_3dep_circular1399}. Where resampling was required, we used bilinear interpolation for continuous-valued layers. A consistent preprocessing pipeline was applied to harmonize geodetic conventions and vertical datums across sources prior to model fitting.

The Sentinel-1/2 composites were formed from 2018 acquisitions in Google Earth Engine. For Sentinel-1, we used GRD IW-mode dual-polarization VV/VH scenes and composited the GEE-provided $\sigma^0$ backscatter in dB by annual median. For Sentinel-2, we used Harmonized Level-2A surface reflectance and composited the $10\,\mathrm{m}$ B2/B3/B4/B8 bands by annual median after cloud and cloud-shadow masking with the Scene Classification Layer. AlphaEarth, as a released analysis-ready annual embedding, required no compositing. Following co-registration, each auxiliary channel was standardized to zero mean and unit variance using statistics computed over the training regions only.

\subsubsection{Patch construction and validity masking}
\label{subsec:preprocess_patches}

We tile each area of interest (AOI) into non-overlapping $256\times256$ patches (stride 256); at $10\,\mathrm{m}$ resolution, each patch spans $2.56\times2.56$\,km. Each sample comprises multisensor inputs $x$, the 3DEP target elevation $y$, and a binary mask $m$ used to ignore invalid pixels during training and evaluation.

The mask is derived from nodata/non-finite screening and applied consistently in both losses and metrics. To avoid patches dominated by missing data, we retain only those with at least 50\% valid pixels. After filtering, the AOI-level random-split protocol yields $N{=}3927$ matched patches in the fixed held-out test set for paired comparisons and stratified analyses.

\subsection{Terrain recovery model}
\label{subsec:model}

\subsubsection{Residual formulation}
\label{subsec:residual_formulation}

We formulate DSM-to-DTM refinement (i.e., recovering bare-earth terrain from a DSM-like input DEM) as residual learning:
\begin{equation}
r = y - x_{\mathrm{dem}}, \qquad \hat{r} = f_\theta(x), \qquad \hat{y} = x_{\mathrm{dem}} + \hat{r},
\label{eq:residual}
\end{equation}
where $x$ is the input tensor assembled on the common grid (Section~\ref{subsec:preprocess}). Here $r$ is the target residual between the reference DTM $y$ and the input DEM $x_{\mathrm{dem}}$; $f_\theta$ is the refinement network with trainable parameters $\theta$ (a U-Net-based encoder--decoder, Section~\ref{subsec:fusion_architectures}) that predicts the residual estimate $\hat{r}$ from the input tensor $x$; and $\hat{y}$ is the reconstructed bare-earth terrain.
Models are supervised on the residual target $r$, and performance is reported on the reconstructed terrain product $\hat{y}$.
All losses and metrics are computed only over valid pixels.

\subsubsection{Model architectures and fusion strategies}
\label{subsec:fusion_architectures}

We compare three fusion designs---NaiveConcat, DualBranch-Concat, and DualBranch-FiLM--- under matched auxiliary inputs to evaluate effective integration of high-dimensional embeddings with elevation data.

NaiveConcat is an early-fusion baseline that concatenates the DEM and auxiliary channels at the network input and predicts residuals with a standard U-Net encoder--decoder \citep{ronneberger2015_unet,ruizlendinez2023_dl4dem_review}.

DualBranch-Concat is an intermediate late-fusion control: it uses the same DEM encoder--decoder pathway as DualBranch-FiLM but fuses the DEM and auxiliary bottleneck features by channel concatenation followed by a $1{\times}1$ convolution. It serves as a non-modulatory dual-branch baseline, in which modality-specific bottleneck representations are learned separately and then integrated through a trainable feature-level projection. This design is aligned with common multi-modal remote-sensing fusion strategies based on feature-level or multi-branch fusion \citep{audebert2018beyond, li2022deep, pan2025vision}.

In contrast, DualBranch-FiLM retains the DEM encoder--decoder as the primary terrain pathway and uses the auxiliary branch as a conditional modulator at the bottleneck, rather than directly merging the two feature streams by concatenation \citep{perez2018_film,devries2017_modulating_early_visual}.
Specifically, let $b_D$ denote the DEM bottleneck feature and $A$ denote the auxiliary stack. The auxiliary branch predicts bottleneck-resolution scale and shift terms, $\gamma(A)$ and $\beta(A)$, and applies FiLM-style affine modulation to the DEM bottleneck as
\begin{equation}
b'_D = b_D \odot \gamma(A) + \beta(A),
\label{eq:film}
\end{equation}
where $\odot$ denotes element-wise multiplication and $b'_D$ is the modulated DEM bottleneck feature passed to the decoder.
Among the FiLM variants evaluated, the main analyses use a linear FiLM parameterization, $\gamma(A)=1+z_\gamma(A)$ and $\beta(A)=z_\beta(A)$, where $z_\gamma$ and $z_\beta$ are produced from pooled auxiliary features by zero-initialized $1{\times}1$ convolutional heads. Unless otherwise specified, ``DualBranch-FiLM'' refers to this linear FiLM implementation.

For all learned models, the DEM is provided as a single elevation channel. The auxiliary stacks comprise 6, 64, and 70 channels for S1+S2, AE, and S1+S2+AE, respectively. Thus, the total input information corresponds to 7, 65, and 71 channels when the DEM is included. In NaiveConcat, these channels are concatenated at the network input, whereas in the dual-branch models the DEM and auxiliary information are processed through separate branches.

To limit model capacity as a confounding factor, we designed the three fusion architectures to be comparable in size for a fixed auxiliary input stack. In the DEM+AE setting used for the main fusion ablation, NaiveConcat, DualBranch-Concat, and DualBranch-FiLM have 1.953, 1.985, and 1.960\,M parameters, respectively, and require 3.634, 3.044, and 3.038\,GFLOPs for a $256\times256$ patch.

We adopt the masked composite loss of \citet{zhang2022_terrain_feature_aware_dem_sr}, summing mean absolute error (MAE) on the elevation residual with MAE on Sobel gradient magnitudes ($\lambda_g{=}0.1$) and evaluating the loss only on valid pixels.

Writing $m$ for the per-pixel validity mask, $|m|=\sum_p m_p$ for the number of valid pixels, and $\lVert\nabla\,\cdot\,\rVert$ for the Sobel gradient magnitude, the training objective is
\begin{equation}
\mathcal{L}(\theta) = \frac{1}{|m|}\sum_p m_p\,\bigl|\hat{r}_p - r_p\bigr| \;+\; \lambda_g\,\frac{1}{|m|}\sum_p m_p\,\Bigl|\,\lVert\nabla\hat{r}\rVert_p - \lVert\nabla r\rVert_p\,\Bigr|,
\label{eq:loss}
\end{equation}
where $\hat{r}$ and $r$ are the predicted and target residuals (Eq.~\ref{eq:residual}); the first term penalizes the elevation-residual error and the second matches local terrain-feature structure via gradient magnitude ($\lambda_g{=}0.1$).

Models are optimized with Adam (learning rate $1\times10^{-4}$, batch size 4, early stopping on validation loss with patience 15 epochs). Across all configurations, input channels are standardized using per-channel z-score normalization with training-region statistics, and we use matched data partitions within each evaluation protocol, a fixed random seed for initialization and data shuffling, identical optimizer settings, and the same early-stopping criterion. These controls isolate the effects of auxiliary context and fusion design.

Additional implementation details, including architecture specifications, parameter/FLOP summaries, and FiLM-variant ablations, are provided in ~\ref{app:repro_impl}.

{

\begin{figure*}[t]
    \centering
    \includegraphics[width=\textwidth]{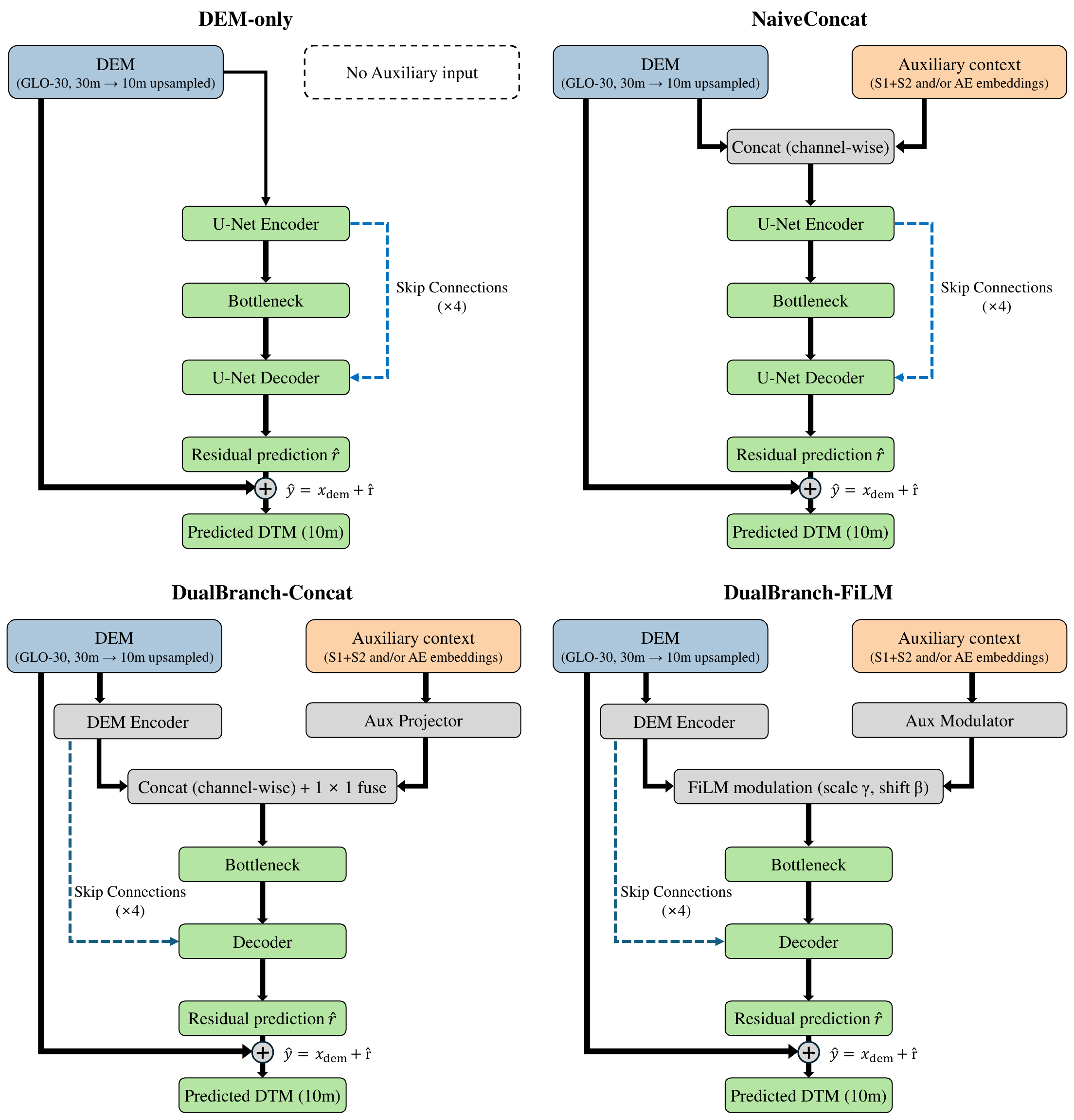}
    \caption{Conceptual comparison of the model configurations and fusion strategies used for DSM-to-DTM refinement. All learned models predict a residual $\hat{r}$ that is added to the input DEM to produce the refined $10\,\mathrm{m}$ terrain estimate, $\hat{y}=x_{\mathrm{dem}}+\hat{r}$. DEM-only provides the no-auxiliary baseline. NaiveConcat performs early fusion by stacking DEM and auxiliary channels at the input. DualBranch-Concat uses separate DEM and auxiliary branches and merges bottleneck features by concatenation followed by a $1{\times}1$ convolution. DualBranch-FiLM preserves the DEM pathway as the primary terrain stream and uses auxiliary features to condition the DEM bottleneck through FiLM-style modulation. Detailed layer specifications are provided in \ref{app:repro_impl}.}
    \label{fig:fusion_arch}
\end{figure*}

}

\subsection{Experimental design and evaluation}
\label{subsec:exp_eval}

\subsubsection{Evaluation protocols: In-distribution and spatial generalization}
To comprehensively evaluate the terrain recovery models under both familiar and unseen environmental conditions, we employ two distinct data partitioning protocols (Fig.~\ref{fig:protocol_maps}).

(i) AOI-level random split (In-/near-distribution): The 113 AOIs are randomly partitioned into a training set of 90 AOIs and a held-out test set of 23 AOIs. Because the training and testing AOIs are spatially disjoint but drawn from the same overall geographic distribution across all ecoregion groups, this protocol serves as an in-/near-distribution benchmark for evaluating baseline refinement performance.

(ii) Leave-One-Ecoregion-Out (LOEO) spatial holdout (Out-of-distribution): To rigorously assess spatial generalization under explicit geographic and environmental domain shifts, we implement an LOEO cross-validation strategy \citep{roberts2017_spatial_cv_strategies,dormann2007_spatial_autocorrelation_review}. In each iteration, all AOIs within one NARS Level-1 ecoregion group \citep{epa_nars_ecoregions_page,omernik1987_ecoregions_conus,omernik_griffith2014_ecoregions_framework} are completely held out for testing, while the models are trained on the remaining ecoregions. As noted in Section~\ref{subsec:study_region_aoi}, LOEO experiments are conducted across the eight ecoregion groups for which AOIs satisfy the multi-sensor availability criteria. (See Fig.~\ref{fig:protocol_maps} and Table~\ref{tab:methods_aoi_ecoregion_counts} for the AOI distribution and split assignments.)

\subsubsection{Model configurations and baselines}
\label{subsec:model_configurations}

To isolate the contributions of different auxiliary contexts and fusion strategies, we evaluate a total of eleven model configurations. These include two reference baselines: (i) an upsampled low-resolution baseline, representing the $30\,\mathrm{m}$ DSM simply resampled to the $10\,\mathrm{m}$ target grid, and (ii) a DSM-only residual model that learns the terrain correction without any auxiliary input. To evaluate the impact of auxiliary data, we test three input combinations: (i) Sentinel-1 and Sentinel-2 composites (S1+S2), (ii) AlphaEarth embeddings (AE), and (iii) their multi-modal fusion (S1+S2+AE). Each of these three auxiliary sets is evaluated under three deep learning fusion architectures (NaiveConcat, DualBranch-Concat, and DualBranch-FiLM; Section~\ref{subsec:fusion_architectures}), yielding nine auxiliary-driven models.

\subsubsection{Evaluation metrics and stratified analyses}
\label{subsubsec:eval_metrics}

The primary elevation-accuracy metric is the mean per-patch root-mean-square error (RMSE) in meters, computed exclusively over valid pixels (i.e., excluding masked nodata regions). Because RMSE gives greater influence to large errors, we also report MAE and empirical LE90, defined as the 90th percentile of absolute elevation error. These metrics provide complementary non-signed summaries of average absolute error and upper-tail absolute error, respectively. We additionally report signed mean error (ME) as a net vertical-bias diagnostic. Because positive and negative errors can cancel, ME is not used to rank overall accuracy. Unless otherwise noted, model comparisons and statistical tests are based on the primary RMSE metric.

To further assess the topographic fidelity of the refined surfaces, we also compute errors in terrain derivatives, including slope RMSE, curvature RMSE, Sobel gradient-magnitude MAE, and aspect angular MAE. The same local derivative operators are applied separately to the predicted surface $\hat{y}$ and the 3DEP reference $y$ on the common $10\,\mathrm{m}$ grid, and the resulting derivative fields are compared over the valid-pixel mask. Aspect errors are computed using circular angular differences to account for angular wraparound. These derivative metrics provide a complementary test of local terrain structure, which can be more sensitive to high-frequency artifacts than elevation values alone.

To diagnose where model improvements are most concentrated, we conduct paired patch-level comparisons on the fixed random-split test set. We stratify these paired error differences to characterize performance across varying environmental regimes. Specifically, we assess where the AlphaEarth embeddings yield the most distinct improvements by calculating the patch-wise mean terrain slope \citep{horn1981_hill_shading_reflectance_map}, mean tree canopy cover, mean impervious surface fraction, and the majority National Land Cover Database (NLCD) class~\citep{dewitz2021_nlcd2019_products,dewitz2024_nlcd_tree_canopy_cover_products,wickham2021_nlcd2016_accuracy}.

Ultimately, this framework is designed to quantify the value of embedding-based auxiliary context, test robustness under geographic domain shift, localize gains across terrain and land-cover regimes, and assess the impact of fusion design.

\section{Results}
\label{sec:results}

This section evaluates AlphaEarth embeddings as auxiliary context for DSM-to-DTM refinement from GLO-30 to a 10\,m 3DEP terrain reference. We first report elevation-error metrics under the AOI-level random split and the Leave-One-Ecoregion-Out (LOEO) geographic transfer protocol. We then examine terrain-derivative metrics to assess whether lower elevation errors are accompanied by improved local topographic fidelity. A supplementary comparison with FABDEM is provided under a separate 30\,m evaluation setup. We then use paired stratification analyses and representative error maps to localize where AlphaEarth gains are most concentrated, before reporting a fusion-architecture ablation.

\subsection{Overall elevation accuracy with AlphaEarth conditioning}
\label{subsec:results_rq1_effect}

Table~\ref{tab:results_protocol_rmse} summarizes the random-split and LOEO elevation-error metrics for the main baselines and DualBranch-FiLM variants. Relative to the upsampled DEM baseline (4.62\,m), DEM-only residual learning reduces RMSE to 2.46\,m (a 47\% reduction), indicating that a substantial portion of the DSM-to-DTM error can be explained and corrected using elevation information alone.

Among the auxiliary configurations, AlphaEarth embeddings provide the strongest improvement under matched DualBranch-FiLM backbones.
DualBranch-FiLM(DEM+AE) achieves a random-split RMSE of 1.95\,m, outperforming DualBranch-FiLM(DEM+S1+S2), whose RMSE is 2.35\,m, by 0.40\,m (approximately 17\%).
A paired Wilcoxon signed-rank test across the 23 held-out AOIs confirms that this reduction is statistically significant ($W^{+}{=}261$, $z{=}3.74$, $p{<}0.001$, one-sided), with DualBranch-FiLM(DEM+AE) yielding lower RMSE in 22 of 23 AOIs.

Relative to the DEM-only residual baseline (Table~\ref{tab:results_protocol_rmse}), AlphaEarth conditioning also yields a statistically significant reduction under both protocols (random split: $W^{+}{=}258$, $z{=}3.65$, $p{<}0.001$, AlphaEarth lower in 20 of 23 AOIs; LOEO: $z{=}9.09$, $p{<}0.001$, AlphaEarth lower in 110 of 113 AOIs); these correspond to RMSE reductions of approximately 21\% (random split) and 26\% (LOEO).

Notably, adding S1+S2 on top of AlphaEarth does not further reduce error in this setting: DualBranch-FiLM(DEM+S1+S2+AE) reaches an RMSE of 2.01\,m, which improves over DualBranch-FiLM(DEM+S1+S2) (2.35\,m) but does not match the DualBranch-FiLM(DEM+AE) result (1.95\,m).
This non-additivity---that appending S1+S2 does not further improve performance over AlphaEarth under the random split---is discussed in Section~\ref{subsec:discussion_rep_advantage}.

The same random-split pattern is also observed for MAE and LE90 (Table~\ref{tab:results_protocol_rmse}). DualBranch-FiLM(DEM+AE) yields the lowest values for both metrics among the listed configurations, indicating that the improvement is reflected not only in RMSE but also in average absolute error and upper-tail absolute error. ME values show that residual learning substantially reduces the strong positive bias of the upsampled DEM baseline, but ME is interpreted only as a signed bias diagnostic because opposite-signed errors can cancel.

Under LOEO, all models incur higher errors than under the random split, reflecting the difficulty of transferring across held-out environmental regimes. Nevertheless, AlphaEarth conditioning maintains a consistent advantage at the macro level: DualBranch-FiLM(DEM+AE) attains a LOEO macro RMSE of 2.61\,m, compared with 3.14\,m for DualBranch-FiLM(DEM+S1+S2), corresponding to a relative reduction of approximately 17\%. The MAE and LE90 columns of Table~\ref{tab:results_protocol_rmse} support the same overall interpretation: DEM+AE remains clearly lower than DEM+S1+S2, while DEM+S1+S2+AE is only marginally lower in macro RMSE and MAE and essentially tied in LE90. This suggests that Sentinel-1/2 can provide region-dependent complementary cues under geographic transfer, but does not yield a uniformly additive benefit over AlphaEarth conditioning.

{

\begin{table}[ht]
\centering
\caption{Elevation-error metrics (m) for the main baselines and DualBranch-FiLM auxiliary configurations under the random split and LOEO.
Random-split metrics are computed over the fixed held-out AOI test set ($N{=}3927$ patches).
LOEO results are reported as macro mean $\pm$ sample standard deviation across eight held-out ecoregions.
Bold indicates the best (lowest) value within each panel for RMSE, MAE, and LE90.}
\label{tab:results_protocol_rmse}
\footnotesize
\setlength{\tabcolsep}{4pt}
\resizebox{\textwidth}{!}{%
{\renewcommand{\arraystretch}{1.08}%
\begin{tabular}{lcccc}
\toprule
\multicolumn{5}{l}{\textit{Random split ($N{=}3927$)}} \\
\midrule
Model & RMSE & MAE & ME & LE90 \\
\midrule
Upsampled DEM baseline & 4.617 & 3.575 & 2.614 & 7.317 \\
DEM-only residual & 2.456 & 1.898 & 0.030 & 3.860 \\
DualBranch-FiLM(DEM+S1+S2) & 2.348 & 1.804 & $-$0.253 & 3.727 \\
DualBranch-FiLM(DEM+AE) & \textbf{1.952} & \textbf{1.445} & 0.231 & \textbf{3.112} \\
DualBranch-FiLM(DEM+S1+S2+AE) & 2.012 & 1.497 & 0.238 & 3.208 \\
\midrule
\multicolumn{5}{l}{\textit{LOEO macro mean $\pm$ sample std (8 holdouts)}} \\
\midrule
Model & RMSE & MAE & ME & LE90 \\
\midrule
Upsampled DEM baseline & 5.703 $\pm$ 2.786 & 4.491 $\pm$ 2.402 & 3.498 $\pm$ 2.796 & 8.919 $\pm$ 4.460 \\
DEM-only residual & 3.529 $\pm$ 1.627 & 2.764 $\pm$ 1.273 & 0.828 $\pm$ 1.224 & 5.523 $\pm$ 2.767 \\
DualBranch-FiLM(DEM+S1+S2) & 3.140 $\pm$ 1.403 & 2.413 $\pm$ 1.085 & 0.357 $\pm$ 0.793 & 4.917 $\pm$ 2.378 \\
DualBranch-FiLM(DEM+AE) & 2.608 $\pm$ 1.220 & 1.982 $\pm$ 0.956 & 0.524 $\pm$ 1.000 & \textbf{4.061 $\pm$ 2.024} \\
DualBranch-FiLM(DEM+S1+S2+AE) & \textbf{2.593 $\pm$ 1.180} & \textbf{1.952 $\pm$ 0.920} & 0.328 $\pm$ 0.865 & 4.069 $\pm$ 1.942 \\
\bottomrule
\end{tabular}}}
\par\smallskip
{\footnotesize\RaggedRight
Note: ME is signed (prediction minus reference) and is not used for ranking, because positive and negative errors can offset one another.\par}
\end{table}

}

\subsection{Ecoregion-level geographic transfer under LOEO}
\label{subsec:results_rq2_transfer}

Table~\ref{tab:results_loeo_holdout_rmse} disaggregates the LOEO RMSE results by held-out ecoregion. Overall, the learned refinement models improve over the upsampled DEM baseline, while the auxiliary-conditioned variants generally improve over the DEM-only residual model. Within the DualBranch-FiLM configurations, DEM+AE achieves lower RMSE than DEM+S1+S2 in 7 out of 8 holdouts; Northern Appalachians is the only exception, where DEM+S1+S2 attains lower RMSE. Although DEM+AE and DEM+S1+S2+AE have nearly identical macro-mean RMSE, their per-holdout rankings differ. DEM+S1+S2+AE attains the lowest RMSE among the DualBranch-FiLM auxiliary configurations in 4 out of 8 holdouts, suggesting that Sentinel-1/2 can provide region-dependent complementary cues when combined with AlphaEarth, even though this benefit is not uniform across ecoregions.

{

\begin{table}[ht]
\centering
\caption{LOEO per-holdout RMSE (m) for the main baselines and DualBranch-FiLM auxiliary configurations, with the number of held-out test patches ($N$) in each ecoregion.
Bold indicates the best (lowest) value within each held-out ecoregion.
The \emph{Average} row reports the unweighted macro mean RMSE across the eight holdouts.
Per-holdout MAE, ME, and LE90 are provided in Table~\ref{tab:app_loeo_extended_metrics}.}
\label{tab:results_loeo_holdout_rmse}
\footnotesize
\setlength{\tabcolsep}{4pt}
\resizebox{\textwidth}{!}{%
{\renewcommand{\arraystretch}{1.08}%
\begin{tabular}{l r c c c c c}
\toprule
Held-out ecoregion (LOEO) & \shortstack{Test\\patches ($N$)} & \shortstack{Upsampled\\DEM baseline} & \shortstack{DEM-only\\residual} & \shortstack{DualBranch-FiLM\\(DEM+S1+S2)} & \shortstack{DualBranch-FiLM\\(DEM+AE)} & \shortstack{DualBranch-FiLM\\(DEM+S1+S2+AE)} \\
\midrule
Coastal Plains & 4,595 & 6.27 & 3.69 & 2.88 & \textbf{2.37} & 2.46 \\
Northern Appalachians & 792 & 8.63 & 3.86 & \textbf{3.17} & 3.42 & 3.41 \\
Southern Appalachians & 900 & 8.87 & 4.92 & 4.62 & 3.50 & \textbf{3.35} \\
Southern Plains & 4,688 & 1.38 & 1.59 & 1.29 & 0.95 & \textbf{0.83} \\
Temperate Plains & 1,040 & 3.24 & 1.63 & 1.56 & \textbf{1.18} & 1.27 \\
Upper Midwest & 1,648 & 7.19 & 3.12 & 3.28 & 2.43 & \textbf{2.33} \\
Western Mountains & 2,329 & 6.98 & 6.46 & 5.48 & 4.63 & \textbf{4.48} \\
Xeric & 3,266 & 3.08 & 2.96 & 2.84 & \textbf{2.38} & 2.63 \\
\midrule
Average & --- & 5.70 & 3.53 & 3.14 & 2.61 & 2.59 \\
\bottomrule
\end{tabular}}}
\end{table}

}

{

\begin{figure*}[t]
  \centering
  \includegraphics[width=\textwidth]{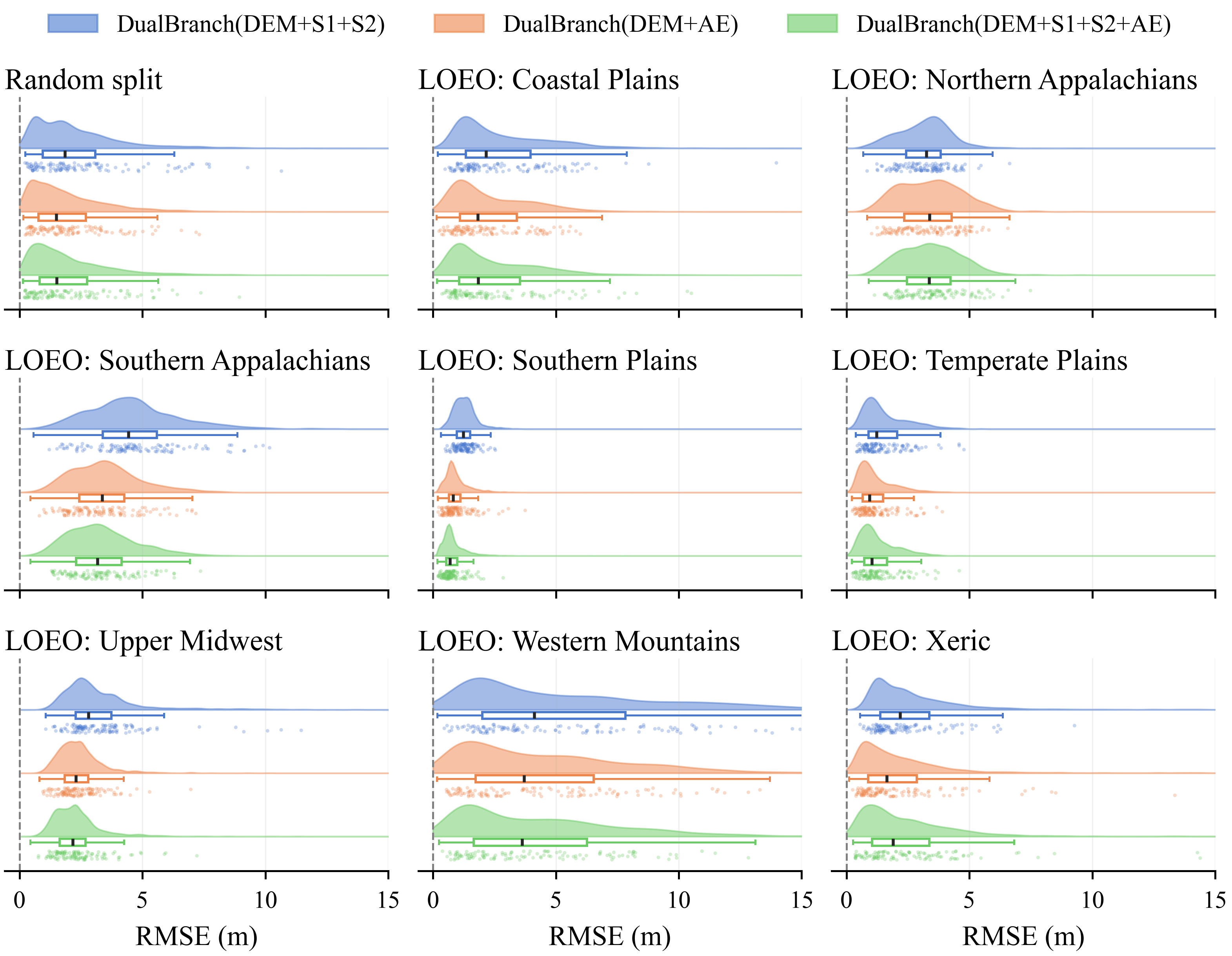}
  \caption{Per-patch RMSE distributions for the three DualBranch-FiLM auxiliary configurations (DEM+S1+S2, DEM+AE, and DEM+S1+S2+AE) under the random split and each LOEO held-out ecoregion. The figure focuses on auxiliary-source differences within the main DualBranch-FiLM architecture, rather than on all baseline and fusion configurations. Each configuration is shown as a raincloud: a half-violin kernel-density estimate (top), a box marking the median and interquartile range (whiskers at $1.5\times$IQR), and jittered per-patch samples (bottom). Lower RMSE is better.}
  \label{fig:loeo_patch_rmse_dist}
\end{figure*}

}

Fig.~\ref{fig:loeo_patch_rmse_dist} complements the ecoregion-level RMSE summaries by comparing per-patch RMSE distributions for the three DualBranch-FiLM auxiliary configurations. Across most held-out ecoregions, AlphaEarth conditioning shifts the per-patch RMSE distribution toward lower errors relative to S1+S2, with lower central errors and fewer high-error patches. The clearest shift occurs in Southern Appalachians, where AlphaEarth lowers the median per-patch RMSE from 4.5 to 3.4\,m. Western Mountains has the broadest and highest-error distribution across configurations, consistent with large and spatially heterogeneous residuals in this terrain regime. Northern Appalachians shows a different pattern, with S1+S2 yielding a slightly lower mean RMSE and a lighter upper tail than AlphaEarth under full ecoregion holdout.

Because Northern Appalachians is the only LOEO holdout where S1+S2 outperforms AE, and Western Mountains is the highest-error holdout, we further examined these two regions using a within-region leave-one-AOI-out analysis. Unlike LOEO, which excludes the entire target ecoregion from training, this analysis holds out one AOI at a time while training on the remaining AOIs from the same ecoregion. It therefore tests whether the AlphaEarth-versus-S1+S2 relationship changes when the model is exposed to regionally similar training examples. Under this within-region setting, the Northern Appalachians exception observed in LOEO is not repeated: AlphaEarth attains lower RMSE than S1+S2 in all four AOI holdouts, reducing the macro mean from 3.09 to 2.80\,m (Table~\ref{tab:app_within_region_na}). In Western Mountains, AlphaEarth also remains favorable, attaining lower RMSE in 11 of 13 AOI holdouts and reducing the macro mean from 5.05 to 4.34\,m (Table~\ref{tab:app_within_region_wm}).

Together, these results indicate that AlphaEarth embeddings provide useful transferable context under full ecoregion holdout, but their benefit can be strengthened when training includes near-distribution examples from the target region. In other words, AlphaEarth improves geographic transfer relative to Sentinel-1/2 alone in most held-out ecoregions, while still benefiting from regional training coverage that better captures the target area's terrain, land-cover, and residual-error patterns.

\ref{app:within_region_cv} and Fig.~\ref{fig:ecoregion_distributions} provide additional ecoregion-level context by comparing slope, tree canopy cover, and per-patch RMSE distributions for the DualBranch-FiLM(DEM+AE) model under LOEO.

\subsection{Derivative-based topographic fidelity}
\label{subsec:results_terrain_derivatives}

We next evaluate whether these elevation-accuracy improvements are accompanied by improved local terrain geometry, using slope RMSE, curvature RMSE, Sobel gradient-magnitude MAE, and aspect angular MAE. Table~\ref{tab:results_terrain_deriv_main} summarizes these terrain-derivative errors for the main baselines and DualBranch-FiLM auxiliary configurations; the complete derivative-metric results for all model configurations are reported in Table~\ref{tab:app_terrain_deriv_A3}. DualBranch-FiLM(DEM+AE) achieves the lowest derivative error across all four metrics under both the random-split and LOEO protocols. Although the differences in slope and curvature are modest, the advantage of AlphaEarth conditioning is more evident for gradient magnitude and aspect. In both evaluation protocols, DEM+AE reduces gradient-magnitude MAE relative to DEM-only residual learning and Sentinel-1/2 conditioning, and it also yields the lowest aspect angular MAE among the evaluated configurations. These results indicate that the AlphaEarth-conditioned improvements are not limited to lower elevation errors; they are also accompanied by better agreement in local terrain geometry.

{

\begin{table*}[!b]
\centering
\caption{Terrain-derivative errors for the main baselines and DualBranch-FiLM auxiliary configurations under the random split and LOEO. Metrics compare derivative fields computed separately from the predicted and reference terrain surfaces on the common $10\,\mathrm{m}$ grid. Random-split metrics are computed over the fixed held-out AOI test set ($N{=}3927$ patches). LOEO results are reported as macro mean $\pm$ sample standard deviation across eight held-out ecoregions. Bold indicates the best (lowest) value within each panel. Full derivative results for all evaluated configurations are provided in Table~\ref{tab:app_terrain_deriv_A3}.}
\label{tab:results_terrain_deriv_main}
{\scriptsize
\setlength{\tabcolsep}{3pt}
\renewcommand{\arraystretch}{1.08}
\begin{tabular}{p{0.46\textwidth}cccc}
\toprule
\multicolumn{5}{l}{\textit{Random split ($N{=}3927$)}} \\
\midrule
Model & Slope RMSE & Curv. RMSE & Grad. MAE & Aspect MAE \\
\midrule
Upsampled DEM baseline & 0.153 & 0.0288 & 3.62 & 0.952 \\
DEM-only residual & 0.135 & 0.0274 & 2.72 & 0.887 \\
DualBranch-FiLM(DEM+S1+S2) & 0.134 & 0.0270 & 2.73 & 0.874 \\
DualBranch-FiLM(DEM+AE) & \textbf{0.131} & \textbf{0.0264} & \textbf{2.53} & \textbf{0.843} \\
DualBranch-FiLM(DEM+S1+S2+AE) & 0.132 & 0.0266 & 2.55 & 0.852 \\
\midrule
\multicolumn{5}{l}{\textit{LOEO macro mean $\pm$ sample std (8 holdouts)}} \\
\midrule
Model & Slope RMSE & Curv. RMSE & Grad. MAE & Aspect MAE \\
\midrule
Upsampled DEM baseline & 0.166 $\pm$ 0.085 & 0.0311 $\pm$ 0.0174 & 4.23 $\pm$ 1.66 & 0.847 $\pm$ 0.284 \\
DEM-only residual & 0.151 $\pm$ 0.101 & 0.0319 $\pm$ 0.0241 & 3.65 $\pm$ 2.45 & 0.813 $\pm$ 0.249 \\
DualBranch-FiLM(DEM+S1+S2) & 0.146 $\pm$ 0.093 & 0.0291 $\pm$ 0.0184 & 3.28 $\pm$ 1.75 & 0.761 $\pm$ 0.274 \\
DualBranch-FiLM(DEM+AE) & \textbf{0.141 $\pm$ 0.092} & \textbf{0.0281 $\pm$ 0.0183} & \textbf{3.00 $\pm$ 1.59} & \textbf{0.718 $\pm$ 0.278} \\
DualBranch-FiLM(DEM+S1+S2+AE) & 0.142 $\pm$ 0.093 & 0.0286 $\pm$ 0.0184 & 3.08 $\pm$ 1.61 & 0.733 $\pm$ 0.281 \\
\bottomrule
\end{tabular}
}
\end{table*}

}

\subsection{Contextual comparison with FABDEM}
\label{subsec:results_fabdem}
As FABDEM \citep{hawker2022_fabdem} is the most widely used global terrain-corrected product, we provide a supplementary comparison to contextualize the practical relevance of the proposed approach. Because FABDEM is distributed at $30\,\mathrm{m}$, this comparison uses a separate 30\,m common-pixel protocol that differs from the primary 10\,m evaluation. Under this protocol, DualBranch-FiLM(DEM+AE) attains a lower RMSE than FABDEM in every held-out ecoregion, with a LOEO macro-average RMSE of 2.78\,m versus 3.69\,m (Table~\ref{tab:fabdem_loeo_30m}). We note that this is not a controlled head-to-head benchmark---our model is supervised on CONUS 3DEP data, whereas FABDEM is a global product---but the comparison indicates that embedding-guided refinement can achieve terrain accuracy competitive with or exceeding established global baselines within the study domain.

{
\begin{table}[!htb]
\centering
\caption{Contextual comparison with FABDEM under a 30\,m common-pixel LOEO evaluation.
Values are RMSE (m) aggregated over pixels that are commonly valid across methods within each held-out ecoregion.
Bold indicates the lowest RMSE within each held-out ecoregion.
The \emph{Average} row reports the unweighted macro mean RMSE across the eight holdouts.
Because this protocol differs from the primary 10\,m per-patch LOEO evaluation, results are intended as context.}
\label{tab:fabdem_loeo_30m}
\footnotesize
\setlength{\tabcolsep}{6pt}
\renewcommand{\arraystretch}{1.1}
\begin{tabular}{l c c c}
\toprule
Held-out ecoregion & \makecell{DualBranch-FiLM\\(DEM+AE)} & FABDEM & \makecell{GLO-30\\baseline} \\
\midrule
Coastal Plains & \textbf{2.51} & 3.49 & 6.70 \\
Northern Appalachians & \textbf{3.46} & 3.76 & 8.92 \\
Southern Appalachians & \textbf{3.62} & 5.03 & 9.45 \\
Southern Plains & \textbf{1.01} & 1.37 & 1.47 \\
Temperate Plains & \textbf{1.22} & 1.80 & 3.72 \\
Upper Midwest & \textbf{2.52} & 3.35 & 7.72 \\
Western Mountains & \textbf{5.30} & 6.59 & 7.61 \\
Xeric & \textbf{2.61} & 4.10 & 3.41 \\
\midrule
Average & 2.78 & 3.69 & 6.13 \\
\bottomrule
\end{tabular}
\end{table}
}

\subsection{Effects of AlphaEarth conditioning in stratified analyses and qualitative comparisons}
\label{subsec:results_rq3_conditions}

Using the primary 10\,m patch-level evaluation, Figs.~\ref{fig:drmse_slope_canopy_imperv} and \ref{fig:drmse_slope_canopy_imperv_2} reveal where the AlphaEarth advantage is most concentrated, based on stratified paired patch-level RMSE differences on the random-split test set.
We report $\Delta\mathrm{RMSE} = \mathrm{RMSE}_{\mathrm{DEM+S1+S2}} - \mathrm{RMSE}_{\mathrm{DEM+AE}}$ within the DualBranch-FiLM family; positive values therefore indicate lower error when conditioning on AlphaEarth rather than Sentinel-1/2 composites.

Across most strata, $\Delta\mathrm{RMSE}$ is positive, and the largest gains emerge in regimes associated with greater terrain and surface complexity.
In particular, improvements increase with slope (reaching the largest mean difference in the 20$^\circ$+ bin) and with tree canopy cover (largest in the 75--100\% bin), and they remain elevated in higher-imperviousness bins.
The NLCD stratification is consistent with these patterns, showing stronger gains in several forest and developed classes relative to low-structure regimes.

{
\begin{figure*}[p]
\centering
\includegraphics[width=0.92\textwidth]{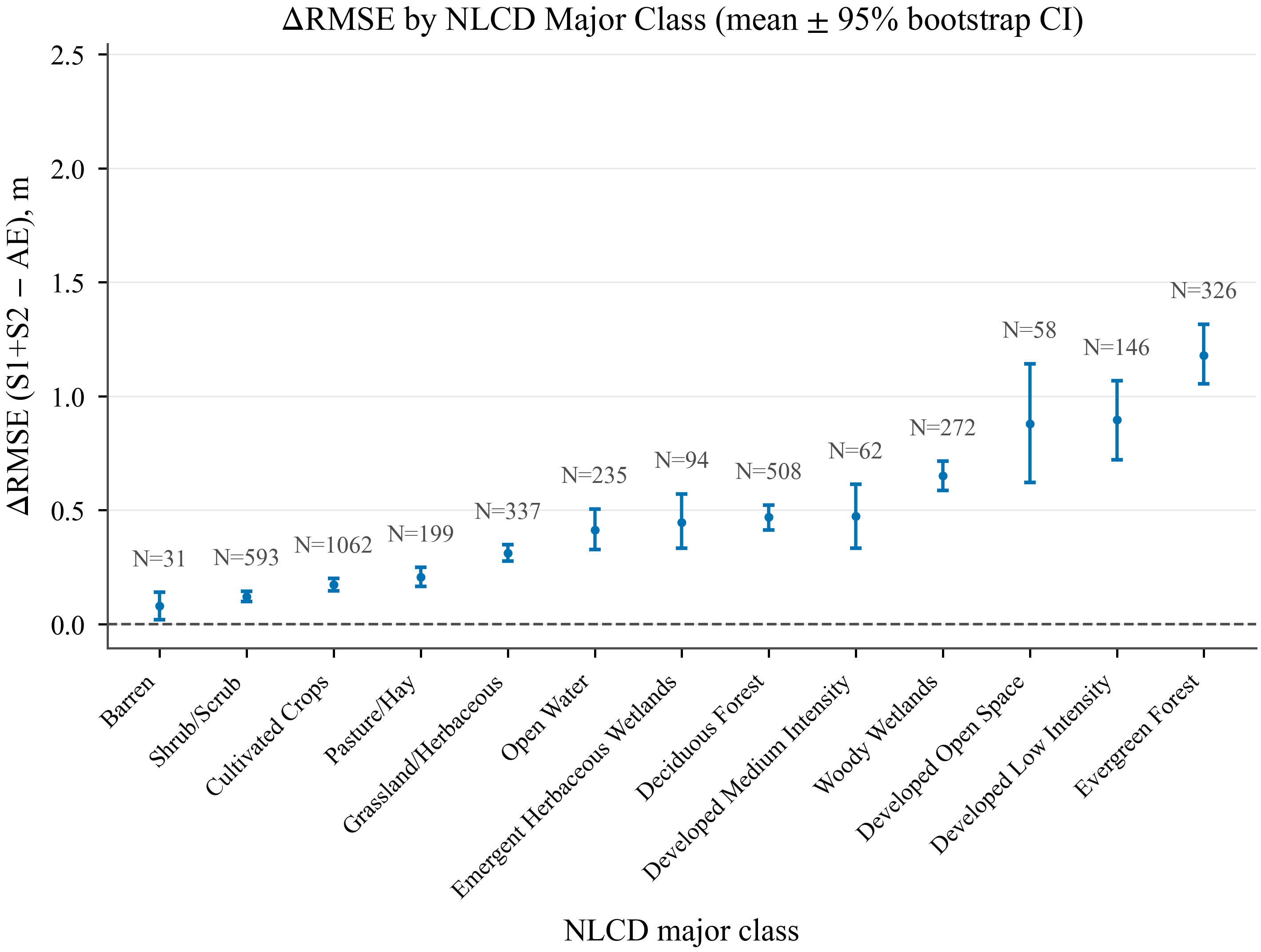}
\par\vspace{6pt}
\includegraphics[width=0.92\textwidth]{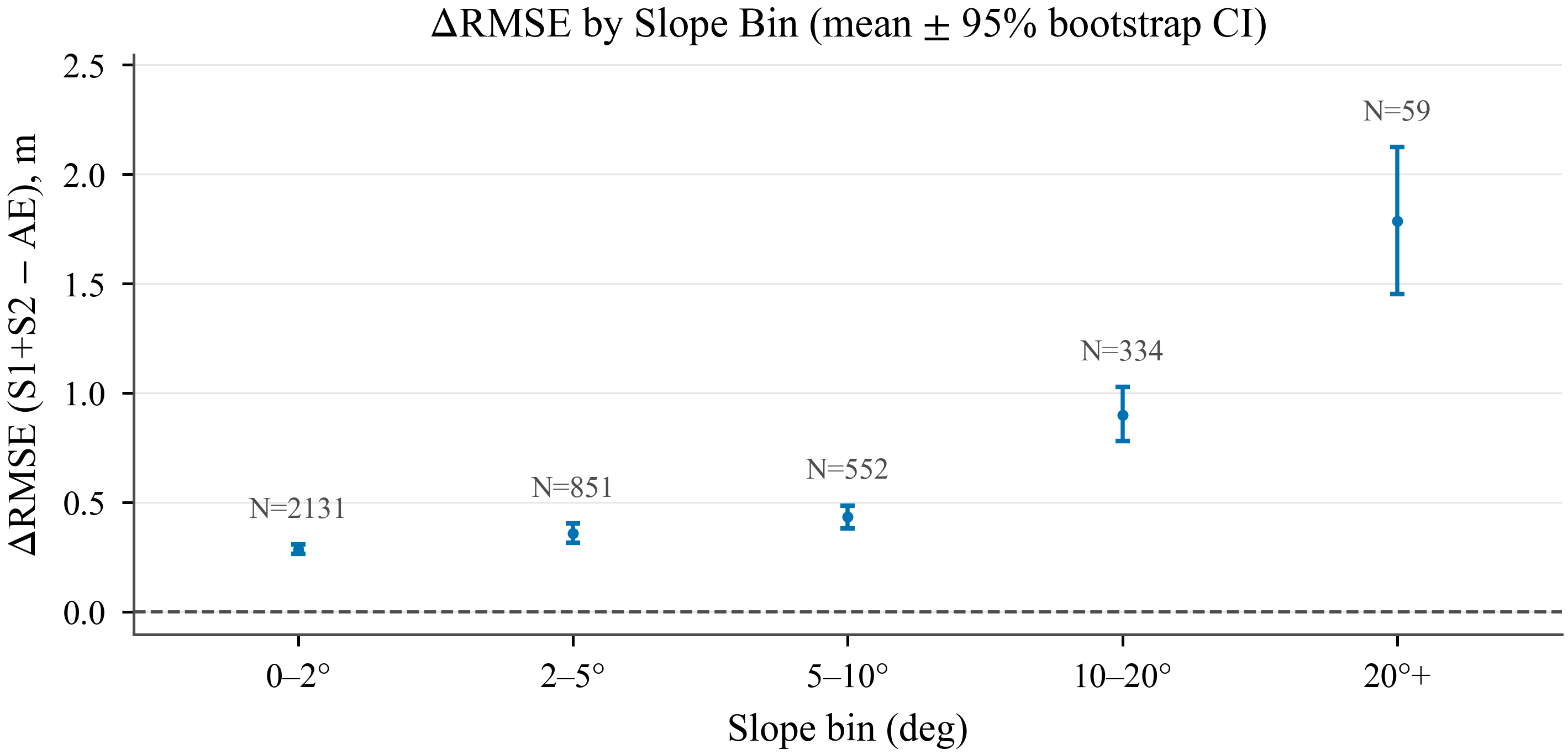}
\caption{Paired conditional improvements on the random split test set (1/2), reported as
$\Delta\mathrm{RMSE}=\mathrm{RMSE}_{\mathrm{S1+S2}}-\mathrm{RMSE}_{\mathrm{AE}}$ (m) within \textit{DualBranch-FiLM} on identical patches (both variants include DEM as inputs; we omit DEM in the shorthand notation to match the figure).
Positive values indicate lower error with AlphaEarth conditioning.
(top) NLCD major land-cover classes (all major classes present in the evaluation set).
(bottom) Slope bins.
Dots indicate group-wise means, error bars denote 95\% bootstrap intervals over patches within each group, and labels report the number of patches ($N$) per group.
(Continued in Fig.~\ref{fig:drmse_slope_canopy_imperv_2}.)}
\label{fig:drmse_slope_canopy_imperv}
\end{figure*}
}

{
\begin{figure*}[p]
\centering
\includegraphics[width=0.92\textwidth]{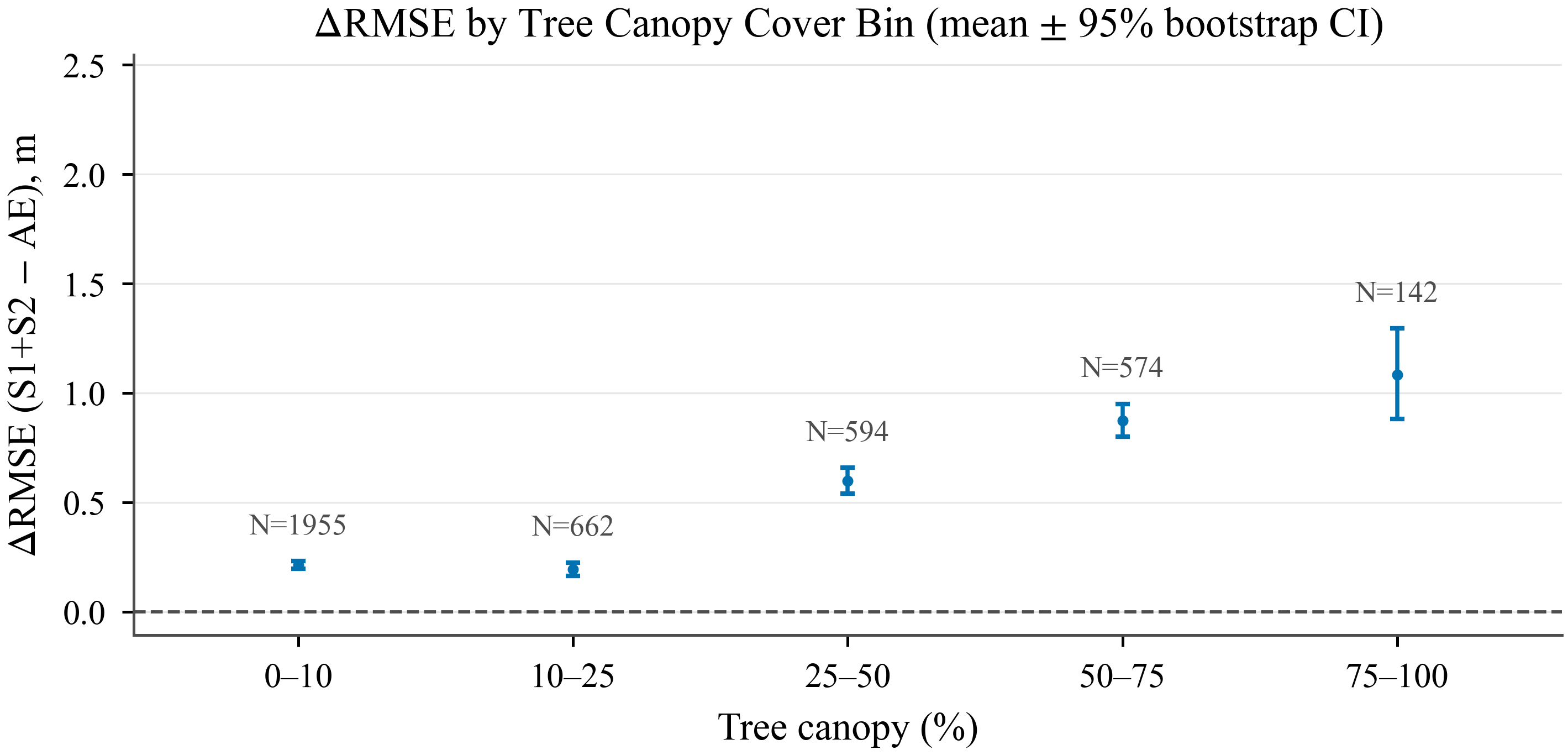}
\par\vspace{6pt}
\includegraphics[width=0.92\textwidth]{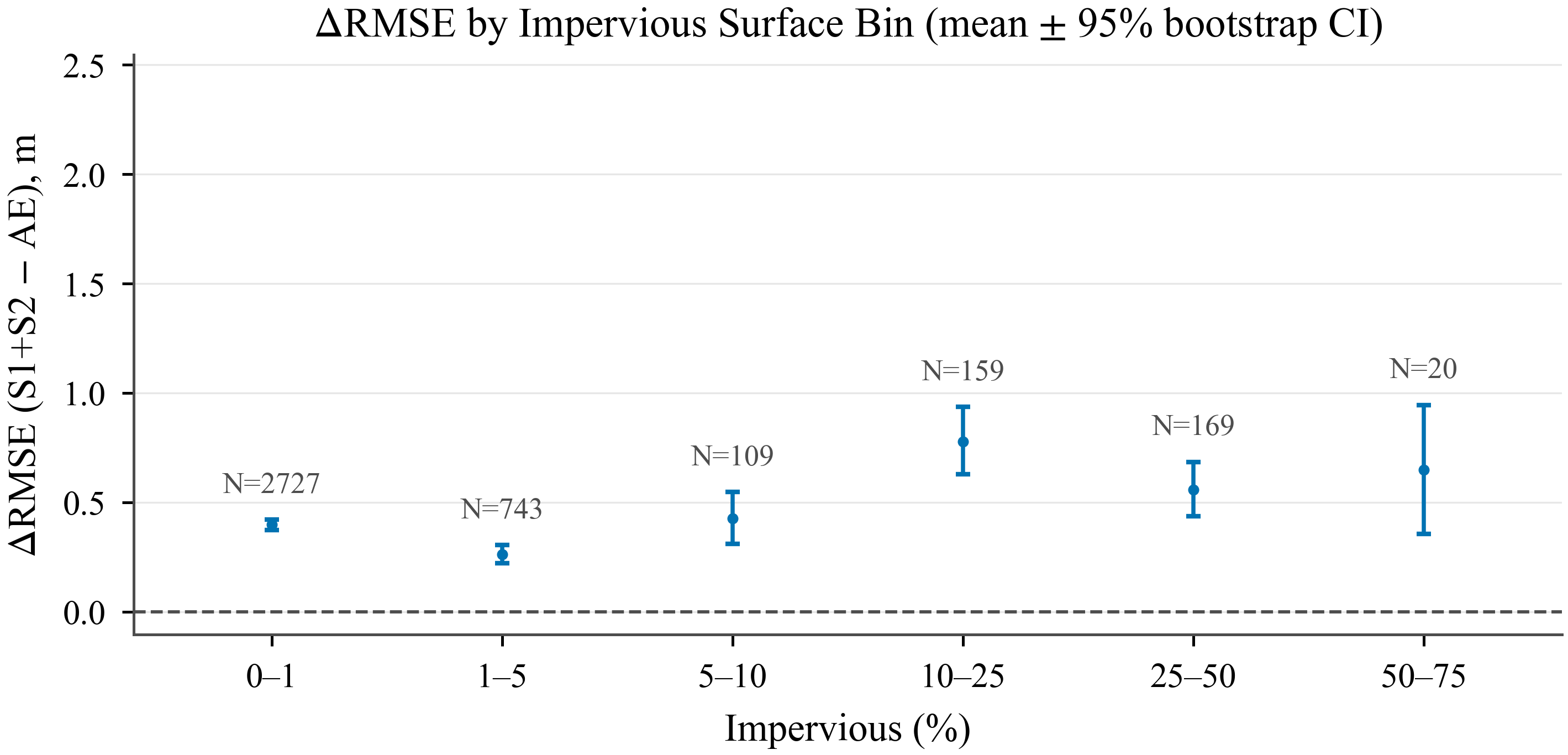}
\caption{Paired conditional improvements on the random split test set (2/2).
(top) Tree canopy cover bins. (bottom) Impervious surface fraction bins.
Layout follows Fig.~\ref{fig:drmse_slope_canopy_imperv}.}
\label{fig:drmse_slope_canopy_imperv_2}
\end{figure*}
}

To illustrate how auxiliary choice alters the spatial structure of residual errors, Figs.~\ref{fig:qual_error_maps}--\ref{fig:qual_error_maps_c} provide representative qualitative comparisons from held-out LOEO regions, alongside FABDEM as a contextual baseline.
Across contrasting regimes---a developed xeric site (Fig.~\ref{fig:qual_error_maps}), a temperate plains site (Fig.~\ref{fig:qual_error_maps_b}), and a steep, forested mountainous site (Fig.~\ref{fig:qual_error_maps_c})---AlphaEarth conditioning yields lower per-example RMSE and visibly suppresses spatially coherent residual patterns relative to S1+S2 conditioning and FABDEM.

\begin{landscape}
{
\begin{figure}[p]
\centering
\includegraphics[width=\linewidth,keepaspectratio]{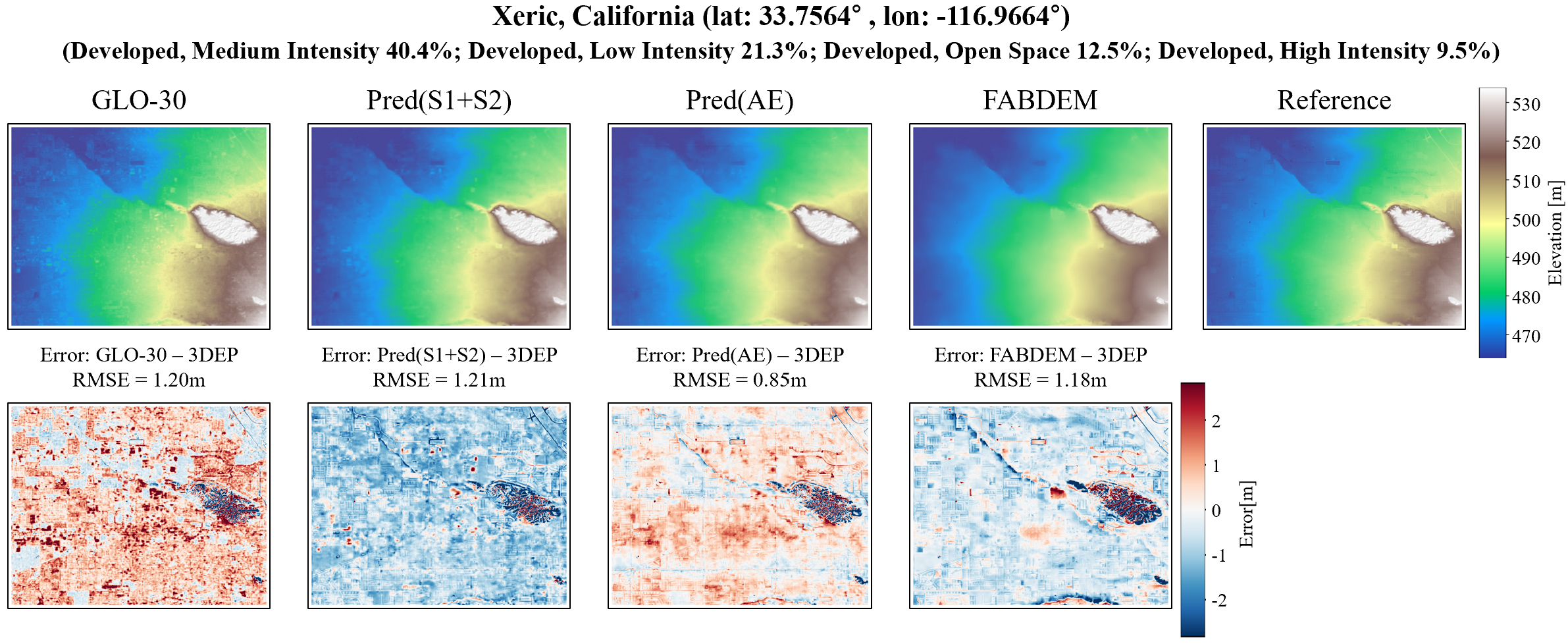}
\caption{Illustrative qualitative comparisons across held-out LOEO regions (1/3): Southern California wildfire area (Xeric).
Each panel shows the upsampled GLO-30 input, \textit{DualBranch-FiLM} predictions conditioned on S1+S2 (Pred(S1+S2)) and on AlphaEarth embeddings (Pred(AE)), FABDEM, and the 3DEP $10\,\mathrm{m}$ DTM reference (top row). The ``Pred($\cdot$)'' labels indicate the auxiliary inputs; DEM is shared across both predictions. The bottom row shows corresponding error maps relative to 3DEP. Per-example RMSE values are reported in the panel titles. (Continued in Figs.~\ref{fig:qual_error_maps_b}--\ref{fig:qual_error_maps_c}.)}
\label{fig:qual_error_maps}
\end{figure}
}
\end{landscape}

\begin{landscape}
{
\begin{figure}[p]
\centering
\includegraphics[width=\linewidth,keepaspectratio]{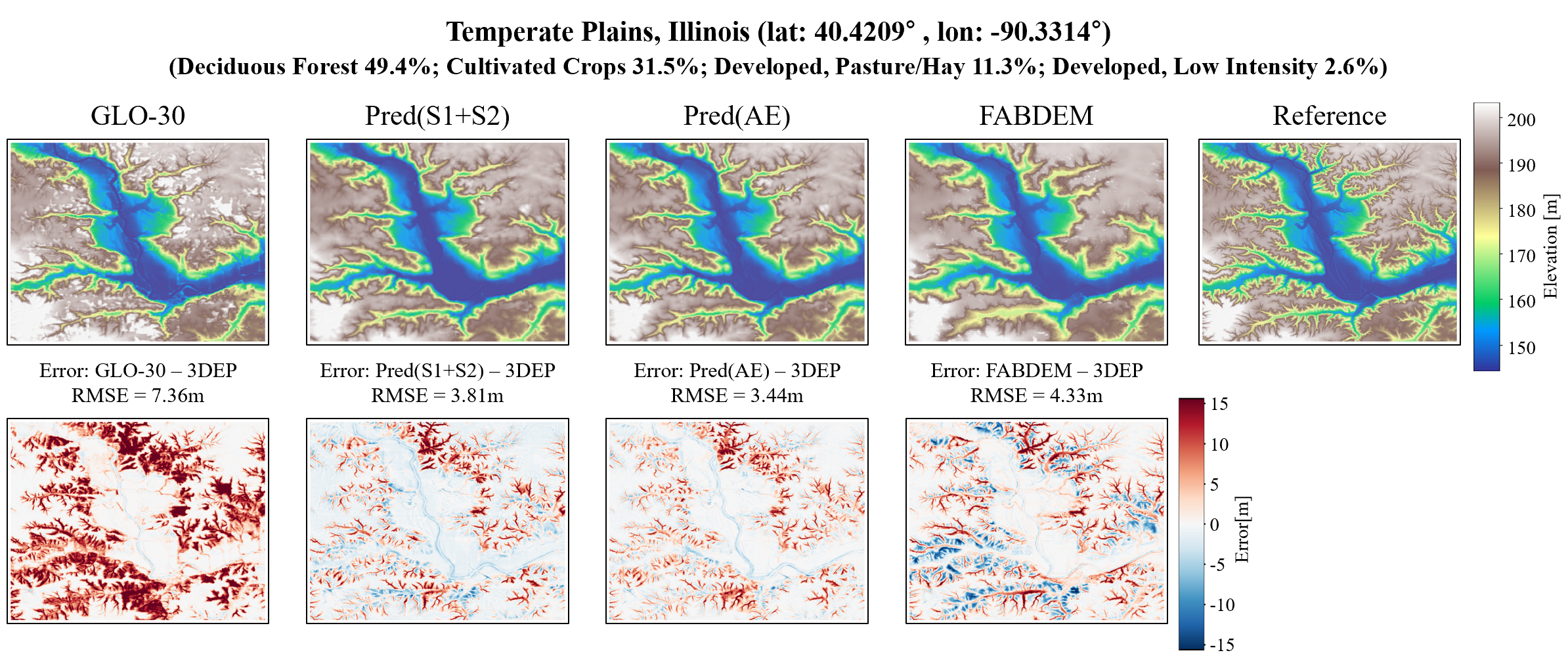}
\caption{Illustrative qualitative comparisons across held-out LOEO regions (2/3): Central Illinois (Temperate Plains). Layout and color scales follow Fig.~\ref{fig:qual_error_maps}.}
\label{fig:qual_error_maps_b}
\end{figure}
}
\end{landscape}

\begin{landscape}
{
\begin{figure}[p]
\centering
\includegraphics[width=\linewidth,keepaspectratio]{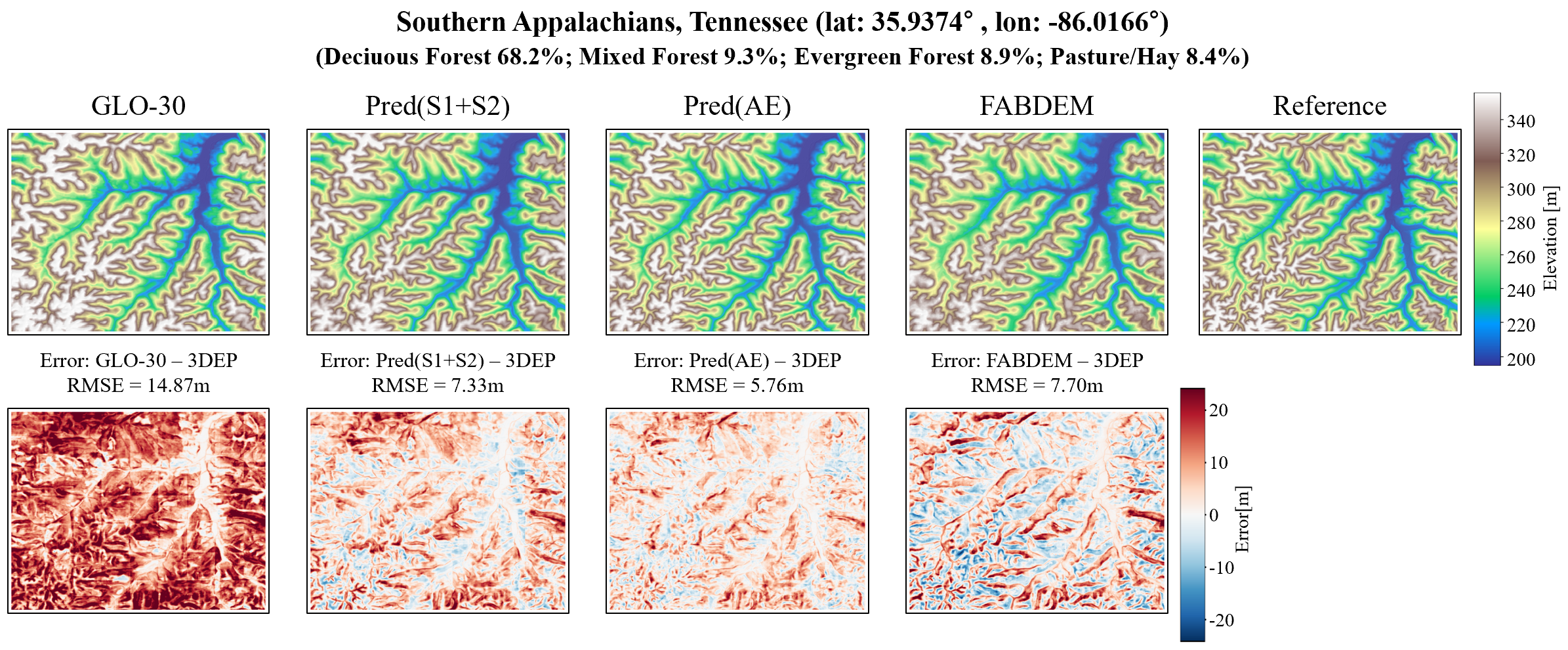}
\caption{Illustrative qualitative comparisons across held-out LOEO regions (3/3): Middle Tennessee (Southern Appalachians). Layout and color scales follow Fig.~\ref{fig:qual_error_maps}.}
\label{fig:qual_error_maps_c}
\end{figure}
}
\end{landscape}

\subsection{Fusion strategy ablation for integrating AlphaEarth embeddings}
\label{subsec:results_rq4_architecture}
The preceding sections evaluated auxiliary-source effects primarily under the main DualBranch-FiLM architecture. We now compare three matched fusion designs: early channel concatenation (NaiveConcat), late bottleneck concatenation (DualBranch-Concat), and feature modulation (DualBranch-FiLM). This ablation asks whether AlphaEarth embeddings are most effective as stacked input channels, a separate bottleneck stream, or DEM-centric conditional context. Table~\ref{tab:results_fusion_vs_naive} reports random-split RMSE for the three designs under matched input combinations, and Table~\ref{tab:loeo_delta_rmse} provides the LOEO breakdown for the DEM+AE setting.

On the random split, both dual-branch designs reduce RMSE relative to NaiveConcat when AlphaEarth is included. For DEM+AE, RMSE decreases from 2.45\,m with NaiveConcat to 2.00\,m with DualBranch-Concat and 1.95\,m with DualBranch-FiLM. The same pattern is observed for DEM+S1+S2+AE, where both dual-branch designs outperform early concatenation. For DEM+S1+S2 alone, DualBranch-Concat is slightly lower than DualBranch-FiLM, suggesting that FiLM-style modulation is most beneficial when integrating the high-dimensional AlphaEarth embeddings. Paired Wilcoxon signed-rank tests for DEM+AE confirm that both dual-branch designs outperform NaiveConcat on the random split (DualBranch-Concat: $W^{+}{=}264$, $z{=}3.83$; DualBranch-FiLM: $W^{+}{=}268$, $z{=}3.95$; both $p{<}0.001$, one-sided across 23 test AOIs). The difference between DualBranch-FiLM and DualBranch-Concat is small and not statistically significant (1.95 vs.\ 2.00\,m; $W^{+}{=}135$, $z{=}-0.09$, $p{=}0.54$).

Under LOEO, the fusion-design differences become clearer for DEM+AE. DualBranch-FiLM attains the lowest macro-averaged RMSE (2.61\,m), followed by DualBranch-Concat (2.76\,m) and NaiveConcat (3.04\,m). Both dual-branch designs outperform NaiveConcat across the 113 held-out AOIs (DualBranch-Concat: $z{=}4.82$, lower error in 79/113 AOIs; DualBranch-FiLM: $z{=}7.21$, lower error in 89/113 AOIs; both $p{<}0.001$). DualBranch-FiLM also outperforms DualBranch-Concat under LOEO ($z{=}3.46$, lower error in 73/113 AOIs, $p{<}0.001$).

The ablation therefore shows that the AlphaEarth advantage is not only a property of the auxiliary representation, but also depends on how the embedding is coupled with the elevation pathway. Early channel stacking is the weakest strategy, whereas separating the DEM and auxiliary streams substantially improves performance, and FiLM provides the strongest geographic transfer, supporting its use as the main DEM-centric architecture.

{

\begin{table}[t]
\centering
\caption{Fusion strategy ablation under matched input combinations, reporting random-split mean per-patch RMSE (m) for three fusion designs of increasing integration: early channel concatenation (NaiveConcat), late bottleneck concatenation (DualBranch-Concat), and feature modulation (DualBranch-FiLM). Bold marks the lowest RMSE in each row.}
\label{tab:results_fusion_vs_naive}
\normalsize
\setlength{\tabcolsep}{4pt}
{\renewcommand{\arraystretch}{1.08}%
\begin{tabular}{lccc}
\toprule
Input combination & NaiveConcat & DualBranch-Concat & DualBranch-FiLM \\
\midrule
DEM+AE & 2.45 & 2.00 & \textbf{1.95} \\
DEM+S1+S2 & 2.75 & \textbf{2.28} & 2.35 \\
DEM+S1+S2+AE & 2.41 & 2.02 & \textbf{2.01} \\
\bottomrule
\end{tabular}}
\end{table}

}

{

\begin{table}[t]
\centering
\caption{LOEO per-holdout breakdown under the \textit{DEM + AE} input combination for the three fusion designs (NaiveConcat, DualBranch-Concat, DualBranch-FiLM). Columns report mean per-patch RMSE (m); $N$ is the number of test patches in the held-out ecoregion. Bold marks the lowest RMSE in each row; the \emph{Average} row is the unweighted macro mean across the eight holdouts.}
\label{tab:loeo_delta_rmse}
\normalsize
\setlength{\tabcolsep}{4pt}
\renewcommand{\arraystretch}{1.08}
\begin{tabular}{p{3.6cm} c c c c}
\toprule
Held-out ecoregion & $N$ & NaiveConcat & DualBranch-Concat & DualBranch-FiLM \\
\midrule
Coastal Plains & 4595 & 2.78 & \textbf{2.27} & 2.37 \\
Northern Appalachians & 792 & 3.64 & 3.57 & \textbf{3.42} \\
Southern Appalachians & 900 & 3.97 & 3.69 & \textbf{3.50} \\
Southern Plains & 4688 & 1.04 & \textbf{0.93} & 0.95 \\
Temperate Plains & 1040 & 1.69 & 1.30 & \textbf{1.18} \\
Upper Midwest & 1648 & 3.25 & 2.59 & \textbf{2.43} \\
Western Mountains & 2329 & 5.27 & 4.86 & \textbf{4.63} \\
Xeric & 3266 & 2.71 & 2.83 & \textbf{2.38} \\
\midrule
Average & --- & 3.04 & 2.76 & \textbf{2.61} \\
\bottomrule
\end{tabular}
\end{table}

}

\section{Discussion}
\label{sec:discussion}

The discussion is framed around two broader questions that extend beyond the specific benchmark settings used here: (a) \emph{why} a geospatial foundation embedding can act as an effective auxiliary signal for DSM-to-DTM refinement, and (b) \emph{how} such auxiliary information should be fused so that improvements persist under geographic shift.
Sections~\ref{subsec:discussion_rep_advantage}--\ref{subsec:discussion_physical_meaning} address question (a) by interpreting the AlphaEarth advantage, geographic transfer behavior, and the terrain/land-cover regimes where gains concentrate, while Section~\ref{subsec:discussion_fusion_dependence} addresses question (b) by analyzing the role of fusion architecture.

\subsection{Why AlphaEarth embeddings help}
\label{subsec:discussion_rep_advantage}

A central result of this study is that AlphaEarth embeddings improve refinement relative to sensor-native Sentinel composites under matched architectures.
We interpret this as evidence consistent with the view that AlphaEarth embeddings encode bias-relevant context, capturing information about persistent surface properties (e.g., vegetation structure and built form) that is directly related to DSM-to-DTM residuals, yet not always robustly recoverable from raw S1+S2 across diverse regions.
In DSM-to-DTM refinement, the residual to be corrected is driven by non-terrain surface structure superimposed on terrain geometry.
An auxiliary representation that compresses those semantics into a stable embedding can therefore provide a useful prior for localizing residual corrections and scaling their magnitude.

This interpretation is consistent with the design intent of geospatial foundation models, which aim to summarize multi-sensor, multi-temporal observations into compact representations of persistent, high-level structure \citep{brown2025_alphaearth_foundations,janowicz2025_geofm,huo2025_rs_foundation_survey}.
Compared with raw imagery, such embeddings are expected to be less sensitive to nuisance variability (illumination, atmospheric effects, viewing geometry, and phenology) that can vary systematically across regions \citep{kou2020_pda_season_domain_adaptation,yin2022_siac}.
In our experiments, this abstraction is consistent with two observed patterns: (i) AlphaEarth improves RMSE in both the random split and LOEO settings, and (ii) the stratified analysis in Section~\ref{subsec:discussion_physical_meaning} shows that AlphaEarth-driven gains are concentrated in regimes where DSM-like biases are physically expected to be strongest (high canopy and developed surfaces; Figs.~\ref{fig:drmse_slope_canopy_imperv} and \ref{fig:drmse_slope_canopy_imperv_2}).

This interpretation also requires distinguishing \rev{direct downstream target leakage} from \rev{task-relevant information acquired during pretraining}. In our setting, \rev{the downstream targets are the high-resolution 3DEP DTM elevations and the corresponding GLO-30--3DEP residuals used to supervise terrain refinement}. We found no indication in the publicly documented AlphaEarth sources \rev{that these specific targets or residual labels were used in AlphaEarth pretraining}. \rev{Nevertheless}, AlphaEarth should not be treated as a representation learned only from optical and SAR imagery. \rev{Although the released embeddings contain no dedicated elevation layer, AlphaEarth uses Sentinel-1, Sentinel-2, and Landsat observations as encoder inputs and is pretrained to predict variables including GLO-30 elevation, spaceborne LiDAR-derived relative heights, climate variables, and land-cover labels. A contrastive objective also aligns the embeddings with text-derived representations from geolocated Wikipedia articles and biodiversity records} \citep{brown2025_alphaearth_foundations}. \rev{GLO-30 is the elevation input to our downstream task, not the bare-earth reference target; its use as a pretraining target does not, by itself, constitute leakage of the 3DEP terrain targets or residual labels. Such pretraining may nonetheless provide task-relevant information that contributes to the observed gains. Our results therefore demonstrate the practical utility of the released AlphaEarth embeddings, without isolating the effects of representation learning from those of the pretraining sources.}

This view also helps contextualize why appending raw Sentinel composites to AlphaEarth embeddings yields only limited additional benefit. In the aggregate results, DualBranch-FiLM(DEM+S1+S2+AE) performs very similarly to DualBranch-FiLM(DEM+AE): it has slightly higher RMSE under the random split (2.01 vs.\ 1.95\,m) and slightly lower RMSE in the LOEO macro average (2.59 vs.\ 2.61\,m). This pattern suggests that simply adding raw S1+S2 channels to the AlphaEarth embedding stack does not provide a robust overall improvement over using AlphaEarth embeddings alone. One interpretation is that AlphaEarth embeddings already compress much of the information most relevant to DSM-to-DTM refinement, so appending raw S1+S2 channels adds partly redundant information while reintroducing sensor-native nuisance variability, including acquisition geometry, phenology, atmospheric effects, and SAR backscatter variability. \rev{Differences in representation structure and learning dynamics between the pretrained AlphaEarth embeddings and sensor-native S1+S2 features may further limit the incremental benefit of their direct combination.} This interpretation should not be read as a limitation of Sentinel-1/2 data per se, but as a practical challenge of using sensor-native composites for large-area terrain refinement, where acquisition- and preprocessing-dependent variability can remain even after compositing. In contrast, AlphaEarth embeddings may offer a more compact and analysis-ready auxiliary representation, although the present study infers this from downstream performance rather than from direct representation probing. This does not imply that Sentinel-1/2 is uninformative: the multi-modal model achieves the lowest RMSE in 4 of 8 LOEO holdouts (Table~\ref{tab:results_loeo_holdout_rmse}), indicating that sensor-native imagery can still provide region-specific complementary cues. Rather, the results suggest that the complementary value of Sentinel-1/2 is region-dependent and may be offset by sensor-specific variability when the raw composites are simply appended to AlphaEarth.

Importantly, these interpretations are based on downstream performance patterns rather than direct representation probes. We do not explicitly measure what information AlphaEarth embeddings encode, but the performance patterns support a useful working hypothesis for terrain refinement---namely, that AlphaEarth embeddings can serve as a transfer-oriented contextual prior for residual correction, while the DEM pathway preserves the geometric structure to which that correction is applied. Whether other geospatial foundation model embeddings provide similar priors remains to be tested.

\subsection{Generalization under geographic shift (LOEO)}
\label{subsec:discussion_generalization}

The LOEO protocol is best understood as an explicit geographic domain-shift test rather than simply a harder split.
By holding out an entire ecoregion, the model must transfer to a contiguous area with different combinations of terrain, land cover, and acquisition conditions, which is a more realistic setting for large-area deployment than patch-level randomization \citep{roberts2017_spatial_cv_strategies,dormann2007_spatial_autocorrelation_review}.
Under this view, the increase in RMSE for all models from the random split to LOEO is expected: DSM-to-DTM refinement is sensitive to changes in vegetation structure, relief, and built-environment composition, and random splits can underestimate this sensitivity in spatial prediction tasks.

Within this domain-shift setting, the main result is not only that conditioning on AlphaEarth improves the average metric, but that the AlphaEarth-conditioned model remains competitive across heterogeneous held-out regions.
Across holdouts, DualBranch-FiLM(DEM+AE) outperforms DualBranch-FiLM(DEM+S1+S2) in 7 of 8 cases and reduces the LOEO macro RMSE, indicating that the embedding-based auxiliary signal is more transferable than a sensor-native composite under the same backbone.
The scientific value of the LOEO experiment lies in characterizing generalization behavior under shift, not merely benchmark ranking.

LOEO also clarifies the limits of a single auxiliary strategy.
The multi-modal DualBranch-FiLM(DEM+S1+S2+AE) model achieves the lowest RMSE in 4 of 8 holdouts, indicating that S1 and S2 can still add region-specific information when fusion is appropriately constrained. Such information may include scattering and reflectance patterns linked to vegetation type, urban morphology, or moisture conditions that are not fully captured by a fixed annual embedding.
This variability highlights the need to report performance by held-out region, rather than relying only on pooled summary metrics \citep{bahn2013_predictive_performance_distribution_models}.

Taken together, the LOEO findings suggest that AlphaEarth embeddings provide a robust default for cross-region generalization in this benchmark, while raw sensor composites may complement them in specific regions when the fusion design prevents sensor-specific variability from overwhelming the terrain signal.

\subsection{Interpreting regime-dependent improvements}
\label{subsec:discussion_physical_meaning}

The stratified paired analysis helps interpret what kind of error the embedding-assisted model is correcting.
AlphaEarth gains increase with slope, tree canopy cover, and imperviousness (Figs.~\ref{fig:drmse_slope_canopy_imperv} and \ref{fig:drmse_slope_canopy_imperv_2}), and the qualitative examples show the clearest visible improvements in steep, forested terrain (Fig.~\ref{fig:qual_error_maps_c}).
These are the same regimes in which DSM-like surfaces are expected to deviate most from bare-earth terrain because of canopy and structures, and where terrain complexity can amplify residual patterns \citep{hawker2022_fabdem,meng2010_ground_filtering_review}.

This pattern is more consistent with selective bias correction than with generic denoising.
If the model were primarily smoothing the surface, the largest gains would be expected in noisy but low-bias settings, and the improvements would not align as consistently with canopy and imperviousness.
Instead, the observed concentration of gains suggests a regime-dependent correction behavior, with larger corrections in settings where non-terrain contamination is likely and smaller corrections where the DSM input is already close to bare earth.
This behavior is important because indiscriminate smoothing can reduce elevation RMSE while degrading local slope, aspect, or drainage-relevant structure \citep{moore1991_digital_terrain_modelling_review}. The terrain-derivative results in Section~\ref{subsec:results_terrain_derivatives} therefore provide a complementary check, indicating that the AlphaEarth-conditioned FiLM gains are accompanied by improved local topographic fidelity rather than elevation-RMSE reduction alone (Table~\ref{tab:results_terrain_deriv_main}).

The smaller gains in low-canopy and low-impervious strata are also informative.
In those regimes, the DSM-to-DTM residual is typically smaller and more homogeneous, so DEM-only residual learning already explains much of the correction.
Auxiliary representations become most useful when the residual field is heterogeneous and land-cover dependent, which is the setting where AlphaEarth embeddings can provide additional land-cover and surface-structure context.
Viewed this way, the stratified analysis is not merely descriptive; it indicates that the gains are concentrated in physically meaningful regimes rather than being explained solely by dataset-specific correlations.

\subsection{Fusion architectures for effective use of foundation embeddings}
\label{subsec:discussion_fusion_dependence}

The architecture ablation shows that the utility of AlphaEarth embeddings is strongly fusion-dependent. Across matched input settings, naive early concatenation is the weakest way to use the auxiliary context, whereas separating the DEM and auxiliary streams before fusion substantially improves performance (Table~\ref{tab:results_fusion_vs_naive}). The LOEO breakdown for the DEM+AE setting shows the same broader pattern under geographic transfer: dual-branch designs improve average transfer performance, with DualBranch-FiLM yielding the lowest macro RMSE and the best result in most held-out ecoregions (Table~\ref{tab:loeo_delta_rmse}).

This result suggests an implication beyond the specific AlphaEarth-versus-Sentinel comparison. In DSM-to-DTM refinement, simply appending a high-dimensional pretrained embedding to the input stack is not sufficient to realize its full utility, even when the embedding itself contains useful surface-context information. Early concatenation treats terrain geometry and auxiliary semantics as peer pixel-level inputs from the first layer, which can weaken the DEM-centered inductive bias and require the same shared pathway to learn both geometric refinement and auxiliary-context interpretation.

By contrast, the dual-branch designs encode an explicit division of roles. The DEM branch preserves the primary terrain geometry, while the auxiliary branch provides contextual information about vegetation, built surfaces, and other bias-relevant conditions. DualBranch-Concat realizes this idea through feature-level fusion at the bottleneck, whereas DualBranch-FiLM goes further by using the auxiliary branch to modulate the DEM bottleneck through learned scale and shift parameters \citep{devries2017_modulating_early_visual,perez2018_film}. In this formulation, the embedding conditions the correction field without replacing the DEM as the geometric reference.

These findings suggest a practical design guideline for embedding-guided geospatial regression: the task-aligned primary pathway should be preserved, and foundation model embeddings should be introduced as conditional context rather than as undifferentiated peer input channels.

\subsection{Assessing the influence of temporal inconsistency}\label{subsec:discussion_temporal}

Temporal inconsistency is an inherent challenge in the present multi-source setting. Copernicus DEM GLO-30 primarily reflects an earlier TanDEM-X acquisition window, mainly 2011--2015 \citep{rizzoli2017_tandemx_dem}, whereas the AlphaEarth embeddings and Sentinel-1/2 composites used here are 2018 annual products, and the 3DEP raster provides the nominal bare-earth terrain reference for supervision. Consequently, the supervised residual $y-x_{\mathrm{dem}}$ should not be interpreted as a purely synchronous DSM-to-DTM refinement. It may also include effects associated with surface changes between acquisition periods, such as building construction or demolition, deforestation, wildfire disturbance, windthrow, and vegetation regrowth. In this sense, the learned mapping is better described as refining an earlier DSM-like global elevation surface toward a later bare-earth terrain reference, rather than as a strictly single-epoch terrain-refinement problem.

To assess whether the AlphaEarth advantage is mainly driven by such temporal mismatch, we conducted an additional stratified analysis using NLCD land-cover change between 2011 and 2018 as a proxy for temporal instability. For each of the 3927 held-out test patches from the random-split test AOIs, we summarized the fraction of valid pixels whose NLCD class changed over this period and compared per-patch RMSE between DualBranch-FiLM(DEM+AE) and DualBranch-FiLM(DEM+S1+S2) within change-fraction bins (Fig.~\ref{fig:rmse_change_patch}). DEM+AE attains a lower median RMSE than DEM+S1+S2 in every bin, including both the lowest-change bin (0--2\%; 1.25 vs.\ 1.67\,m) and the highest-change bin ($\geq$20\%; 2.98 vs.\ 3.52\,m). Across bins, DEM+AE is the more accurate configuration in 76--89\% of patches. These results indicate that rapidly changing patches are more difficult, but they are not the sole source of the observed AlphaEarth advantage.

{
\begin{figure}[t]
\centering
\includegraphics[width=0.9\linewidth]{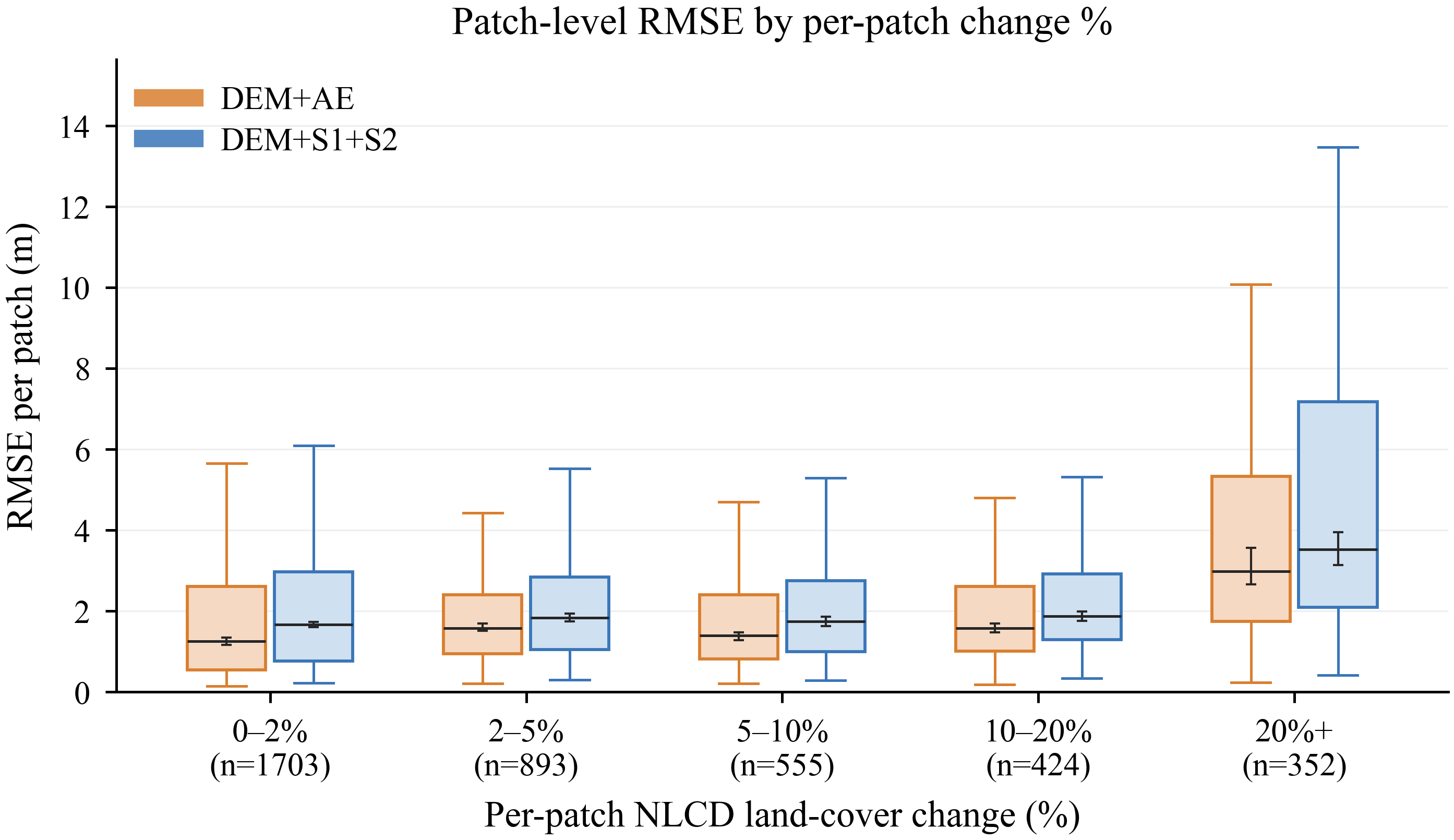}
\caption{Per-patch RMSE on the random-split test set, stratified by each patch's own NLCD land-cover change fraction between 2011 and 2018, for DEM+AE and DEM+S1+S2 under DualBranch-FiLM. Boxes show the median and interquartile range; \rev{whiskers are defined using the $1.5\times$IQR criterion}; $n$ is the number of patches per bin. \rev{Black vertical error bars centered on the medians show 95\% bootstrap confidence intervals for the median estimates.} DEM+AE attains a lower median RMSE than DEM+S1+S2 in every change bin, including the lowest-change (0--2\%) bin.}
\label{fig:rmse_change_patch}
\end{figure}
}

We further decomposed pixel-level error by 2018 NLCD category and by whether each pixel's NLCD class changed between 2011 and 2018 (Fig.~\ref{fig:pixelchange_rmse}). DEM+AE yields lower pooled RMSE than DEM+S1+S2 for every land-cover category in both the unchanged-class and changed-class subsets. The magnitude of the advantage is class-dependent, widening in vegetation-related categories such as forest and shrub/grass and narrowing in developed and water/wetland categories. This pattern suggests that temporal inconsistency interacts with land-cover regime, but that the observed AE-over-S1+S2 improvement is not confined to pixels or classes with detected NLCD change.

NLCD class change is only a coarse proxy for temporal inconsistency. Pixels labeled as unchanged may still undergo structural changes that are not captured as categorical land-cover transitions. For example, forest pixels may retain the same class while canopy height, canopy density, or disturbance history changes; similarly, developed pixels may remain developed while building height or built density changes. Such sub-class structural changes are relevant here because GLO-30 captures a DSM-like surface, so changes in canopy or building height between the GLO-30 acquisition period and the 3DEP/auxiliary epoch can still enter the supervised residual.

{
\begin{figure}[t]
\centering
\includegraphics[width=0.98\linewidth]{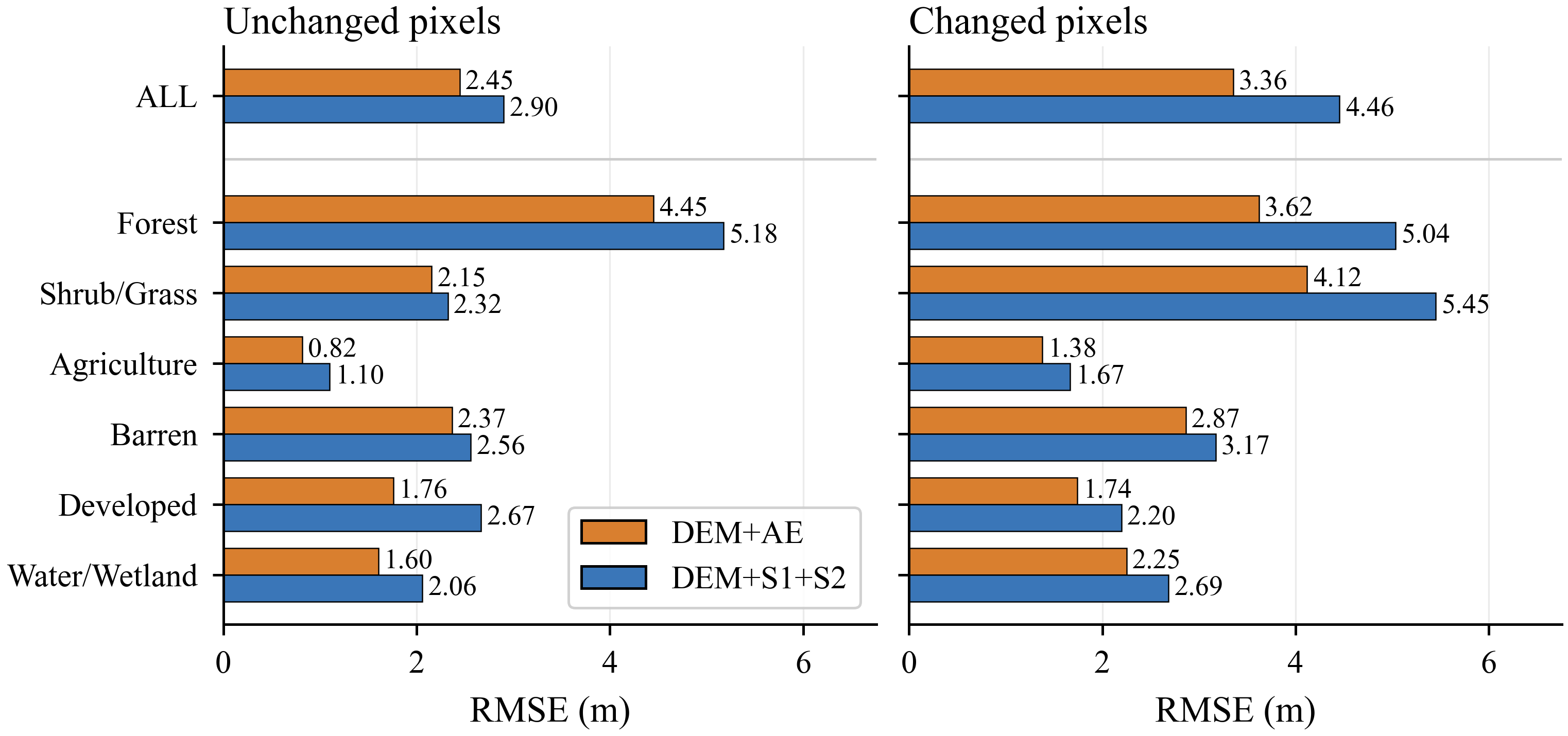}
\caption{Pixel-level RMSE on the random-split test set, grouped into six land-cover categories and split by whether each pixel's NLCD class changed between 2011 and 2018. The left panel shows unchanged-class pixels and the right panel shows changed-class pixels; the top row (\textsc{all}) pools all classes. Within each panel, paired bars give the pooled RMSE of DEM+AE and DEM+S1+S2 under DualBranch-FiLM. DEM+AE attains lower RMSE in every category for both unchanged-class and changed-class pixels.}
\label{fig:pixelchange_rmse}
\end{figure}
}

These results clarify the scope of the interpretation. Temporal mismatch can contribute to the learned residual and cannot be fully separated from DSM-to-DTM refinement under the present data design. We therefore do not interpret AlphaEarth embeddings as explicitly solving temporal change. Instead, the stratified results show that the AlphaEarth advantage over Sentinel-1/2 is already present in low-change patches and persists across the observed range of NLCD change intensity. This makes it unlikely that the performance gain is driven only by rapidly changing areas, although whether the same advantage would hold under a fully temporally controlled benchmark remains an important question for future work.

\subsection{Limitations and outlook}
\label{subsec:discussion_limits}

Several considerations define the scope of the present benchmark and motivate future work. First, the study is limited to CONUS and to an availability-constrained AOI set designed for controlled paired comparison rather than for estimating average performance across all terrain conditions. The AOIs span diverse terrain and ecoregion settings, but they were selected to enable matched comparisons among GLO-30, 3DEP, AlphaEarth embeddings, and Sentinel-1/2 composites under common data availability.

Second, temporal and reference-data heterogeneity remain inherent in this multi-source setting. As discussed in Section~\ref{subsec:discussion_temporal}, GLO-30, the 2018 auxiliary layers, and the 3DEP reference are not strictly coincident, so the supervised residual may include surface changes such as construction, canopy disturbance, or regrowth in addition to DSM-to-DTM correction. The 3DEP reference also contains project-level variation in acquisition year, quality level, and local filtering workflow. \rev{As summarized in \ref{app:3dep_provenance}, we used Work-unit Extent Spatial Metadata (WESM) records to characterize this source heterogeneity. However, these records cannot rule out surface-condition-specific processing errors, such as inaccurate ground elevation estimates under dense forest canopy; such errors may be absorbed into the learned residuals.} These factors can affect absolute error magnitudes, although all model comparisons use the same reference within each AOI and are therefore controlled for relative comparison among configurations.

Third, the empirical conclusions are specific to the released AlphaEarth embedding product evaluated here. AlphaEarth is a multi-source pretrained product whose source mix and representation design can provide terrain-, height-, land-cover-, and surface-structure context relevant to DSM-to-DTM correction. These characteristics likely contribute to its usefulness in the present benchmark, but they also mean that the observed gains should not be interpreted as a guarantee that all geospatial foundation model embeddings will provide the same benefit.

Finally, our interpretation of why embeddings help is based on downstream performance patterns rather than direct representation probes. Future work can extend this analysis by testing alternative geospatial foundation model embeddings across broader geographic domains and using representation probing or feature attribution to better characterize the terrain-relevant information encoded by the embeddings.

\section{Conclusion}
\label{sec:conclusion}

This study evaluated AlphaEarth embeddings as a released geospatial foundation model representation for DSM-to-DTM refinement, comparing them with Sentinel-1/2 composites under matched architectures across the conterminous United States. Under both an AOI-level random split and a leave-one-ecoregion-out (LOEO) protocol spanning eight ecoregions, AlphaEarth embeddings yielded lower error than Sentinel-1/2 inputs for refining Copernicus DEM GLO-30 toward a 10\,m terrain reference. Under matched DualBranch-FiLM backbones, AlphaEarth conditioning reduced random-split RMSE from 2.35\,m to 1.95\,m and LOEO macro-averaged RMSE from 3.14\,m to 2.61\,m, with improvements observed in 7 of 8 held-out ecoregions. Relative to the DEM-only residual baseline, AlphaEarth conditioning also reduced RMSE by roughly 21\% under the random split and 26\% under LOEO, indicating that the auxiliary context provides a non-negligible gain beyond elevation-only residual learning. The same overall pattern was also reflected in MAE and LE90, and the gains were accompanied by improved terrain-derivative fidelity, indicating consistent improvements in both elevation accuracy and local terrain geometry.

Two methodological conclusions follow from these results. First, the value of AlphaEarth embeddings is strongly dependent on fusion design. Naive early concatenation was substantially less effective than DEM-preserving fusion, indicating that embedding information is most useful when integrated without disrupting the DEM-centered geometric pathway. In particular, FiLM-based modulation provided the strongest LOEO performance among the evaluated AlphaEarth fusion designs, supporting its use as a conditional mechanism for coupling embedding context with terrain geometry. Second, the gains are empirically localizable: improvements are concentrated in forested, developed, and topographically complex settings, where DSM-to-DTM discrepancies are typically greater. Appending raw Sentinel-1/2 composites to AlphaEarth embeddings did not produce a consistent aggregate improvement over AlphaEarth embeddings alone, indicating that the complementary value of sensor-native channels is region-dependent rather than uniformly additive.

Taken together, these findings show that the value of AlphaEarth embeddings for terrain refinement is not only representation-dependent but also fusion-dependent: their gains are realized most effectively when embedding context modulates, rather than displaces, a DEM-centered geometric pathway. More broadly, this work provides a replicable framework for embedding-guided terrain correction using globally available elevation products and geospatial foundation model representations. By improving terrain-oriented elevation refinement from widely accessible inputs, the proposed approach can support broader environmental remote sensing applications in regions where high-resolution bare-earth data remain scarce, while suggesting a scalable pathway toward future development of higher-resolution global digital terrain models.

\clearpage
\section*{Data availability}
The Copernicus DEM GLO-30, USGS 3DEP, Sentinel-1/2, and AlphaEarth embeddings are publicly available through their respective data portals. The code, trained model weights, and derived experimental dataset used in this study will be made publicly available upon acceptance.

\section*{CRediT authorship contribution statement}
\textbf{Jimin Hwang}: Conceptualization, Methodology, Software, Formal analysis, Investigation, Data curation, Writing -- original draft, Visualization. \textbf{Hunsoo Song}: Conceptualization, Methodology, Resources, Writing -- review \& editing, Supervision, Funding acquisition.

\section*{Declaration of competing interests}
The authors declare that they have no known competing financial interests or personal relationships that could have appeared to influence the work reported in this paper.

\section*{Acknowledgements}
This work was supported by the National Research Foundation of Korea (NRF) grant funded by the Korea government (MSIT) (No. RS-2025-24803224).

\bibliographystyle{elsarticle-harv}
\bibliography{cas-refs}

\begin{thebibliography}{71}
\expandafter\ifx\csname natexlab\endcsname\relax\def\natexlab#1{#1}\fi
\providecommand{\url}[1]{\texttt{#1}}
\providecommand{\href}[2]{#2}
\providecommand{\path}[1]{#1}
\providecommand{\DOIprefix}{doi:}
\providecommand{\ArXivprefix}{arXiv:}
\providecommand{\URLprefix}{URL: }
\providecommand{\Pubmedprefix}{pmid:}
\providecommand{\doi}[1]{\href{http://dx.doi.org/#1}{\path{#1}}}
\providecommand{\Pubmed}[1]{\href{pmid:#1}{\path{#1}}}
\providecommand{\bibinfo}[2]{#2}
\ifx\xfnm\relax \def\xfnm[#1]{\unskip,\space#1}\fi
\bibitem[{Audebert et~al.(2018)Audebert, Le~Saux and
  Lef{\`e}vre}]{audebert2018beyond}
\bibinfo{author}{Audebert, N.}, \bibinfo{author}{Le~Saux, B.},
  \bibinfo{author}{Lef{\`e}vre, S.}, \bibinfo{year}{2018}.
\newblock \bibinfo{title}{Beyond rgb: Very high resolution urban remote sensing
  with multimodal deep networks}.
\newblock \bibinfo{journal}{ISPRS journal of photogrammetry and remote sensing}
  \bibinfo{volume}{140}, \bibinfo{pages}{20--32}.
\bibitem[{Axelsson(2000)}]{axelsson2000_tin_densification}
\bibinfo{author}{Axelsson, P.}, \bibinfo{year}{2000}.
\newblock \bibinfo{title}{{DEM} generation from laser scanner data using
  adaptive {TIN} models}, in: \bibinfo{booktitle}{International Archives of
  Photogrammetry and Remote Sensing (IAPRS)}, pp. \bibinfo{pages}{110--117}.
\bibitem[{Bahn and
  McGill(2013)}]{bahn2013_predictive_performance_distribution_models}
\bibinfo{author}{Bahn, V.}, \bibinfo{author}{McGill, B.J.},
  \bibinfo{year}{2013}.
\newblock \bibinfo{title}{Testing the predictive performance of distribution
  models}.
\newblock \bibinfo{journal}{Oikos} \bibinfo{volume}{122},
  \bibinfo{pages}{321--331}.
\newblock \URLprefix \url{https://doi.org/10.1111/j.1600-0706.2012.00299.x},
  \DOIprefix\doi{10.1111/j.1600-0706.2012.00299.x}.
\bibitem[{Bittner et~al.(2023)Bittner, Zorzi, Krau{\ss} and
  d'Angelo}]{bittner2023_dsm2dtm}
\bibinfo{author}{Bittner, K.}, \bibinfo{author}{Zorzi, S.},
  \bibinfo{author}{Krau{\ss}, T.}, \bibinfo{author}{d'Angelo, P.},
  \bibinfo{year}{2023}.
\newblock \bibinfo{title}{Dsm2dtm: An end-to-end deep learning approach for
  digital terrain model generation}.
\newblock \bibinfo{journal}{ISPRS Annals of the Photogrammetry, Remote Sensing
  and Spatial Information Sciences} \bibinfo{volume}{X-1/W1-2023},
  \bibinfo{pages}{925--933}.
\newblock \DOIprefix\doi{10.5194/isprs-annals-X-1-W1-2023-925-2023}.
\bibitem[{Brock et~al.(2020)Brock, Schratz, Petschko, Muenchow, Micu and
  Brenning}]{brock2020_dem_quality_landslide_susceptibility}
\bibinfo{author}{Brock, J.}, \bibinfo{author}{Schratz, P.},
  \bibinfo{author}{Petschko, H.}, \bibinfo{author}{Muenchow, J.},
  \bibinfo{author}{Micu, M.}, \bibinfo{author}{Brenning, A.},
  \bibinfo{year}{2020}.
\newblock \bibinfo{title}{The performance of landslide susceptibility models
  critically depends on the quality of digital elevation models}.
\newblock \bibinfo{journal}{Geomatics, Natural Hazards and Risk}
  \bibinfo{volume}{11}, \bibinfo{pages}{1075--1092}.
\newblock \DOIprefix\doi{10.1080/19475705.2020.1776403}.
\bibitem[{Brown et~al.(2025)Brown, Kazmierski, Pasquarella, Rucklidge,
  Samsikova, Zhang, Shelhamer, Lahera, Wiles, Ilyushchenko, Gorelick, Zhang,
  Alj, Schechter, Askay, Guinan, Moore, Boukouvalas and
  Kohli}]{brown2025_alphaearth_foundations}
\bibinfo{author}{Brown, C.F.}, \bibinfo{author}{Kazmierski, M.R.},
  \bibinfo{author}{Pasquarella, V.J.}, \bibinfo{author}{Rucklidge, W.J.},
  \bibinfo{author}{Samsikova, M.}, \bibinfo{author}{Zhang, C.},
  \bibinfo{author}{Shelhamer, E.}, \bibinfo{author}{Lahera, E.},
  \bibinfo{author}{Wiles, O.}, \bibinfo{author}{Ilyushchenko, S.},
  \bibinfo{author}{Gorelick, N.}, \bibinfo{author}{Zhang, L.L.},
  \bibinfo{author}{Alj, S.}, \bibinfo{author}{Schechter, E.},
  \bibinfo{author}{Askay, S.}, \bibinfo{author}{Guinan, O.},
  \bibinfo{author}{Moore, R.}, \bibinfo{author}{Boukouvalas, A.},
  \bibinfo{author}{Kohli, P.}, \bibinfo{year}{2025}.
\newblock \bibinfo{title}{Alphaearth foundations: An embedding field model for
  accurate and efficient global mapping from sparse label data}.
\newblock \URLprefix \url{https://arxiv.org/abs/2507.22291},
  \DOIprefix\doi{10.48550/arXiv.2507.22291},
  \href{http://arxiv.org/abs/2507.22291}{{\tt arXiv:2507.22291}}.
\bibitem[{Chaplot et~al.(2006)Chaplot, Darboux, Bourennane, Legu{\'e}dois,
  Silvera and Phachomphon}]{chaplot2006_dem_interpolation}
\bibinfo{author}{Chaplot, V.}, \bibinfo{author}{Darboux, F.},
  \bibinfo{author}{Bourennane, H.}, \bibinfo{author}{Legu{\'e}dois, S.},
  \bibinfo{author}{Silvera, N.}, \bibinfo{author}{Phachomphon, K.},
  \bibinfo{year}{2006}.
\newblock \bibinfo{title}{Accuracy of interpolation techniques for the
  derivation of digital elevation models in relation to landform types and data
  density}.
\newblock \bibinfo{journal}{Geomorphology} \bibinfo{volume}{77},
  \bibinfo{pages}{126--141}.
\newblock \DOIprefix\doi{10.1016/j.geomorph.2005.12.010}.
\bibitem[{Cong et~al.(2022)Cong, Khanna, Meng, Liu, Rozi, He, Burke, Lobell and
  Ermon}]{cong2022_satmae}
\bibinfo{author}{Cong, Y.}, \bibinfo{author}{Khanna, S.},
  \bibinfo{author}{Meng, C.}, \bibinfo{author}{Liu, P.}, \bibinfo{author}{Rozi,
  E.}, \bibinfo{author}{He, Y.}, \bibinfo{author}{Burke, M.},
  \bibinfo{author}{Lobell, D.B.}, \bibinfo{author}{Ermon, S.},
  \bibinfo{year}{2022}.
\newblock \bibinfo{title}{{SatMAE}: Pre-training transformers for temporal and
  multi-spectral satellite imagery}, in: \bibinfo{booktitle}{Advances in Neural
  Information Processing Systems}, pp. \bibinfo{pages}{197--211}.
\newblock \URLprefix
  \url{https://proceedings.neurips.cc/paper_files/paper/2022/hash/01c561df365429f33fcd7a7faa44c985-Abstract-Conference.html},
  \DOIprefix\doi{10.5555/3600270.3600285}. \bibinfo{note}{arXiv:2207.08051}.
\bibitem[{Demiray et~al.(2021)Demiray, Sit and Demir}]{demiray2021_dsrgan}
\bibinfo{author}{Demiray, B.Z.}, \bibinfo{author}{Sit, M.A.},
  \bibinfo{author}{Demir, I.}, \bibinfo{year}{2021}.
\newblock \bibinfo{title}{D-srgan: Dem super-resolution with generative
  adversarial networks}.
\newblock \bibinfo{journal}{SN Computer Science} \bibinfo{volume}{2},
  \bibinfo{pages}{48}.
\newblock \DOIprefix\doi{10.1007/s42979-020-00442-2}.
\bibitem[{Dewitz(2021)}]{dewitz2021_nlcd2019_products}
\bibinfo{author}{Dewitz, J.}, \bibinfo{year}{2021}.
\newblock \bibinfo{title}{National land cover database ({NLCD}) 2019 products
  (ver. 3.0, february 2024)}.
\newblock \bibinfo{howpublished}{U.S. Geological Survey data release}.
\newblock \URLprefix \url{https://doi.org/10.5066/P9KZCM54},
  \DOIprefix\doi{10.5066/P9KZCM54}. \bibinfo{note}{accessed: 2026-02-18}.
\bibitem[{Dewitz(2024)}]{dewitz2024_nlcd_tree_canopy_cover_products}
\bibinfo{author}{Dewitz, J.}, \bibinfo{year}{2024}.
\newblock \bibinfo{title}{National land cover database ({NLCD}) tree canopy
  cover products}.
\newblock \bibinfo{howpublished}{U.S. Geological Survey data release}.
\newblock \URLprefix \url{https://doi.org/10.5066/P9JZ7AO3},
  \DOIprefix\doi{10.5066/P9JZ7AO3}. \bibinfo{note}{accessed: 2026-02-18}.
\bibitem[{Dormann et~al.(2007)Dormann, McPherson, Ara{\'u}jo, Bivand, Bolliger,
  Carl, Davies, Hirzel, Jetz, Kissling, K{\"u}hn, Ohlem{\"u}ller, Peres-Neto,
  Reineking, Schr{\"o}der, Schurr and
  Wilson}]{dormann2007_spatial_autocorrelation_review}
\bibinfo{author}{Dormann, C.F.}, \bibinfo{author}{McPherson, J.M.},
  \bibinfo{author}{Ara{\'u}jo, M.B.}, \bibinfo{author}{Bivand, R.},
  \bibinfo{author}{Bolliger, J.}, \bibinfo{author}{Carl, G.},
  \bibinfo{author}{Davies, R.G.}, \bibinfo{author}{Hirzel, A.},
  \bibinfo{author}{Jetz, W.}, \bibinfo{author}{Kissling, W.D.},
  \bibinfo{author}{K{\"u}hn, I.}, \bibinfo{author}{Ohlem{\"u}ller, R.},
  \bibinfo{author}{Peres-Neto, P.R.}, \bibinfo{author}{Reineking, B.},
  \bibinfo{author}{Schr{\"o}der, B.}, \bibinfo{author}{Schurr, F.M.},
  \bibinfo{author}{Wilson, R.}, \bibinfo{year}{2007}.
\newblock \bibinfo{title}{Methods to account for spatial autocorrelation in the
  analysis of species distributional data: A review}.
\newblock \bibinfo{journal}{Ecography} \bibinfo{volume}{30},
  \bibinfo{pages}{609--628}.
\newblock \URLprefix \url{https://doi.org/10.1111/j.2007.0906-7590.05171.x},
  \DOIprefix\doi{10.1111/j.2007.0906-7590.05171.x}.
\bibitem[{Drusch et~al.(2012)Drusch, Del~Bello, Carlier, Colin, Fernandez,
  Gascon, Hoersch, Isola, Laberinti, Martimort, Meygret, Spoto, Sy, Marchese
  and Bargellini}]{drusch2012_sentinel2_mission}
\bibinfo{author}{Drusch, M.}, \bibinfo{author}{Del~Bello, U.},
  \bibinfo{author}{Carlier, S.}, \bibinfo{author}{Colin, O.},
  \bibinfo{author}{Fernandez, V.}, \bibinfo{author}{Gascon, F.},
  \bibinfo{author}{Hoersch, B.}, \bibinfo{author}{Isola, C.},
  \bibinfo{author}{Laberinti, P.}, \bibinfo{author}{Martimort, P.},
  \bibinfo{author}{Meygret, A.}, \bibinfo{author}{Spoto, F.},
  \bibinfo{author}{Sy, O.}, \bibinfo{author}{Marchese, F.},
  \bibinfo{author}{Bargellini, P.}, \bibinfo{year}{2012}.
\newblock \bibinfo{title}{{Sentinel-2}: {ESA}'s optical high-resolution mission
  for {GMES} operational services}.
\newblock \bibinfo{journal}{Remote Sensing of Environment}
  \bibinfo{volume}{120}, \bibinfo{pages}{25--36}.
\newblock \DOIprefix\doi{10.1016/j.rse.2011.11.026}.
\bibitem[{{European Space Agency}(2022)}]{copdem_producthandbook_i5}
\bibinfo{author}{{European Space Agency}}, \bibinfo{year}{2022}.
\newblock \bibinfo{title}{Copernicus dem: Product handbook (issue 5.0)}.
\newblock \bibinfo{howpublished}{Technical document (PDF)}.
\newblock \URLprefix
  \url{https://dataspace.copernicus.eu/sites/default/files/media/files/2024-06/geo1988-copernicusdem-spe-002_producthandbook_i5.0.pdf}.
  \bibinfo{note}{accessed: 2026-02-18}.
\bibitem[{{European Space Agency} and {Airbus}(2022)}]{copernicus_dem_dataset}
\bibinfo{author}{{European Space Agency}}, \bibinfo{author}{{Airbus}},
  \bibinfo{year}{2022}.
\newblock \bibinfo{title}{Copernicus dem [data set]}.
\newblock \bibinfo{howpublished}{Dataset}.
\newblock \URLprefix
  \url{https://dataspace.copernicus.eu/explore-data/data-collections/copernicus-contributing-missions/collections-description/COP-DEM},
  \DOIprefix\doi{10.5270/ESA-c5d3d65}. \bibinfo{note}{accessed: 2026-02-18}.
\bibitem[{Frantz et~al.(2021)Frantz, Schug, Okujeni, Navacchi, Wagner, van~der
  Linden and Hostert}]{frantz2021_building_height_s1s2}
\bibinfo{author}{Frantz, D.}, \bibinfo{author}{Schug, F.},
  \bibinfo{author}{Okujeni, A.}, \bibinfo{author}{Navacchi, C.},
  \bibinfo{author}{Wagner, W.}, \bibinfo{author}{van~der Linden, S.},
  \bibinfo{author}{Hostert, P.}, \bibinfo{year}{2021}.
\newblock \bibinfo{title}{National-scale mapping of building height using
  sentinel-1 and sentinel-2 time series}.
\newblock \bibinfo{journal}{Remote Sensing of Environment}
  \bibinfo{volume}{252}, \bibinfo{pages}{112128}.
\newblock \DOIprefix\doi{10.1016/j.rse.2020.112128}.
\bibitem[{Gomes~Pereira and
  Janssen(1999)}]{gomes_pereira1999_laser_dtm_road_planning}
\bibinfo{author}{Gomes~Pereira, L.M.}, \bibinfo{author}{Janssen, L.L.F.},
  \bibinfo{year}{1999}.
\newblock \bibinfo{title}{Suitability of laser data for {DTM} generation: A
  case study in the context of road planning and design}.
\newblock \bibinfo{journal}{ISPRS Journal of Photogrammetry and Remote Sensing}
  \bibinfo{volume}{54}, \bibinfo{pages}{244--253}.
\newblock \DOIprefix\doi{10.1016/S0924-2716(99)00018-0}.
\bibitem[{{Google Earth Engine}(2025)}]{gee_satellite_embedding_v1_annual}
\bibinfo{author}{{Google Earth Engine}}, \bibinfo{year}{2025}.
\newblock \bibinfo{title}{Satellite embedding v1 (annual) | earth engine data
  catalog}.
\newblock \bibinfo{howpublished}{Dataset documentation (web)}.
\newblock \URLprefix
  \url{https://developers.google.com/earth-engine/datasets/catalog/GOOGLE_SATELLITE_EMBEDDING_V1_ANNUAL}.
  \bibinfo{note}{global 10 m annual 64-D satellite embeddings (dataset page).
  Accessed: 2026-02-18}.
\bibitem[{{Google Earth Engine Data Catalog}(2026)}]{gee_3dep_10m_metadata}
\bibinfo{author}{{Google Earth Engine Data Catalog}}, \bibinfo{year}{2026}.
\newblock \bibinfo{title}{{USGS 3DEP National Map Spatial Metadata 1/3
  Arc-Second (10m)}}.
\newblock
  \bibinfo{howpublished}{\url{https://developers.google.com/earth-engine/datasets/catalog/USGS_3DEP_10m_metadata}}.
\bibitem[{Guo et~al.(2024)Guo, Lao, Dang, Zhang, Yu, Ru, Zhong, Huang, Wu, Hu,
  He, Wang, Chen, Yang, Zhang and Li}]{guo2024_skysense}
\bibinfo{author}{Guo, X.}, \bibinfo{author}{Lao, J.}, \bibinfo{author}{Dang,
  B.}, \bibinfo{author}{Zhang, Y.}, \bibinfo{author}{Yu, L.},
  \bibinfo{author}{Ru, L.}, \bibinfo{author}{Zhong, L.},
  \bibinfo{author}{Huang, Z.}, \bibinfo{author}{Wu, K.}, \bibinfo{author}{Hu,
  D.}, \bibinfo{author}{He, H.}, \bibinfo{author}{Wang, J.},
  \bibinfo{author}{Chen, J.}, \bibinfo{author}{Yang, M.},
  \bibinfo{author}{Zhang, Y.}, \bibinfo{author}{Li, Y.}, \bibinfo{year}{2024}.
\newblock \bibinfo{title}{{SkySense}: A multi-modal remote sensing foundation
  model towards universal interpretation for earth observation imagery}, in:
  \bibinfo{booktitle}{Proceedings of the {IEEE/CVF} Conference on Computer
  Vision and Pattern Recognition ({CVPR})}, pp. \bibinfo{pages}{27672--27683}.
\newblock \URLprefix
  \url{https://openaccess.thecvf.com/content/CVPR2024/html/Guo_SkySense_A_Multi-Modal_Remote_Sensing_Foundation_Model_Towards_Universal_Interpretation_CVPR_2024_paper.html},
  \DOIprefix\doi{10.1109/CVPR52733.2024.02613}.
  \bibinfo{note}{arXiv:2312.10115}.
\bibitem[{Hawker et~al.(2022)Hawker, Uhe, Paulo, Sosa, Savage, Sampson and
  Neal}]{hawker2022_fabdem}
\bibinfo{author}{Hawker, L.}, \bibinfo{author}{Uhe, P.},
  \bibinfo{author}{Paulo, L.}, \bibinfo{author}{Sosa, J.},
  \bibinfo{author}{Savage, J.}, \bibinfo{author}{Sampson, C.},
  \bibinfo{author}{Neal, J.}, \bibinfo{year}{2022}.
\newblock \bibinfo{title}{A 30 m global map of elevation with forests and
  buildings removed}.
\newblock \bibinfo{journal}{Environmental Research Letters}
  \bibinfo{volume}{17}, \bibinfo{pages}{024016}.
\newblock \DOIprefix\doi{10.1088/1748-9326/ac4d4f}.
\bibitem[{Hong et~al.(2024)Hong, Zhang, Li, Li, Li, Yao, Yokoya, Li, Ghamisi,
  Jia, Plaza, Gamba, Benediktsson and Chanussot}]{hong2024_spectralgpt}
\bibinfo{author}{Hong, D.}, \bibinfo{author}{Zhang, B.}, \bibinfo{author}{Li,
  X.}, \bibinfo{author}{Li, Y.}, \bibinfo{author}{Li, C.},
  \bibinfo{author}{Yao, J.}, \bibinfo{author}{Yokoya, N.}, \bibinfo{author}{Li,
  H.}, \bibinfo{author}{Ghamisi, P.}, \bibinfo{author}{Jia, X.},
  \bibinfo{author}{Plaza, A.}, \bibinfo{author}{Gamba, P.},
  \bibinfo{author}{Benediktsson, J.A.}, \bibinfo{author}{Chanussot, J.},
  \bibinfo{year}{2024}.
\newblock \bibinfo{title}{{SpectralGPT}: Spectral remote sensing foundation
  model}.
\newblock \bibinfo{journal}{IEEE Transactions on Pattern Analysis and Machine
  Intelligence} \bibinfo{volume}{46}, \bibinfo{pages}{5227--5244}.
\newblock \DOIprefix\doi{10.1109/TPAMI.2024.3362475}.
\bibitem[{Horn(1981)}]{horn1981_hill_shading_reflectance_map}
\bibinfo{author}{Horn, B.K.P.}, \bibinfo{year}{1981}.
\newblock \bibinfo{title}{Hill shading and the reflectance map}.
\newblock \bibinfo{journal}{Proceedings of the {IEEE}} \bibinfo{volume}{69},
  \bibinfo{pages}{14--47}.
\newblock \DOIprefix\doi{10.1109/PROC.1981.11918}.
\bibitem[{Huo et~al.(2025)Huo, Chen, Zhang, Wang, Yan, Shen, Hong, Qi, Fang and
  Wang}]{huo2025_rs_foundation_survey}
\bibinfo{author}{Huo, C.}, \bibinfo{author}{Chen, K.}, \bibinfo{author}{Zhang,
  S.}, \bibinfo{author}{Wang, Z.}, \bibinfo{author}{Yan, H.},
  \bibinfo{author}{Shen, J.}, \bibinfo{author}{Hong, Y.}, \bibinfo{author}{Qi,
  G.}, \bibinfo{author}{Fang, H.}, \bibinfo{author}{Wang, Z.},
  \bibinfo{year}{2025}.
\newblock \bibinfo{title}{When remote sensing meets foundation model: A survey
  and beyond}.
\newblock \bibinfo{journal}{Remote Sensing} \bibinfo{volume}{17},
  \bibinfo{pages}{179}.
\newblock \URLprefix \url{https://doi.org/10.3390/rs17020179},
  \DOIprefix\doi{10.3390/rs17020179}.
\bibitem[{Jakubik et~al.(2023)Jakubik, Roy, Phillips, Fraccaro, Godwin,
  Zadrozny, Szwarcman, Gomes, Nyirjesy, Edwards et~al.}]{jakubik2023_prithvi}
\bibinfo{author}{Jakubik, J.}, \bibinfo{author}{Roy, S.},
  \bibinfo{author}{Phillips, C.E.}, \bibinfo{author}{Fraccaro, P.},
  \bibinfo{author}{Godwin, D.}, \bibinfo{author}{Zadrozny, B.},
  \bibinfo{author}{Szwarcman, D.}, \bibinfo{author}{Gomes, C.},
  \bibinfo{author}{Nyirjesy, G.}, \bibinfo{author}{Edwards, B.}, et~al.,
  \bibinfo{year}{2023}.
\newblock \bibinfo{title}{Foundation models for generalist geospatial
  artificial intelligence}.
\newblock \bibinfo{journal}{arXiv preprint arXiv:2310.18660}
  \DOIprefix\doi{10.48550/arXiv.2310.18660}.
\bibitem[{Janowicz et~al.(2025)Janowicz, Mai, Huang, Zhu, Lao and
  Cai}]{janowicz2025_geofm}
\bibinfo{author}{Janowicz, K.}, \bibinfo{author}{Mai, G.},
  \bibinfo{author}{Huang, W.}, \bibinfo{author}{Zhu, R.}, \bibinfo{author}{Lao,
  N.}, \bibinfo{author}{Cai, L.}, \bibinfo{year}{2025}.
\newblock \bibinfo{title}{{GeoFM}: how will geo-foundation models reshape
  spatial data science and {GeoAI}?}
\newblock \bibinfo{journal}{International Journal of Geographical Information
  Science} \bibinfo{volume}{39}, \bibinfo{pages}{1849--1865}.
\newblock \DOIprefix\doi{10.1080/13658816.2025.2543038}.
\bibitem[{Jung and Jasinski(2015)}]{jung2015_floodplain_dem}
\bibinfo{author}{Jung, H.C.}, \bibinfo{author}{Jasinski, M.F.},
  \bibinfo{year}{2015}.
\newblock \bibinfo{title}{Sensitivity of a floodplain hydrodynamic model to
  satellite-based dem scale and accuracy: Case study---the atchafalaya basin}.
\newblock \bibinfo{journal}{Remote Sensing} \bibinfo{volume}{7},
  \bibinfo{pages}{7938--7963}.
\newblock \DOIprefix\doi{10.3390/rs70607938}.
\bibitem[{Kou et~al.(2020)Kou, Fang, Chen and
  Wang}]{kou2020_pda_season_domain_adaptation}
\bibinfo{author}{Kou, R.}, \bibinfo{author}{Fang, B.}, \bibinfo{author}{Chen,
  G.}, \bibinfo{author}{Wang, L.}, \bibinfo{year}{2020}.
\newblock \bibinfo{title}{Progressive domain adaptation for change detection
  using season-varying remote sensing images}.
\newblock \bibinfo{journal}{Remote Sensing} \bibinfo{volume}{12},
  \bibinfo{pages}{3815}.
\newblock \URLprefix \url{https://doi.org/10.3390/rs12223815},
  \DOIprefix\doi{10.3390/rs12223815}.
\bibitem[{Kulp and Strauss(2018)}]{kulp2018_coastaldem}
\bibinfo{author}{Kulp, S.A.}, \bibinfo{author}{Strauss, B.H.},
  \bibinfo{year}{2018}.
\newblock \bibinfo{title}{{CoastalDEM}: A global coastal digital elevation
  model improved from {SRTM} using a neural network}.
\newblock \bibinfo{journal}{Remote Sensing of Environment}
  \bibinfo{volume}{206}, \bibinfo{pages}{231--239}.
\newblock \DOIprefix\doi{10.1016/j.rse.2017.12.026}.
\bibitem[{L{\^e} et~al.(2022)L{\^e}, Guiotte, Pham, Lef{\`e}vre and
  Corpetti}]{le2022_als2dtm}
\bibinfo{author}{L{\^e}, H.{\^A}.}, \bibinfo{author}{Guiotte, F.},
  \bibinfo{author}{Pham, M.T.}, \bibinfo{author}{Lef{\`e}vre, S.},
  \bibinfo{author}{Corpetti, T.}, \bibinfo{year}{2022}.
\newblock \bibinfo{title}{Learning digital terrain models from point clouds:
  {ALS2DTM} dataset and rasterization-based {GAN}}.
\newblock \bibinfo{journal}{arXiv preprint arXiv:2206.03778}
  \href{http://arxiv.org/abs/2206.03778}{{\tt arXiv:2206.03778}}.
\bibitem[{Li et~al.(2022)Li, Hong, Gao, Yao, Zheng, Zhang and
  Chanussot}]{li2022deep}
\bibinfo{author}{Li, J.}, \bibinfo{author}{Hong, D.}, \bibinfo{author}{Gao,
  L.}, \bibinfo{author}{Yao, J.}, \bibinfo{author}{Zheng, K.},
  \bibinfo{author}{Zhang, B.}, \bibinfo{author}{Chanussot, J.},
  \bibinfo{year}{2022}.
\newblock \bibinfo{title}{Deep learning in multimodal remote sensing data
  fusion: A comprehensive review}.
\newblock \bibinfo{journal}{International Journal of Applied Earth Observation
  and Geoinformation} \bibinfo{volume}{112}, \bibinfo{pages}{102926}.
\bibitem[{Meng et~al.(2010)Meng, Currit and
  Zhao}]{meng2010_ground_filtering_review}
\bibinfo{author}{Meng, X.}, \bibinfo{author}{Currit, N.},
  \bibinfo{author}{Zhao, K.}, \bibinfo{year}{2010}.
\newblock \bibinfo{title}{Ground filtering algorithms for airborne lidar data:
  A review of critical issues}.
\newblock \bibinfo{journal}{Remote Sensing} \bibinfo{volume}{2},
  \bibinfo{pages}{833--860}.
\newblock \DOIprefix\doi{10.3390/rs2030833}.
\bibitem[{Moore et~al.(1991)Moore, Grayson and
  Ladson}]{moore1991_digital_terrain_modelling_review}
\bibinfo{author}{Moore, I.D.}, \bibinfo{author}{Grayson, R.B.},
  \bibinfo{author}{Ladson, A.R.}, \bibinfo{year}{1991}.
\newblock \bibinfo{title}{Digital terrain modelling: A review of hydrological,
  geomorphological, and biological applications}.
\newblock \bibinfo{journal}{Hydrological Processes} \bibinfo{volume}{5},
  \bibinfo{pages}{3--30}.
\newblock \DOIprefix\doi{10.1002/hyp.3360050103}.
\bibitem[{Okolie et~al.(2023)Okolie, Mills, Adeleke and
  Smit}]{okolie2023_dem_correction}
\bibinfo{author}{Okolie, C.}, \bibinfo{author}{Mills, J.},
  \bibinfo{author}{Adeleke, A.}, \bibinfo{author}{Smit, J.},
  \bibinfo{year}{2023}.
\newblock \bibinfo{title}{Digital elevation model correction in urban areas
  using extreme gradient boosting, land cover and terrain parameters}.
\newblock \bibinfo{journal}{arXiv preprint arXiv:2308.06545}
  \href{http://arxiv.org/abs/2308.06545}{{\tt arXiv:2308.06545}}.
\bibitem[{Omernik(1987)}]{omernik1987_ecoregions_conus}
\bibinfo{author}{Omernik, J.M.}, \bibinfo{year}{1987}.
\newblock \bibinfo{title}{Ecoregions of the conterminous united states}.
\newblock \bibinfo{journal}{Annals of the Association of American Geographers}
  \bibinfo{volume}{77}, \bibinfo{pages}{118--125}.
\newblock \DOIprefix\doi{10.1111/j.1467-8306.1987.tb00149.x}.
\bibitem[{Omernik and
  Griffith(2014)}]{omernik_griffith2014_ecoregions_framework}
\bibinfo{author}{Omernik, J.M.}, \bibinfo{author}{Griffith, G.E.},
  \bibinfo{year}{2014}.
\newblock \bibinfo{title}{Ecoregions of the conterminous united states:
  evolution of a hierarchical spatial framework}.
\newblock \bibinfo{journal}{Environmental Management} \bibinfo{volume}{54},
  \bibinfo{pages}{1249--1266}.
\newblock \DOIprefix\doi{10.1007/s00267-014-0364-1}.
\bibitem[{Pan et~al.(2025)Pan, Fan, Tjahjadi, Guan, Fu, Ye and
  Wang}]{pan2025vision}
\bibinfo{author}{Pan, C.}, \bibinfo{author}{Fan, X.},
  \bibinfo{author}{Tjahjadi, T.}, \bibinfo{author}{Guan, H.},
  \bibinfo{author}{Fu, L.}, \bibinfo{author}{Ye, Q.}, \bibinfo{author}{Wang,
  R.}, \bibinfo{year}{2025}.
\newblock \bibinfo{title}{Vision foundation model guided multi-modal fusion
  network for remote sensing semantic segmentation}.
\newblock \bibinfo{journal}{IEEE Journal of Selected Topics in Applied Earth
  Observations and Remote Sensing} .
\bibitem[{Paul and Gupta(2023)}]{paul2023_image_guided_dem_sr}
\bibinfo{author}{Paul, S.}, \bibinfo{author}{Gupta, A.}, \bibinfo{year}{2023}.
\newblock \bibinfo{title}{High-resolution multi-spectral image guided {DEM}
  super-resolution using sinkhorn regularized adversarial network}.
\newblock \bibinfo{journal}{arXiv preprint arXiv:2311.16490}
  \href{http://arxiv.org/abs/2311.16490}{{\tt arXiv:2311.16490}}.
\bibitem[{Perez et~al.(2018)Perez, Strub, de~Vries, Dumoulin and
  Courville}]{perez2018_film}
\bibinfo{author}{Perez, E.}, \bibinfo{author}{Strub, F.},
  \bibinfo{author}{de~Vries, H.}, \bibinfo{author}{Dumoulin, V.},
  \bibinfo{author}{Courville, A.C.}, \bibinfo{year}{2018}.
\newblock \bibinfo{title}{{FiLM}: Visual reasoning with a general conditioning
  layer}, in: \bibinfo{booktitle}{Proceedings of the {AAAI} Conference on
  Artificial Intelligence}, pp. \bibinfo{pages}{3942--3951}.
\newblock \URLprefix \url{https://arxiv.org/abs/1709.07871},
  \DOIprefix\doi{10.1609/aaai.v32i1.11671}.
\bibitem[{Perez et~al.(2022)Perez, Bourscheidt, Lopes, Takata, Ferreira and
  Boscolo}]{perez2022_veg_height_s2}
\bibinfo{author}{Perez, G.G.}, \bibinfo{author}{Bourscheidt, V.},
  \bibinfo{author}{Lopes, L.E.}, \bibinfo{author}{Takata, J.T.},
  \bibinfo{author}{Ferreira, P.A.}, \bibinfo{author}{Boscolo, D.},
  \bibinfo{year}{2022}.
\newblock \bibinfo{title}{Use of sentinel 2 imagery to estimate vegetation
  height in fragments of atlantic forest}.
\newblock \bibinfo{journal}{Ecological Informatics} \bibinfo{volume}{69},
  \bibinfo{pages}{101680}.
\newblock \DOIprefix\doi{10.1016/j.ecoinf.2022.101680}.
\bibitem[{Pingel et~al.(2013)Pingel, Clarke and
  McBride}]{pingel2013_improved_morphological_filter}
\bibinfo{author}{Pingel, T.J.}, \bibinfo{author}{Clarke, K.C.},
  \bibinfo{author}{McBride, W.A.}, \bibinfo{year}{2013}.
\newblock \bibinfo{title}{An improved simple morphological filter for the
  terrain classification of airborne {LIDAR} data}.
\newblock \bibinfo{journal}{ISPRS Journal of Photogrammetry and Remote Sensing}
  \bibinfo{volume}{77}, \bibinfo{pages}{21--30}.
\newblock \DOIprefix\doi{10.1016/j.isprsjprs.2012.12.002}.
\bibitem[{Qin et~al.(2021)Qin, Tan, Ma, Zhang and Li}]{qin2021_opengf}
\bibinfo{author}{Qin, N.}, \bibinfo{author}{Tan, W.}, \bibinfo{author}{Ma, L.},
  \bibinfo{author}{Zhang, D.}, \bibinfo{author}{Li, J.}, \bibinfo{year}{2021}.
\newblock \bibinfo{title}{{OpenGF}: An ultra-large-scale ground filtering
  dataset built upon open {ALS} point clouds around the world}.
\newblock \bibinfo{journal}{arXiv preprint arXiv:2101.09641}
  \href{http://arxiv.org/abs/2101.09641}{{\tt arXiv:2101.09641}}.
\bibitem[{Reed et~al.(2023)Reed, Gupta, Li, Brockman, Funk, Clipp, Keutzer,
  Candido, Uyttendaele and Darrell}]{reed2023_scalemae}
\bibinfo{author}{Reed, C.J.}, \bibinfo{author}{Gupta, R.}, \bibinfo{author}{Li,
  S.}, \bibinfo{author}{Brockman, S.}, \bibinfo{author}{Funk, C.},
  \bibinfo{author}{Clipp, B.}, \bibinfo{author}{Keutzer, K.},
  \bibinfo{author}{Candido, S.}, \bibinfo{author}{Uyttendaele, M.},
  \bibinfo{author}{Darrell, T.}, \bibinfo{year}{2023}.
\newblock \bibinfo{title}{{Scale-MAE}: A scale-aware masked autoencoder for
  multiscale geospatial representation learning}, in:
  \bibinfo{booktitle}{Proceedings of the {IEEE/CVF} International Conference on
  Computer Vision ({ICCV})}, pp. \bibinfo{pages}{4088--4099}.
\newblock \URLprefix
  \url{https://openaccess.thecvf.com/content/ICCV2023/html/Reed_Scale-MAE_A_Scale-Aware_Masked_Autoencoder_for_Multiscale_Geospatial_Representation_Learning_ICCV_2023_paper.html},
  \DOIprefix\doi{10.1109/ICCV51070.2023.00378}.
  \bibinfo{note}{arXiv:2212.14532}.
\bibitem[{Reichenbach et~al.(2018)Reichenbach, Rossi, Malamud, Mihir and
  Guzzetti}]{reichenbach2018_landslide_susceptibility_review}
\bibinfo{author}{Reichenbach, P.}, \bibinfo{author}{Rossi, M.},
  \bibinfo{author}{Malamud, B.D.}, \bibinfo{author}{Mihir, M.},
  \bibinfo{author}{Guzzetti, F.}, \bibinfo{year}{2018}.
\newblock \bibinfo{title}{A review of statistically-based landslide
  susceptibility models}.
\newblock \bibinfo{journal}{Earth-Science Reviews} \bibinfo{volume}{180},
  \bibinfo{pages}{60--91}.
\newblock \DOIprefix\doi{10.1016/j.earscirev.2018.03.001}.
\bibitem[{Rizzoli et~al.(2017)Rizzoli, Martone, Gonzalez, Wecklich,
  Borla~Tridon, Br{\"a}utigam, Bachmann, Schulze, Fritz, Huber, Wessel,
  Krieger, Zink and Moreira}]{rizzoli2017_tandemx_dem}
\bibinfo{author}{Rizzoli, P.}, \bibinfo{author}{Martone, M.},
  \bibinfo{author}{Gonzalez, C.}, \bibinfo{author}{Wecklich, C.},
  \bibinfo{author}{Borla~Tridon, D.}, \bibinfo{author}{Br{\"a}utigam, B.},
  \bibinfo{author}{Bachmann, M.}, \bibinfo{author}{Schulze, D.},
  \bibinfo{author}{Fritz, T.}, \bibinfo{author}{Huber, M.},
  \bibinfo{author}{Wessel, B.}, \bibinfo{author}{Krieger, G.},
  \bibinfo{author}{Zink, M.}, \bibinfo{author}{Moreira, A.},
  \bibinfo{year}{2017}.
\newblock \bibinfo{title}{Generation and performance assessment of the global
  {TanDEM-X} digital elevation model}.
\newblock \bibinfo{journal}{ISPRS Journal of Photogrammetry and Remote Sensing}
  \bibinfo{volume}{132}, \bibinfo{pages}{119--139}.
\newblock \DOIprefix\doi{10.1016/j.isprsjprs.2017.08.008}.
\bibitem[{Roberts et~al.(2017)Roberts, Bahn, Ciuti, Boyce, Elith,
  Guillera-Arroita, Hauenstein, Lahoz-Monfort, Schr{\"o}der, Thuiller, Warton,
  Wintle, Hartig and Dormann}]{roberts2017_spatial_cv_strategies}
\bibinfo{author}{Roberts, D.R.}, \bibinfo{author}{Bahn, V.},
  \bibinfo{author}{Ciuti, S.}, \bibinfo{author}{Boyce, M.S.},
  \bibinfo{author}{Elith, J.}, \bibinfo{author}{Guillera-Arroita, G.},
  \bibinfo{author}{Hauenstein, S.}, \bibinfo{author}{Lahoz-Monfort, J.J.},
  \bibinfo{author}{Schr{\"o}der, B.}, \bibinfo{author}{Thuiller, W.},
  \bibinfo{author}{Warton, D.I.}, \bibinfo{author}{Wintle, B.A.},
  \bibinfo{author}{Hartig, F.}, \bibinfo{author}{Dormann, C.F.},
  \bibinfo{year}{2017}.
\newblock \bibinfo{title}{Cross-validation strategies for data with temporal,
  spatial, hierarchical, or phylogenetic structure}.
\newblock \bibinfo{journal}{Ecography} \bibinfo{volume}{40},
  \bibinfo{pages}{913--929}.
\newblock \DOIprefix\doi{10.1111/ecog.02881}.
\bibitem[{Rodr{\'i}guez et~al.(2006)Rodr{\'i}guez, Morris and
  Belz}]{rodriguez2006_srtm_perf}
\bibinfo{author}{Rodr{\'i}guez, E.}, \bibinfo{author}{Morris, C.S.},
  \bibinfo{author}{Belz, J.E.}, \bibinfo{year}{2006}.
\newblock \bibinfo{title}{A global assessment of the srtm performance}.
\newblock \bibinfo{journal}{Photogrammetric Engineering \& Remote Sensing}
  \bibinfo{volume}{72}, \bibinfo{pages}{249--260}.
\newblock \DOIprefix\doi{10.14358/PERS.72.3.249}.
\bibitem[{Ronneberger et~al.(2015)Ronneberger, Fischer and
  Brox}]{ronneberger2015_unet}
\bibinfo{author}{Ronneberger, O.}, \bibinfo{author}{Fischer, P.},
  \bibinfo{author}{Brox, T.}, \bibinfo{year}{2015}.
\newblock \bibinfo{title}{{U-Net}: Convolutional networks for biomedical image
  segmentation}, in: \bibinfo{editor}{Navab, N.}, \bibinfo{editor}{Hornegger,
  J.}, \bibinfo{editor}{Wells, W.M.}, \bibinfo{editor}{Frangi, A.F.} (Eds.),
  \bibinfo{booktitle}{Medical Image Computing and Computer-Assisted
  Intervention -- {MICCAI} 2015}, \bibinfo{publisher}{Springer},
  \bibinfo{address}{Cham}. pp. \bibinfo{pages}{234--241}.
\newblock \DOIprefix\doi{10.1007/978-3-319-24574-4_28}.
\bibitem[{Ruiz-Lend{\'i}nez et~al.(2023)Ruiz-Lend{\'i}nez, Ariza-L{\'o}pez,
  Reinoso-Gordo, Ure{\~n}a-C{\'a}mara and
  Quesada-Real}]{ruizlendinez2023_dl4dem_review}
\bibinfo{author}{Ruiz-Lend{\'i}nez, J.J.}, \bibinfo{author}{Ariza-L{\'o}pez,
  F.J.}, \bibinfo{author}{Reinoso-Gordo, J.F.},
  \bibinfo{author}{Ure{\~n}a-C{\'a}mara, M.A.}, \bibinfo{author}{Quesada-Real,
  F.J.}, \bibinfo{year}{2023}.
\newblock \bibinfo{title}{Deep learning methods applied to digital elevation
  models: state of the art}.
\newblock \bibinfo{journal}{Geocarto International} \bibinfo{volume}{38},
  \bibinfo{pages}{2252389}.
\newblock \DOIprefix\doi{10.1080/10106049.2023.2252389}.
\bibitem[{Saksena and Merwade(2015)}]{saksena2015_dem_flood}
\bibinfo{author}{Saksena, S.}, \bibinfo{author}{Merwade, V.},
  \bibinfo{year}{2015}.
\newblock \bibinfo{title}{Incorporating the effect of dem resolution and
  accuracy for improved flood inundation mapping}.
\newblock \bibinfo{journal}{Journal of Hydrology} \bibinfo{volume}{530},
  \bibinfo{pages}{180--194}.
\newblock \DOIprefix\doi{10.1016/j.jhydrol.2015.09.069}.
\bibitem[{Simard et~al.(2024)Simard, Denbina, Marshak and
  Neumann}]{simard2024_radar_dem_evaluation}
\bibinfo{author}{Simard, M.}, \bibinfo{author}{Denbina, M.},
  \bibinfo{author}{Marshak, C.}, \bibinfo{author}{Neumann, M.},
  \bibinfo{year}{2024}.
\newblock \bibinfo{title}{A global evaluation of radar-derived digital
  elevation models: {SRTM}, {NASADEM}, and {GLO-30}}.
\newblock \bibinfo{journal}{Journal of Geophysical Research: Biogeosciences}
  \bibinfo{volume}{129}, \bibinfo{pages}{e2023JG007672}.
\newblock \DOIprefix\doi{10.1029/2023JG007672}.
\bibitem[{Sithole and Vosselman(2004)}]{sithole2004_filter_comparison}
\bibinfo{author}{Sithole, G.}, \bibinfo{author}{Vosselman, G.},
  \bibinfo{year}{2004}.
\newblock \bibinfo{title}{Experimental comparison of filter algorithms for
  bare-earth extraction from airborne laser scanning point clouds}.
\newblock \bibinfo{journal}{ISPRS Journal of Photogrammetry and Remote Sensing}
  \bibinfo{volume}{59}, \bibinfo{pages}{85--101}.
\newblock \DOIprefix\doi{10.1016/j.isprsjprs.2004.05.004}.
\bibitem[{Song and Jung(2023)}]{song2023_objectbased_groundfilter}
\bibinfo{author}{Song, H.}, \bibinfo{author}{Jung, J.}, \bibinfo{year}{2023}.
\newblock \bibinfo{title}{An object-based ground filtering of airborne {LiDAR}
  data for large-area {DTM} generation}.
\newblock \bibinfo{journal}{Remote Sensing} \bibinfo{volume}{15},
  \bibinfo{pages}{4105}.
\newblock \DOIprefix\doi{10.3390/rs15164105}.
\bibitem[{Sugarbaker et~al.(2014)Sugarbaker, Constance, Heidemann, Jason,
  Lukas, Saghy and Stoker}]{sugarbaker2014_3dep_circular1399}
\bibinfo{author}{Sugarbaker, L.J.}, \bibinfo{author}{Constance, E.W.},
  \bibinfo{author}{Heidemann, H.K.}, \bibinfo{author}{Jason, A.L.},
  \bibinfo{author}{Lukas, V.}, \bibinfo{author}{Saghy, D.L.},
  \bibinfo{author}{Stoker, J.M.}, \bibinfo{year}{2014}.
\newblock \bibinfo{title}{The {3D} Elevation Program initiative---A call for
  action}.
\newblock \bibinfo{type}{Circular} \bibinfo{number}{1399}. U.S. Geological
  Survey.
\newblock \URLprefix \url{https://pubs.usgs.gov/circ/1399/},
  \DOIprefix\doi{10.3133/cir1399}.
\bibitem[{Szwarcman et~al.(2024)Szwarcman, Roy, Fraccaro, G{\'i}slason,
  Blumenstiel, Ghosal, de~Oliveira, de~Sousa~Almeida, Sedona, Kang,
  Chakraborty, Wang, Gomes, Kumar, Truong, Godwin, Lee, Hsu, Asanjan, Mujeci,
  Shidham, Keenan, Arevalo, Li, Alemohammad, Olofsson, Hain, Kennedy, Zadrozny,
  Bell, Cavallaro, Watson, Maskey, Ramachandran and
  Bernabe~Moreno}]{szwarcman2024_prithvi_eo2}
\bibinfo{author}{Szwarcman, D.}, \bibinfo{author}{Roy, S.},
  \bibinfo{author}{Fraccaro, P.}, \bibinfo{author}{G{\'i}slason, {\TH}.E.},
  \bibinfo{author}{Blumenstiel, B.}, \bibinfo{author}{Ghosal, R.},
  \bibinfo{author}{de~Oliveira, P.H.}, \bibinfo{author}{de~Sousa~Almeida,
  J.L.}, \bibinfo{author}{Sedona, R.}, \bibinfo{author}{Kang, Y.},
  \bibinfo{author}{Chakraborty, S.}, \bibinfo{author}{Wang, S.},
  \bibinfo{author}{Gomes, C.}, \bibinfo{author}{Kumar, A.},
  \bibinfo{author}{Truong, M.}, \bibinfo{author}{Godwin, D.},
  \bibinfo{author}{Lee, H.}, \bibinfo{author}{Hsu, C.Y.},
  \bibinfo{author}{Asanjan, A.A.}, \bibinfo{author}{Mujeci, B.},
  \bibinfo{author}{Shidham, D.}, \bibinfo{author}{Keenan, T.},
  \bibinfo{author}{Arevalo, P.}, \bibinfo{author}{Li, W.},
  \bibinfo{author}{Alemohammad, H.}, \bibinfo{author}{Olofsson, P.},
  \bibinfo{author}{Hain, C.}, \bibinfo{author}{Kennedy, R.},
  \bibinfo{author}{Zadrozny, B.}, \bibinfo{author}{Bell, D.},
  \bibinfo{author}{Cavallaro, G.}, \bibinfo{author}{Watson, C.},
  \bibinfo{author}{Maskey, M.}, \bibinfo{author}{Ramachandran, R.},
  \bibinfo{author}{Bernabe~Moreno, J.}, \bibinfo{year}{2024}.
\newblock \bibinfo{title}{Prithvi-{EO}-2.0: A versatile multi-temporal
  foundation model for earth observation applications}.
\newblock \URLprefix \url{https://arxiv.org/abs/2412.02732},
  \DOIprefix\doi{10.48550/arXiv.2412.02732},
  \href{http://arxiv.org/abs/2412.02732}{{\tt arXiv:2412.02732}}.
  \bibinfo{note}{arXiv preprint}.
\bibitem[{Torres et~al.(2012)Torres, Snoeij, Geudtner, Bibby, Davidson, Attema,
  Potin, Rommen, Floury, Brown, Navas-Traver, Deghaye, Duesmann, Rosich,
  Miranda, Bruno, {L'Abbate}, Croci, Pietropaolo, Huchler and
  Rostan}]{torres2012_sentinel1_mission}
\bibinfo{author}{Torres, R.}, \bibinfo{author}{Snoeij, P.},
  \bibinfo{author}{Geudtner, D.}, \bibinfo{author}{Bibby, D.},
  \bibinfo{author}{Davidson, M.}, \bibinfo{author}{Attema, E.},
  \bibinfo{author}{Potin, P.}, \bibinfo{author}{Rommen, B.},
  \bibinfo{author}{Floury, N.}, \bibinfo{author}{Brown, M.},
  \bibinfo{author}{Navas-Traver, I.}, \bibinfo{author}{Deghaye, P.},
  \bibinfo{author}{Duesmann, B.}, \bibinfo{author}{Rosich, B.},
  \bibinfo{author}{Miranda, N.}, \bibinfo{author}{Bruno, C.},
  \bibinfo{author}{{L'Abbate}, M.}, \bibinfo{author}{Croci, R.},
  \bibinfo{author}{Pietropaolo, A.}, \bibinfo{author}{Huchler, M.},
  \bibinfo{author}{Rostan, F.}, \bibinfo{year}{2012}.
\newblock \bibinfo{title}{The {Sentinel-1} mission for {GMES} operational
  services}.
\newblock \bibinfo{journal}{Remote Sensing of Environment}
  \bibinfo{volume}{120}, \bibinfo{pages}{9--24}.
\newblock \DOIprefix\doi{10.1016/j.rse.2011.05.028}.
\bibitem[{Tseng et~al.(2023)Tseng, Cartuyvels, Zvonkov, Purohit, Rolnick and
  Kerner}]{tseng2023_presto}
\bibinfo{author}{Tseng, G.}, \bibinfo{author}{Cartuyvels, R.},
  \bibinfo{author}{Zvonkov, I.}, \bibinfo{author}{Purohit, M.},
  \bibinfo{author}{Rolnick, D.}, \bibinfo{author}{Kerner, H.},
  \bibinfo{year}{2023}.
\newblock \bibinfo{title}{Lightweight, pre-trained transformers for remote
  sensing timeseries}.
\newblock \bibinfo{journal}{arXiv preprint arXiv:2304.14065}
  \DOIprefix\doi{10.48550/arXiv.2304.14065}.
\bibitem[{{U.S. Environmental Protection
  Agency}(2025)}]{epa_nars_ecoregions_page}
\bibinfo{author}{{U.S. Environmental Protection Agency}}, \bibinfo{year}{2025}.
\newblock \bibinfo{title}{Ecoregions used in the national aquatic resource
  surveys}.
\newblock \bibinfo{howpublished}{Web page}.
\newblock \URLprefix
  \url{https://www.epa.gov/national-aquatic-resource-surveys/ecoregions-used-national-aquatic-resource-surveys}.
  \bibinfo{note}{last updated 2025-11-12. Accessed: 2026-02-18}.
\bibitem[{{U.S. Geological Survey}(2026)}]{usgs_3dep_quality_levels}
\bibinfo{author}{{U.S. Geological Survey}}, \bibinfo{year}{2026}.
\newblock \bibinfo{title}{{Topographic Data Quality Levels (QLs)}}.
\newblock
  \bibinfo{howpublished}{\url{https://www.usgs.gov/3d-elevation-program/topographic-data-quality-levels-qls}}.
\bibitem[{Vosselman(2000)}]{vosselman2000_slope_based_filter}
\bibinfo{author}{Vosselman, G.}, \bibinfo{year}{2000}.
\newblock \bibinfo{title}{Slope based filtering of laser altimetry data}, in:
  \bibinfo{booktitle}{International Archives of Photogrammetry and Remote
  Sensing (IAPRS)}, pp. \bibinfo{pages}{935--942}.
\bibitem[{de~Vries et~al.(2017)de~Vries, Strub, Mary, Larochelle, Pietquin and
  Courville}]{devries2017_modulating_early_visual}
\bibinfo{author}{de~Vries, H.}, \bibinfo{author}{Strub, F.},
  \bibinfo{author}{Mary, J.}, \bibinfo{author}{Larochelle, H.},
  \bibinfo{author}{Pietquin, O.}, \bibinfo{author}{Courville, A.C.},
  \bibinfo{year}{2017}.
\newblock \bibinfo{title}{Modulating early visual processing by language}, in:
  \bibinfo{booktitle}{Advances in Neural Information Processing Systems}, pp.
  \bibinfo{pages}{6594--6604}.
\newblock \URLprefix
  \url{https://papers.nips.cc/paper_files/paper/2017/file/6fab6e3aa34248ec1e34a4aeedecddc8-Paper.pdf}.
\bibitem[{Wang and Zhang(2016)}]{wang2016_scanline_groundfilter}
\bibinfo{author}{Wang, L.}, \bibinfo{author}{Zhang, Y.}, \bibinfo{year}{2016}.
\newblock \bibinfo{title}{{LiDAR} ground filtering algorithm for urban areas
  using scan line based segmentation}.
\newblock \bibinfo{journal}{arXiv preprint arXiv:1603.00912}
  \href{http://arxiv.org/abs/1603.00912}{{\tt arXiv:1603.00912}}.
\bibitem[{Wickham et~al.(2021)Wickham, Stehman, Sorenson, Gass and
  Dewitz}]{wickham2021_nlcd2016_accuracy}
\bibinfo{author}{Wickham, J.}, \bibinfo{author}{Stehman, S.V.},
  \bibinfo{author}{Sorenson, D.G.}, \bibinfo{author}{Gass, L.},
  \bibinfo{author}{Dewitz, J.A.}, \bibinfo{year}{2021}.
\newblock \bibinfo{title}{Thematic accuracy assessment of the {NLCD} 2016 land
  cover for the conterminous {United States}}.
\newblock \bibinfo{journal}{Remote Sensing of Environment}
  \bibinfo{volume}{257}, \bibinfo{pages}{112357}.
\newblock \DOIprefix\doi{10.1016/j.rse.2021.112357}.
\bibitem[{Yamazaki et~al.(2017)Yamazaki, Ikeshima, Sosa, Bates, Allen and
  Pavelsky}]{yamazaki2017_merit_dem}
\bibinfo{author}{Yamazaki, D.}, \bibinfo{author}{Ikeshima, D.},
  \bibinfo{author}{Sosa, J.}, \bibinfo{author}{Bates, P.D.},
  \bibinfo{author}{Allen, G.H.}, \bibinfo{author}{Pavelsky, T.M.},
  \bibinfo{year}{2017}.
\newblock \bibinfo{title}{A high-accuracy map of global terrain elevations}.
\newblock \bibinfo{journal}{Geophysical Research Letters} \bibinfo{volume}{44},
  \bibinfo{pages}{5844--5853}.
\newblock \DOIprefix\doi{10.1002/2017GL072874}.
\bibitem[{Yao et~al.(2024)Yao, Tan, Wang, Zhang, Liu and
  Yang}]{yao2024_terrain_icesat2_s1s2}
\bibinfo{author}{Yao, S.}, \bibinfo{author}{Tan, K.}, \bibinfo{author}{Wang,
  Y.}, \bibinfo{author}{Zhang, W.}, \bibinfo{author}{Liu, S.},
  \bibinfo{author}{Yang, J.}, \bibinfo{year}{2024}.
\newblock \bibinfo{title}{Estimating terrain elevations at 10~m resolution by
  integrating random forest machine learning model and {ICESat}-2,
  {Sentinel}-1, and {Sentinel}-2 satellite remotely sensed data}.
\newblock \bibinfo{journal}{International Journal of Applied Earth Observation
  and Geoinformation} \bibinfo{volume}{133}, \bibinfo{pages}{104010}.
\newblock \DOIprefix\doi{10.1016/j.jag.2024.104010}.
\bibitem[{Yin et~al.(2022)Yin, Lewis and G{\'o}mez-Dans}]{yin2022_siac}
\bibinfo{author}{Yin, F.}, \bibinfo{author}{Lewis, P.E.},
  \bibinfo{author}{G{\'o}mez-Dans, J.L.}, \bibinfo{year}{2022}.
\newblock \bibinfo{title}{Bayesian atmospheric correction over land:
  Sentinel-2/msi and landsat 8/oli}.
\newblock \bibinfo{journal}{Geoscientific Model Development}
  \bibinfo{volume}{15}, \bibinfo{pages}{7933--7976}.
\newblock \DOIprefix\doi{10.5194/gmd-15-7933-2022}.
\bibitem[{Zanaga et~al.(2021)Zanaga, Van De~Kerchove, De~Keersmaecker,
  Souverijns, Brockmann, Quast, Wevers, Grosu, Paccini, Vergnaud, Cartus,
  Santoro, Fritz, Georgieva, Lesiv, Carter, Herold, Li, Tsendbazar, Ramoino and
  Arino}]{zanaga2021_worldcover_v100}
\bibinfo{author}{Zanaga, D.}, \bibinfo{author}{Van De~Kerchove, R.},
  \bibinfo{author}{De~Keersmaecker, W.}, \bibinfo{author}{Souverijns, N.},
  \bibinfo{author}{Brockmann, C.}, \bibinfo{author}{Quast, R.},
  \bibinfo{author}{Wevers, J.}, \bibinfo{author}{Grosu, A.},
  \bibinfo{author}{Paccini, A.}, \bibinfo{author}{Vergnaud, S.},
  \bibinfo{author}{Cartus, O.}, \bibinfo{author}{Santoro, M.},
  \bibinfo{author}{Fritz, S.}, \bibinfo{author}{Georgieva, I.},
  \bibinfo{author}{Lesiv, M.}, \bibinfo{author}{Carter, S.},
  \bibinfo{author}{Herold, M.}, \bibinfo{author}{Li, L.},
  \bibinfo{author}{Tsendbazar, N.E.}, \bibinfo{author}{Ramoino, F.},
  \bibinfo{author}{Arino, O.}, \bibinfo{year}{2021}.
\newblock \bibinfo{title}{{ESA WorldCover 10 m 2020 v100}}.
\newblock \URLprefix \url{https://doi.org/10.5281/zenodo.5571936},
  \DOIprefix\doi{10.5281/zenodo.5571936}.
\bibitem[{Zhang et~al.(2003)Zhang, Chen, Whitman, Shyu, Yan and
  Zhang}]{zhang2003_progressive_morphological_filter}
\bibinfo{author}{Zhang, K.}, \bibinfo{author}{Chen, S.C.},
  \bibinfo{author}{Whitman, D.}, \bibinfo{author}{Shyu, M.L.},
  \bibinfo{author}{Yan, J.}, \bibinfo{author}{Zhang, C.}, \bibinfo{year}{2003}.
\newblock \bibinfo{title}{A progressive morphological filter for removing
  nonground measurements from airborne {LIDAR} data}.
\newblock \bibinfo{journal}{IEEE Transactions on Geoscience and Remote Sensing}
  \bibinfo{volume}{41}, \bibinfo{pages}{872--882}.
\newblock \DOIprefix\doi{10.1109/TGRS.2003.810682}.
\bibitem[{Zhang et~al.(2016)Zhang, Qi, Wan, Wang, Xie, Wang and
  Yan}]{zhang2016_cloth_simulation_filter}
\bibinfo{author}{Zhang, W.}, \bibinfo{author}{Qi, J.}, \bibinfo{author}{Wan,
  P.}, \bibinfo{author}{Wang, H.}, \bibinfo{author}{Xie, D.},
  \bibinfo{author}{Wang, X.}, \bibinfo{author}{Yan, G.}, \bibinfo{year}{2016}.
\newblock \bibinfo{title}{An easy-to-use airborne {LiDAR} data filtering method
  based on cloth simulation}.
\newblock \bibinfo{journal}{Remote Sensing} \bibinfo{volume}{8},
  \bibinfo{pages}{501}.
\newblock \DOIprefix\doi{10.3390/rs8060501}.
\bibitem[{Zhang et~al.(2022)Zhang, Yu and
  Zhu}]{zhang2022_terrain_feature_aware_dem_sr}
\bibinfo{author}{Zhang, Y.}, \bibinfo{author}{Yu, W.}, \bibinfo{author}{Zhu,
  D.}, \bibinfo{year}{2022}.
\newblock \bibinfo{title}{Terrain feature-aware deep learning network for
  digital elevation model superresolution}.
\newblock \bibinfo{journal}{ISPRS Journal of Photogrammetry and Remote Sensing}
  \bibinfo{volume}{189}, \bibinfo{pages}{143--162}.
\newblock \DOIprefix\doi{10.1016/j.isprsjprs.2022.04.028}.
\bibitem[{Zheng et~al.(2023)Zheng, Bao and Yin}]{zheng2023_dem_sr_transformer}
\bibinfo{author}{Zheng, X.}, \bibinfo{author}{Bao, Z.}, \bibinfo{author}{Yin,
  Q.}, \bibinfo{year}{2023}.
\newblock \bibinfo{title}{Terrain self-similarity-based transformer for
  generating super resolution {DEMs}}.
\newblock \bibinfo{journal}{Remote Sensing} \bibinfo{volume}{15},
  \bibinfo{pages}{1954}.
\newblock \DOIprefix\doi{10.3390/rs15071954}.

\end{thebibliography}

\newpage
\appendix
\section{Supplementary Materials}
\label{sec:appendix}

\makeatletter
\@addtoreset{table}{section}
\@addtoreset{figure}{section}
\@addtoreset{equation}{section}
\makeatother
\renewcommand{\thetable}{\Alph{section}.\arabic{table}}
\renewcommand{\thefigure}{\Alph{section}.\arabic{figure}}
\renewcommand{\theequation}{\Alph{section}.\arabic{equation}}
\setcounter{table}{0}
\setcounter{figure}{0}
\setcounter{equation}{0}

\subsection{AOI selection and 3DEP reference-source metadata}
\label{app:3dep_provenance}
This appendix provides supporting details on AOI selection, nominal temporal alignment, and 3DEP reference-source metadata, complementing the study design described in Section~\ref{sec:study_data_design}.
\subsubsection{Nominal temporal alignment year}
\label{app:3dep_alignment_year}
This study combines elevation and Earth-observation products whose acquisition periods are not strictly coincident. The Copernicus DEM GLO-30 is a static global elevation product primarily derived from TanDEM-X acquisitions in the 2010s, whereas Sentinel-1/2 composites and AlphaEarth embeddings were represented as annual or annualized auxiliary layers. We therefore adopted 2018 as the nominal temporal alignment year. This year provides stable overlap among Sentinel-1, Sentinel-2A, Sentinel-2B, and AlphaEarth, while also corresponding to a relatively large number of high-resolution 3DEP source metadata records.

The 2018 date should be interpreted as a nominal alignment and candidate-selection year, not as an assertion that all 3DEP reference pixels were acquired in 2018. The 3DEP reference used for training and evaluation was downloaded as the static GEE \texttt{USGS/3DEP/10m} seamless raster, whereas acquisition-year and quality-level information were characterized separately using 3DEP source metadata.
\subsubsection{AOI sampling frame from 3DEP source-project metadata}
\label{app:3dep_candidate_selection}
Candidate regions were initialized using the GEE 3DEP spatial metadata asset \texttt{USGS/3DEP/10m\_metadata}, which provides source metadata for the 3DEP 10\,m DEM asset, including project identifiers, quality levels, acquisition dates, production methods, and source extents \citep{gee_3dep_10m_metadata}. We first filtered the metadata records by \texttt{s\_date = 2018}. In the GEE schema, \texttt{s\_date} is the data source date; for high-resolution source data, it corresponds to the collection year of the base elevation data, and for multi-year projects it represents the earliest acquisition year \citep{gee_3dep_10m_metadata}.

We then removed high-latitude records and records dominated by bare/sparse or snow/ice classes in ESA WorldCover \citep{zanaga2021_worldcover_v100}, to reduce potential complications from persistent snow, ice, or unstable bare-surface conditions. Redundant overlapping records were also filtered to reduce spatial duplication. This process produced 76 candidate project coverage areas for AOI placement.
\subsubsection{AOI generation and final AOI set}
\label{app:aoi_generation}
The target AOI size was approximately $1000~\mathrm{km}^{2}$. For each of the 76 candidate project coverage areas, we placed one square AOI of approximately $1000~\mathrm{km}^{2}$ where possible. For project coverage areas large enough to accommodate two nearly non-overlapping samples, two AOIs were placed. If a $1000~\mathrm{km}^{2}$ square could not be placed within the coverage area under the implemented constraints, the available project coverage area was retained as the AOI.

We then retained AOIs assigned to the CONUS NARS Level-1 ecoregion mask \citep{epa_nars_ecoregions_page} and removed out-of-mask candidates, including Alaska and Puerto Rico cases. This yielded the final set of 113 AOIs. Of these, 107 are approximately $1000~\mathrm{km}^{2}$, whereas six differ from the target size because the available project coverage area was retained. These six AOIs have areas of approximately 261, 438, 1011, 1023, 1149, and $1554~\mathrm{km}^{2}$.
\subsubsection{3DEP reference raster used for supervision}
\label{app:3dep_reference_raster}
The terrain reference used for model supervision was the GEE \texttt{USGS/3DEP/10m} seamless DEM raster. For each AOI, this raster was clipped to the AOI extent and used as the 10\,m 3DEP DTM reference. The raster download itself was not filtered by acquisition year; therefore, the reference should be described as a seamless 3DEP terrain product, not as a strictly single-year 2018 DTM \citep{gee_3dep_10m_metadata}.

This distinction is important because the AOI selection and the reference raster represent two different uses of 3DEP information. The AOI sampling frame was initialized from 3DEP metadata records with \texttt{s\_date = 2018}, but the candidate project coverage areas were represented by the bounding extents of those metadata geometries rather than by exact source-acquisition polygons. The final AOIs were then placed within these coverage areas. Consequently, the final AOIs are not guaranteed to be fully covered by a single 2018 source project. An AOI may intersect 3DEP source metadata records from 2018 and from other acquisition years, especially where source projects overlap, newer lidar collections update portions of older coverage, or the metadata bounding extent is broader than the source footprint.

For this reason, all reported errors should be interpreted as errors relative to the 3DEP reference product rather than absolute errors relative to an independently observed bare-earth surface. Local reference-source heterogeneity may contribute to measured errors, but all models were trained and evaluated against the same 3DEP seamless raster for each AOI.
\subsubsection{Meaning of 3DEP lidar quality levels}
\label{app:3dep_quality_levels}
WESM (Work-unit Extent Spatial Metadata) quality-level labels provide a compact indication of 3DEP lidar source-data quality. In the 3DEP Lidar Base Specification, quality levels are defined primarily by nominal pulse spacing or pulse density and vertical positional accuracy \citep{usgs_3dep_quality_levels}. QL1 and QL2 have the same nominal vertical accuracy requirement, with RMSEz of 10 cm, but differ in sampling density: QL1 requires nominal pulse spacing no greater than 0.35\,m, or at least 8 points m$^{-2}$, whereas QL2 requires nominal pulse spacing no greater than 0.71\,m, or at least 2 points m$^{-2}$. QL3 has lower requirements, with RMSEz of 20 cm and nominal pulse density of at least 0.5 points m$^{-2}$ \citep{usgs_3dep_quality_levels}. Thus, QL should be interpreted as a source-data quality indicator that combines sampling density and vertical accuracy requirements, not simply as a point-density label.

At the same time, QL should not be interpreted as a complete description of the final rasterized DTM quality. QL summarizes documented source-data requirements at the acquisition/project level, whereas the 3DEP raster used here reflects additional project-specific processing, including point classification, ground filtering, rasterization, quality control, and integration into the seamless national elevation product. These processing details are not consistently recoverable from WESM at the level needed to reconstruct the exact terrain-filtering workflow for each AOI. We therefore use QL as a documented source-data quality indicator, while treating project-level processing differences as part of the reference uncertainty inherent in the 3DEP product. Records marked as ``Other'' in our summaries (Fig.~\ref{fig:app_3dep_yearql}) correspond to missing, legacy, or nonstandard QL labels.
\subsubsection{WESM-based 3DEP source-metadata summary}
\label{app:wesm_provenance}
Because the final AOIs were not guaranteed to correspond to a single 3DEP source project, and because the supervision target was the GEE seamless 3DEP raster, we summarized AOI-intersecting source metadata using the USGS 3DEP WESM. This analysis was designed to characterize the range of source records that could contribute to reference heterogeneity at the AOI scale, including collection date, quality level, production method, and project identity.

For each final AOI, we intersected the AOI footprint with WESM project footprints and summarized the set of intersecting records. This overlay is an AOI-level source-metadata summary, not pixel-level source attribution for the seamless 3DEP raster. The fact that a WESM record intersects an AOI does not necessarily imply that all pixels in that AOI's 3DEP raster were generated from that project. Conversely, an AOI may be dominated by one source project while still intersecting older, newer, or adjacent WESM records. Because the downloaded GEE raster does not provide a per-pixel source-project band, the exact source project selected for each pixel cannot be determined from this overlay alone.

Table~\ref{tab:app_3dep_provenance} summarizes the WESM-derived source metadata by ecoregion. The collection-start year ranges in the table are ranges of AOI-intersecting WESM records and should not be interpreted as the exact source-year range of the raster pixels used for model supervision.
{
\begin{table}[!b]\centering
\caption{AOI-level 3DEP source-metadata summary derived from USGS WESM. Values summarize WESM records intersecting the final AOI footprints, not pixel-level source attribution for the seamless 3DEP raster. Collection-start years denote the range of WESM source collection-start years intersecting each ecoregion. Quality-level counts indicate the number of AOIs intersecting at least one WESM record of each QL; therefore, counts can sum to more than the number of AOIs because an AOI can intersect multiple WESM records. Project counts are distinct WESM project identifiers within each ecoregion; some projects span multiple ecoregions, so the column sum exceeds the 187 distinct project identifiers intersecting the full AOI set.}
\label{tab:app_3dep_provenance}
\small
\setlength{\tabcolsep}{4pt}
\resizebox{\textwidth}{!}{%
\begin{tabular}{lcccc}
\toprule
Ecoregion & AOIs & Collection-start years & Quality levels (AOIs) & Intersecting project IDs \\
\midrule
Coastal Plains & 29 & 2002--2024 & QL1 (17), QL2 (20), QL3 (1) & 63 \\
Northern Appalachians & 4 & 2005--2024 & QL1 (1), QL2 (4), QL3 (2) & 8 \\
Southern Appalachians & 5 & 2006--2023 & QL1 (1), QL2 (5) & 13 \\
Southern Plains & 28 & 2006--2024 & QL1 (1), QL2 (28), QL3 (3) & 24 \\
Temperate Plains & 6 & 2006--2022 & QL1 (3), QL2 (6), QL3 (1) & 19 \\
Upper Midwest & 9 & 2013--2022 & QL1 (2), QL2 (9), QL3 (2) & 14 \\
Western Mountains & 13 & 2006--2024 & QL1 (13), QL2 (9) & 35 \\
Xeric & 19 & 2003--2024 & QL1 (15), QL2 (19) & 31 \\
\midrule
\textbf{All} & \textbf{113} & 2002--2024 & --- & \textbf{187} (distinct) \\
\bottomrule
\end{tabular}}
\end{table}
}
\subsubsection{Distribution of AOI-intersecting collection years and quality levels}
\label{app:wesm_yearql}
Fig.~\ref{fig:app_3dep_yearql} shows the distribution of distinct WESM project identifiers intersecting the final AOI footprints, grouped by collection-start year and lidar quality level. The distribution is concentrated near the nominal 2018 alignment year, but also includes older legacy records and newer records. Because the GEE seamless 3DEP raster used for supervision provides elevation values but not a per-pixel source-project or acquisition-year band, the effective source year of each supervision pixel cannot be resolved from the raster and WESM overlay alone. We therefore use WESM as an AOI-level source-metadata summary rather than as pixel-level source attribution. Under this interpretation, the presence of older AOI-intersecting records indicates metadata heterogeneity in the 3DEP reference environment, but does not imply that the 3DEP raster pixels used for supervision are dominated by those older sources. Older records may reflect overlapping project metadata, legacy coverage, updated source projects, or metadata extents that are broader than the effective source footprint.
{
\begin{figure}[ht]\centering
\includegraphics[width=\linewidth]{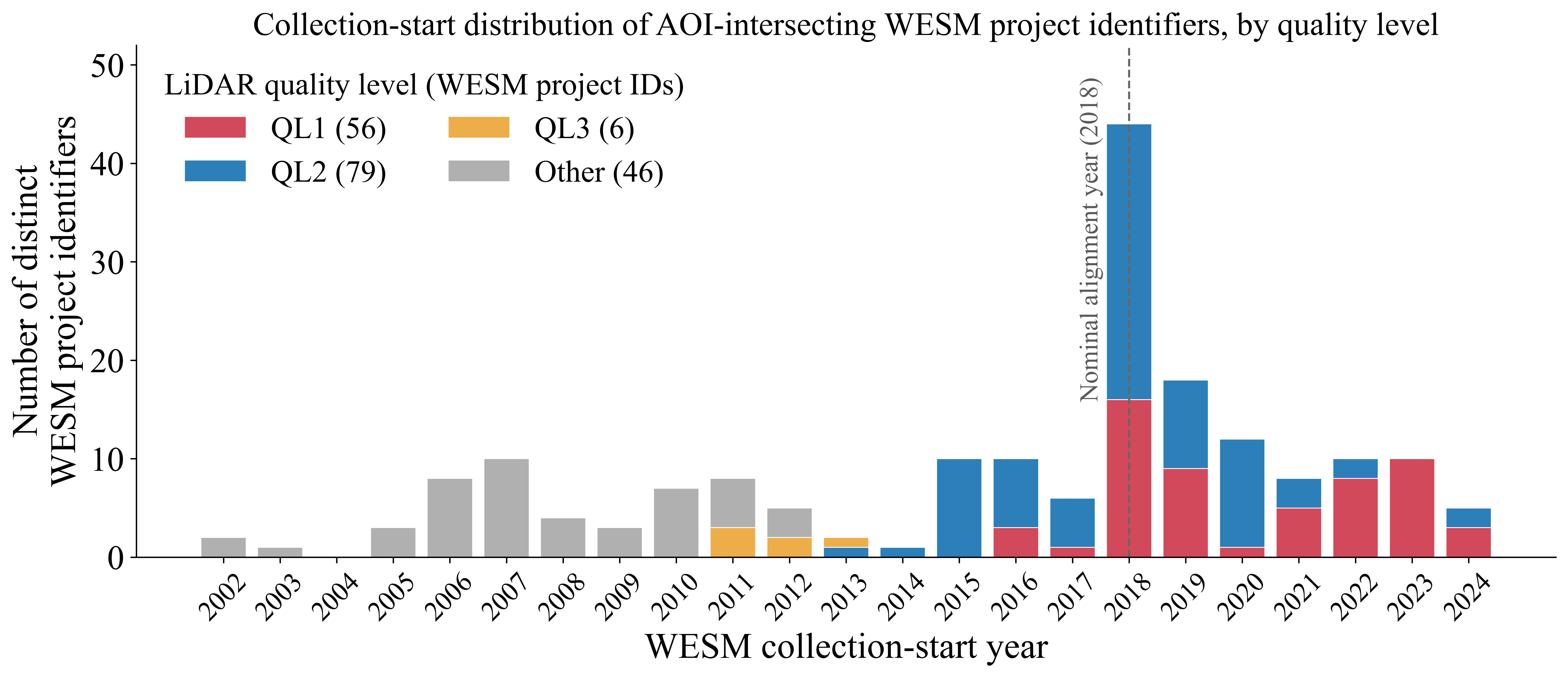}
\caption{Distribution of AOI-intersecting WESM project identifiers by collection-start year and lidar quality level. The 187 records shown here are distinct WESM project identifiers intersecting the final 113 AOI footprints. The dashed line marks the nominal 2018 alignment year used for candidate-region initialization. Counts should be interpreted as AOI-level source metadata rather than pixel-level source attribution for the seamless 3DEP raster. Older, legacy, or lower-quality records indicate intersecting metadata heterogeneity and do not imply that the supervision raster is dominated by those sources. ``Other'' denotes WESM records with missing, legacy, or nonstandard quality-level labels.}
\label{fig:app_3dep_yearql}
\end{figure}
}
\subsubsection{Relationship between 3DEP source metadata and per-AOI RMSE}
\label{app:wesm_error_diagnostic}
To further address whether regional differences in error could be related to different 3DEP source projects, sensors, or processing workflows, we compared per-AOI RMSE with AOI-level 3DEP source-metadata indicators derived from WESM. This diagnostic was designed to test whether simple source-metadata descriptors provide a straightforward explanation for the observed regional error patterns. We used two interpretable indicators: (i) the mean collection-start year of WESM records intersecting each AOI, used here as an AOI-level proxy for 3DEP source-acquisition timing, and (ii) whether each AOI intersects at least one QL1 WESM record, used as a coarse indicator of documented lidar source-data quality. These indicators summarize AOI-level metadata context and should not be interpreted as pixel-level source attribution for the seamless 3DEP raster.

Fig.~\ref{fig:app_3dep_uncertainty} shows the results. First, per-AOI RMSE from the DualBranch-FiLM (DEM+AE) model under LOEO evaluation shows only a weak association with the mean WESM collection-start year (slope $= +0.07\,\mathrm{m\,yr}^{-1}$, 95\% CI $[-0.07, +0.22]$; Pearson $r = 0.09$, n.s.). This indicates that the observed RMSE pattern is not strongly explained by this WESM-based proxy for 3DEP source-acquisition timing.

Second, AOIs intersecting at least one QL1 WESM record show higher RMSE in the pooled comparison. However, this apparent QL1/non-QL1 contrast is largely reduced when AOIs are compared within ecoregion groups. This indicates that the pooled quality-level contrast is confounded with regional terrain difficulty: QL1 records are more common in high-relief or otherwise challenging ecoregions, where DTM-refinement RMSE is also higher.

These diagnostics indicate that per-AOI RMSE in this benchmark is not primarily explained by the two simple WESM-derived indicators considered here: source-acquisition timing and QL1 intersection status. This does not mean that 3DEP source heterogeneity is irrelevant; acquisition year, lidar quality, project identity, and local processing workflows remain part of the reference uncertainty affecting absolute RMSE magnitudes. However, the observed RMSE patterns do not appear to be dominated by these metadata indicators. Moreover, because all model configurations are evaluated on the same AOIs against the same 3DEP reference raster within each AOI, this source heterogeneity is shared across the paired model comparisons. Therefore, the main conclusion that AlphaEarth embeddings provide useful auxiliary context is unlikely to be a systematic artifact of regional differences in 3DEP source metadata alone.
{
\begin{figure}[t]\centering
\includegraphics[width=\linewidth]{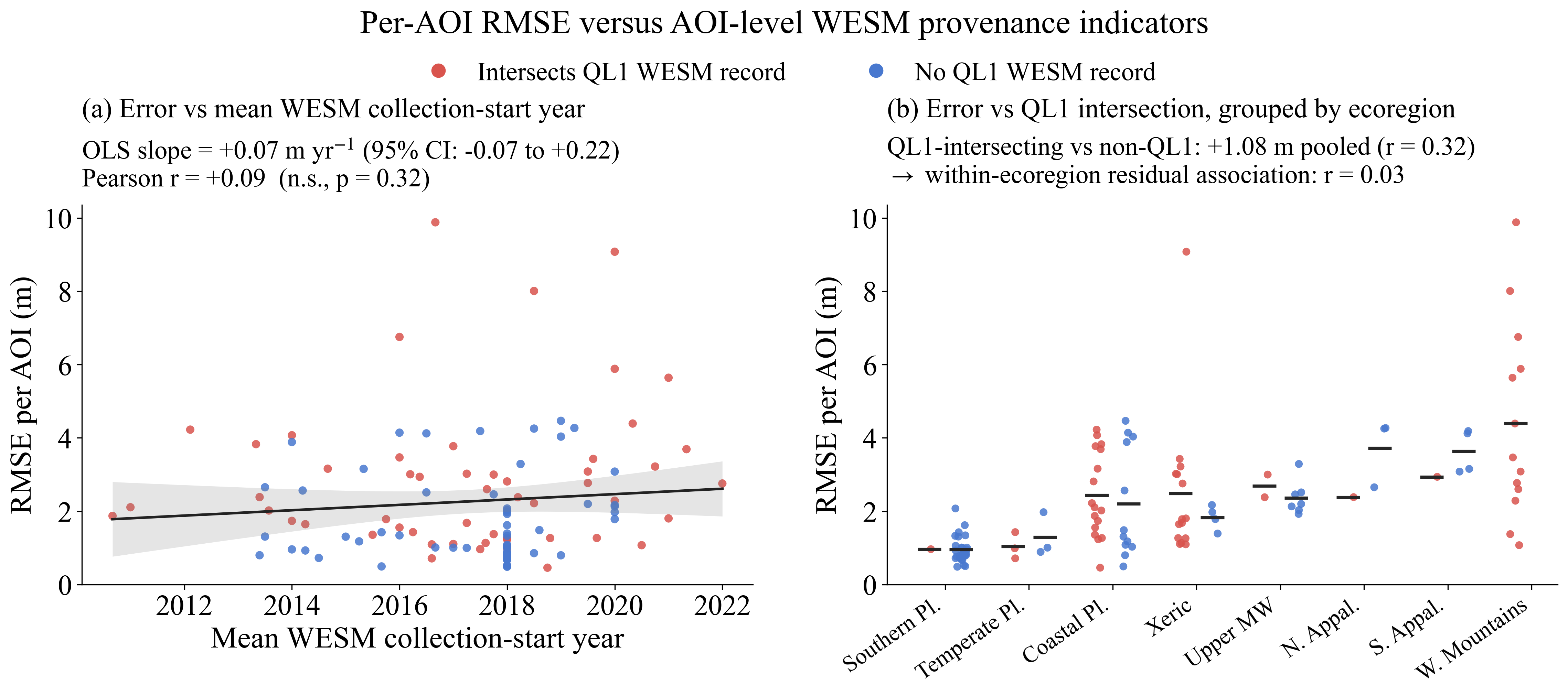}
\caption{Per-AOI RMSE versus AOI-level 3DEP source-metadata indicators derived from WESM ($n=113$). RMSE is computed from the DualBranch-FiLM (DEM+AE) model under LOEO evaluation. (a) RMSE versus the mean collection-start year of AOI-intersecting WESM records, used as a proxy for 3DEP source-acquisition timing. The weak association (slope $= +0.07\,\mathrm{m\,yr}^{-1}$, 95\% CI $[-0.07, +0.22]$; Pearson $r = 0.09$, n.s.) suggests that source-acquisition timing does not strongly explain the observed RMSE pattern. (b) RMSE by ecoregion and QL1-intersection status; QL1 intersection is used as a coarse indicator of documented lidar source-data quality. The pooled QL1/non-QL1 contrast is reduced after ecoregion grouping, suggesting that the apparent quality-level difference is largely confounded with regional terrain difficulty. These diagnostics are AOI-level metadata associations, not pixel-level source attribution for the seamless 3DEP raster.}
\label{fig:app_3dep_uncertainty}
\end{figure}
}

\clearpage
\subsection{Fusion-architecture details and FiLM-operator ablation}
\label{app:repro_impl}
This appendix documents the fusion-design details supporting the main
DualBranch-FiLM experiments.

We first report a capacity-matched ablation of
DualBranch bottleneck integration operators for the DEM+AE setting
(Table~\ref{tab:capacity_matched}), which motivates the LinearFiLM operator
used as the default DualBranch-FiLM configuration in the main experiments.
We then provide layer-by-layer specifications of the three fusion architectures
(Tables~\ref{tab:app_fusion_arch_naiveconcat}--\ref{tab:app_fusion_arch_dualbranch}).

\subsubsection{Capacity-matched modulation-operator ablation}
We compare several bottleneck integration operators while keeping the
DEM-centric backbone and the input setting fixed to DEM+AE. This ablation
isolates how the auxiliary AlphaEarth features are introduced at the DEM
bottleneck, rather than changes in input data, backbone capacity, or training
protocol. The DEM-only residual model and NaiveConcat are included as
reference configurations. Parameter counts are matched within $\pm$1.43\%,
and DualBranch-FiLM uses fewer FLOPs than NaiveConcat, reducing model
capacity as a confounding factor.

Let $b$ denote the DEM bottleneck feature and $A$ the pooled auxiliary
feature. We evaluate three scale-only variants: \emph{GlobalGain}, which
applies a per-channel global scale $b\odot g$ with
$g=1+\epsilon\sigma(\cdot)$; \emph{SpatialOnlyGain}, which applies a
single channel-shared spatial scale; and \emph{SignedGain}, which uses a
signed per-channel scale $g=1+\epsilon\tanh(\cdot)$, with
$\epsilon=0.1$. We also evaluate an additive-only variant, \emph{Add},
which applies $b+\beta$, and a non-modulatory fusion variant,
\emph{DualBranch-Concat}, which concatenates the DEM and auxiliary
bottlenecks followed by a $1\times1$ convolution. Finally, the FiLM variants
apply affine modulation, $b\odot\gamma+\beta$, using either a bounded scale
$\gamma=1+\tanh(z_\gamma)$ (\emph{TanhFiLM}) or a linear scale
$\gamma=1+z_\gamma$ (\emph{LinearFiLM}).

The scale-only variants provide limited improvement, and SpatialOnlyGain
does not improve on the DEM-only baseline under the random split. Additive
shifting and affine modulation are more effective, indicating that the
auxiliary branch is most useful when it can adjust the DEM bottleneck through
an offset term as well as, or instead of, pure scaling. LinearFiLM achieves the
lowest RMSE under both evaluation protocols and is therefore used as the
default DualBranch-FiLM operator in the main experiments
(Table~\ref{tab:capacity_matched}).

{
\begin{table}[t]\centering
\caption{Modulation-operator ablation (DEM\,+\,AE). The DualBranch variants share the same DEM-centric U-Net backbone and differ only in the bottleneck operator that integrates the auxiliary features; the DEM-only residual (no auxiliary) and NaiveConcat (early input-level fusion) are included as reference points. All configurations are capacity-matched (parameter counts within $\pm$1.43\%; FLOPs at a 256$\times$256 input). RMSE (m) is the random-split value and the LOEO macro mean. Bold marks the proposed configuration.}

\label{tab:capacity_matched}
\small
\setlength{\tabcolsep}{5pt}
\resizebox{\textwidth}{!}{%
\begin{tabular}{lcccc}
\toprule
Configuration & \#Params (M) & FLOPs (G) & RMSE (random) & RMSE (LOEO) \\
\midrule
DEM-only residual (no auxiliary) & 1.944 & 3.030 & 2.46 & 3.53 \\
NaiveConcat (early fusion) & 1.953 & 3.634 & 2.45 & 3.04 \\
DualBranch-SpatialOnlyGain & 1.944 & 3.034 & 2.53 & 3.05 \\
DualBranch-GlobalGain & 1.952 & 3.034 & 2.27 & 2.99 \\
DualBranch-SignedGain & 1.952 & 3.036 & 2.00 & 2.91 \\
DualBranch-Add & 1.952 & 3.036 & 2.01 & 2.74 \\
DualBranch-Concat & 1.985 & 3.044 & 2.00 & 2.76 \\
DualBranch-TanhFiLM & 1.960 & 3.038 & 1.98 & 2.66 \\
\textbf{DualBranch-FiLM (LinearFiLM)} & \textbf{1.960} & \textbf{3.038} & \textbf{1.95} & \textbf{2.61} \\
\bottomrule
\end{tabular}}
\end{table}
}

\subsubsection{Fusion architecture specifications}
Tables~\ref{tab:app_fusion_arch_naiveconcat}--\ref{tab:app_fusion_arch_dualbranch} provide layer-by-layer specifications
for the fusion designs (NaiveConcat, DualBranch-FiLM, and the DualBranch-Concat control) summarized conceptually in Fig.~\ref{fig:fusion_arch}.

All models use the same U-Net depth (4 downsamplings) with \texttt{base\_ch}=16 and a residual output head.
A \texttt{conv\_block} denotes two repetitions of (3$\times$3 Conv + BN + ReLU) with stride 1 and padding 1.
In NaiveConcat, the input channel count is $in\_ch = 1 + k$ (DEM + auxiliary stacked channel-wise). The DEM-only baseline uses the same U-Net backbone with $in\_ch=1$ (no auxiliary channels).
In DualBranch-FiLM, the DEM branch uses 1 input channel and the auxiliary branch (with $k$ channels) produces affine FiLM parameters---a channel-wise scale $\gamma$ and shift $\beta$---at the bottleneck resolution via AdaptiveAvgPool followed by two identity-initialized (zero-init) $1{\times}1$ Convs, applied as $\mathrm{DEM}\odot\gamma+\beta$ with $\gamma=1+z$ (unbounded, no $\varepsilon$ clipping).

\begin{table}[h!]
\centering
\caption{Detailed fusion architecture: \textit{NaiveConcat} (early fusion).
All modalities are concatenated channel-wise at input ($in\_ch = 1 + k$) and processed by a standard U-Net.
A \texttt{conv\_block} is (3$\times$3 Conv + BN + ReLU)$\times$2.}
\label{tab:app_fusion_arch_naiveconcat}
\scriptsize
\setlength{\tabcolsep}{3pt}
\renewcommand{\arraystretch}{1.08}
\begin{tabular}{>{\RaggedRight\arraybackslash}p{0.33\textwidth}ccc}
\toprule
Layer / Stage & Kernel / Stride & Channels (in $\rightarrow$ out) & Output size (H$\times$W) \\
\midrule
Input patch & -- & $in\_ch$ & $256\times256$ \\
Enc block 1 (\texttt{conv\_block}) & $3\times3\,/\,1$ & $in\_ch \rightarrow 16$ & $256\times256$ \\
Max pooling & $2\times2\,/\,2$ & $16 \rightarrow 16$ & $128\times128$ \\
Enc block 2 (\texttt{conv\_block}) & $3\times3\,/\,1$ & $16 \rightarrow 32$ & $128\times128$ \\
Max pooling & $2\times2\,/\,2$ & $32 \rightarrow 32$ & $64\times64$ \\
Enc block 3 (\texttt{conv\_block}) & $3\times3\,/\,1$ & $32 \rightarrow 64$ & $64\times64$ \\
Max pooling & $2\times2\,/\,2$ & $64 \rightarrow 64$ & $32\times32$ \\
Enc block 4 (\texttt{conv\_block}) & $3\times3\,/\,1$ & $64 \rightarrow 128$ & $32\times32$ \\
Max pooling & $2\times2\,/\,2$ & $128 \rightarrow 128$ & $16\times16$ \\
Bottleneck (\texttt{conv\_block}) & $3\times3\,/\,1$ & $128 \rightarrow 256$ & $16\times16$ \\
\midrule
Upsample 4 (Transposed conv) & $2\times2\,/\,2$ & $256 \rightarrow 128$ & $32\times32$ \\
Skip concat + Dec block 4 (\texttt{conv\_block}) & $3\times3\,/\,1$ & $(128+128)\rightarrow128$ & $32\times32$ \\
Upsample 3 (Transposed conv) & $2\times2\,/\,2$ & $128 \rightarrow 64$ & $64\times64$ \\
Skip concat + Dec block 3 (\texttt{conv\_block}) & $3\times3\,/\,1$ & $(64+64)\rightarrow64$ & $64\times64$ \\
Upsample 2 (Transposed conv) & $2\times2\,/\,2$ & $64 \rightarrow 32$ & $128\times128$ \\
Skip concat + Dec block 2 (\texttt{conv\_block}) & $3\times3\,/\,1$ & $(32+32)\rightarrow32$ & $128\times128$ \\
Upsample 1 (Transposed conv) & $2\times2\,/\,2$ & $32 \rightarrow 16$ & $256\times256$ \\
Skip concat + Dec block 1 (\texttt{conv\_block}) & $3\times3\,/\,1$ & $(16+16)\rightarrow16$ & $256\times256$ \\
Output head (Conv) & $1\times1\,/\,1$ & $16 \rightarrow 1$ & $256\times256$ \\
\bottomrule
\end{tabular}
\end{table}

{

\begin{table*}[h!]
\centering
\caption{Detailed fusion architecture: \textit{DualBranch-FiLM}
(DEM-centric conditioning). The DEM branch provides the primary
encoder--decoder, including skip connections. Auxiliary inputs are mapped
to bottleneck-resolution LinearFiLM parameters---a channel-wise scale
$\gamma$ and shift $\beta$---and applied to the DEM bottleneck input as
$b\odot\gamma+\beta$. The $\gamma$ and $\beta$ heads are zero-initialized,
so the modulation is initially the identity transform:
$z_\gamma=0$, $z_\beta=0$, $\gamma=1$, and $\beta=0$. The scale is linear
and unbounded, $\gamma=1+z_\gamma$, with no $\varepsilon$ clipping.
Panel (c) specifies the DualBranch-Concat control, which shares the same
dual-encoder backbone and differs only in the bottleneck fusion operation.}
\label{tab:app_fusion_arch_dualbranch}
\scriptsize
\setlength{\tabcolsep}{5pt}
\renewcommand{\arraystretch}{1.08}

\begin{minipage}[h!]{\textwidth}
\centering
\textbf{(a) DEM branch (U-Net with bottleneck modulation)}\\[2pt]
\resizebox{\textwidth}{!}{%
\begin{tabular}{lccc}
\toprule
Layer / Stage & Kernel / Stride & Channels (in $\rightarrow$ out) & Output size (H$\times$W) \\
\midrule
Input DEM & -- & $1$ & $256\times256$ \\
Enc block 1 (\texttt{conv\_block}) & $3\times3\,/\,1$ & $1 \rightarrow 16$ & $256\times256$ \\
Max pooling & $2\times2\,/\,2$ & $16 \rightarrow 16$ & $128\times128$ \\
Enc block 2 (\texttt{conv\_block}) & $3\times3\,/\,1$ & $16 \rightarrow 32$ & $128\times128$ \\
Max pooling & $2\times2\,/\,2$ & $32 \rightarrow 32$ & $64\times64$ \\
Enc block 3 (\texttt{conv\_block}) & $3\times3\,/\,1$ & $32 \rightarrow 64$ & $64\times64$ \\
Max pooling & $2\times2\,/\,2$ & $64 \rightarrow 64$ & $32\times32$ \\
Enc block 4 (\texttt{conv\_block}) & $3\times3\,/\,1$ & $64 \rightarrow 128$ & $32\times32$ \\
Max pooling (DEM bottleneck input) & $2\times2\,/\,2$ & $128 \rightarrow 128$ & $16\times16$ \\
\textbf{Bottleneck modulated (DEM $\odot\,\gamma+\beta$)} & element-wise & $128 \rightarrow 128$ & $16\times16$ \\
Bottleneck (\texttt{conv\_block}) & $3\times3\,/\,1$ & $128 \rightarrow 256$ & $16\times16$ \\
\midrule
Upsample 4 (Transposed conv) & $2\times2\,/\,2$ & $256 \rightarrow 128$ & $32\times32$ \\
Skip concat + Dec block 4 (\texttt{conv\_block}) & $3\times3\,/\,1$ & $(128+128)\rightarrow128$ & $32\times32$ \\
Upsample 3 (Transposed conv) & $2\times2\,/\,2$ & $128 \rightarrow 64$ & $64\times64$ \\
Skip concat + Dec block 3 (\texttt{conv\_block}) & $3\times3\,/\,1$ & $(64+64)\rightarrow64$ & $64\times64$ \\
Upsample 2 (Transposed conv) & $2\times2\,/\,2$ & $64 \rightarrow 32$ & $128\times128$ \\
Skip concat + Dec block 2 (\texttt{conv\_block}) & $3\times3\,/\,1$ & $(32+32)\rightarrow32$ & $128\times128$ \\
Upsample 1 (Transposed conv) & $2\times2\,/\,2$ & $32 \rightarrow 16$ & $256\times256$ \\
Skip concat + Dec block 1 (\texttt{conv\_block}) & $3\times3\,/\,1$ & $(16+16)\rightarrow16$ & $256\times256$ \\
Output head (Conv) & $1\times1\,/\,1$ & $16 \rightarrow 1$ & $256\times256$ \\
\bottomrule
\end{tabular}
}
\end{minipage}

\par\medskip

\begin{minipage}[h!]{\textwidth}
\centering
\textbf{(b) Auxiliary modulator for LinearFiLM}\\[2pt]
\begin{tabular}{lccc}
\toprule
Layer / Stage & Kernel / Stride & Channels (in $\rightarrow$ out) & Output size (H$\times$W) \\
\midrule
Input AUX & -- & $k$ & $256\times256$ \\
Adaptive avg pool & -- & $k \rightarrow k$ & $16\times16$ \\
$1\times1$ Conv ($\gamma$ head, zero-init) & $1\times1\,/\,1$ & $k \rightarrow 128$ & $16\times16$ \\
$1\times1$ Conv ($\beta$ head, zero-init) & $1\times1\,/\,1$ & $k \rightarrow 128$ & $16\times16$ \\
FiLM apply ($\mathrm{DEM}\odot\gamma+\beta,\ \gamma{=}1{+}z$) & -- & $128 \rightarrow 128$ & $16\times16$ \\
\bottomrule
\end{tabular}
\end{minipage}

\par\medskip

\begin{minipage}[h!]{\textwidth}
\centering
\textbf{(c) DualBranch-Concat fusion block (bottleneck channel concatenation)}\\[2pt]
\begin{tabular}{lccc}
\toprule
Layer / Stage & Kernel / Stride & Channels (in $\rightarrow$ out) & Output size (H$\times$W) \\
\midrule
Input AUX & -- & $k$ & $256\times256$ \\
Adaptive avg pool & -- & $k \rightarrow k$ & $16\times16$ \\
$1\times1$ Conv + BN + ReLU (aux projection) & $1\times1\,/\,1$ & $k \rightarrow 128$ & $16\times16$ \\
Channel concat (DEM bottleneck, aux) & -- & $(128+128) \rightarrow 256$ & $16\times16$ \\
$1\times1$ Conv + BN + ReLU (fuse) & $1\times1\,/\,1$ & $256 \rightarrow 128$ & $16\times16$ \\
\bottomrule
\end{tabular}\\[2pt]
\scriptsize The DEM branch and decoder are identical to (a); the ``Bottleneck modulated'' row of (a) is replaced by the concatenation--fusion operations above.
\end{minipage}

\end{table*}

}
\clearpage
\subsection{Ecoregion-level error context and within-region cross-validation}
\label{app:within_region_cv}
\begin{figure}[t]
\centering
\includegraphics[width=\linewidth]{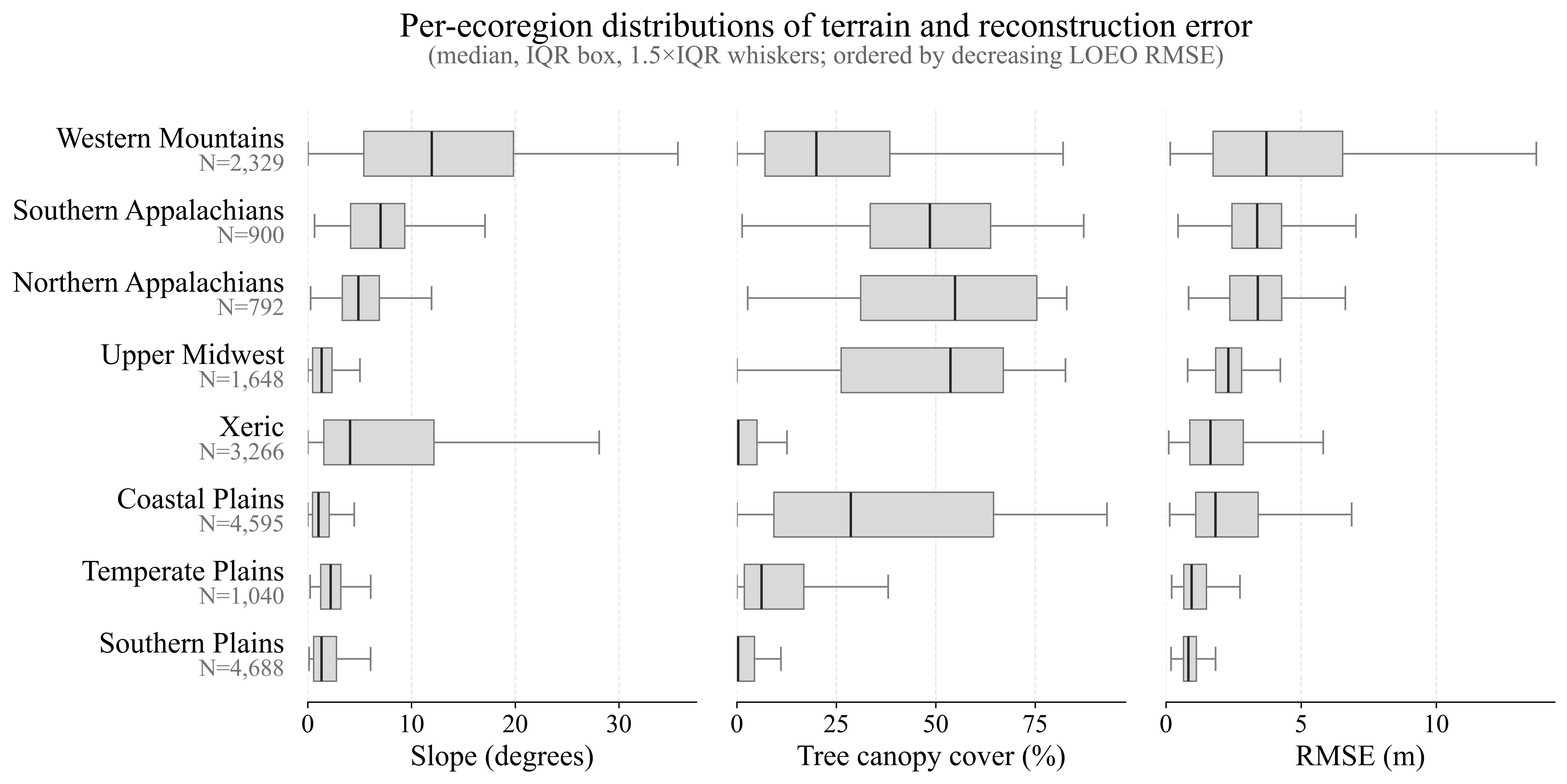}
\caption{Per-ecoregion distributions of slope, tree canopy cover, and per-patch RMSE (DualBranch-FiLM, DEM+AE) under the leave-one-ecoregion-out (LOEO) protocol, for the eight NARS Level-1 ecoregion groups (ordered by decreasing LOEO RMSE). Slope and tree canopy cover are patch-wise means over the valid 3DEP pixels of each $256\times256$ patch. Boxes show the median and interquartile range; whiskers span $1.5\times$IQR; $N$ is the number of held-out patches per ecoregion. This diagnostic provides terrain and vegetation context for interpreting regional LOEO error differences.}
\label{fig:ecoregion_distributions}
\end{figure}

{
This appendix provides supplementary diagnostics for the ecoregion-level
LOEO analysis in Section~\ref{subsec:results_rq2_transfer}.

Tables~\ref{tab:app_within_region_na} and
\ref{tab:app_within_region_wm} report within-region leave-one-AOI-out
cross-validation results for two selected cases: Northern Appalachians, the
only LOEO holdout where S1+S2 outperforms AlphaEarth, and Western
Mountains, the highest-error LOEO holdout. Fig.~\ref{fig:ecoregion_distributions}
provides broader ecoregion-level context by comparing distributions of slope,
tree canopy cover, and per-patch RMSE for the DualBranch-FiLM(DEM+AE)
model under the LOEO protocol.

Within each selected ecoregion, DualBranch-FiLM was trained on all but one AOI and evaluated on the held-out AOI, using identical folds and the same fixed seed for AlphaEarth and S1+S2 conditioning. In contrast to LOEO, where the entire target ecoregion is excluded from training, this within-region setup uses other AOIs from the same ecoregion for training. The resulting RMSE values should therefore be interpreted as within-region diagnostic results, not as estimates of full cross-ecoregion transfer. The paired comparison between AlphaEarth and S1+S2 remains controlled, because both auxiliary configurations are evaluated on identical folds.

\begin{table}[h!]\centering
\caption{Northern Appalachians within-region leave-one-AOI-out cross-validation (DualBranch-FiLM): per-AOI RMSE (m) under AlphaEarth (DEM+AE) versus Sentinel-1/2 (DEM+S1+S2) conditioning. AlphaEarth attains lower error in all four AOIs (bold).}
\label{tab:app_within_region_na}
\begin{tabular}{lcc}
\toprule
Held-out AOI & DEM+AE & DEM+S1+S2 \\
\midrule
NY\_CayugaOswego\_A1 & \textbf{2.45} & 2.51 \\
NY\_CayugaOswego\_A2 & \textbf{2.50} & 2.60 \\
NY\_FEMA\_R2\_NE\_A1 & \textbf{3.18} & 3.58 \\
NY\_FEMA\_R2\_NE\_A2 & \textbf{3.05} & 3.68 \\
\midrule
Macro mean & \textbf{2.80} & 3.09 \\
\bottomrule
\end{tabular}
\end{table}

{
\begin{table}[h!]\centering
\caption{Western Mountains within-region leave-one-AOI-out cross-validation (DualBranch-FiLM): per-AOI RMSE (m) under AlphaEarth (DEM+AE) versus Sentinel-1/2 (DEM+S1+S2) conditioning. AlphaEarth attains lower error in 11 of the 13 AOIs; bold indicates the lower RMSE in each row.}
\label{tab:app_within_region_wm}
\begin{tabular}{lcc}
\toprule
Held-out AOI & DEM+AE & DEM+S1+S2 \\
\midrule
AZ\_VerdeKaibab\_B1\_B2\_A1 & \textbf{2.20} & 2.33 \\
AZ\_VerdeKaibab\_B1\_TL\_A1 & \textbf{5.24} & 5.67 \\
AZ\_VerdeKaibab\_B2\_A1 & \textbf{1.08} & 1.54 \\
AZ\_VerdeKaibab\_B2\_A2 & \textbf{3.12} & 3.36 \\
CA\_Klamath\_Topography\_A1 & \textbf{3.51} & 3.73 \\
CA\_Klamath\_Topography\_A2 & \textbf{9.69} & 11.70 \\
CA\_SoCal\_Wildfires\_B2\_A1 & 5.39 & \textbf{5.30} \\
ID\_FEMAHQ\_A2 & \textbf{7.35} & 7.46 \\
OR\_HarneyCounty\_A1 & 1.82 & \textbf{1.77} \\
UT\_FEMAHQ\_B2\_QL1\_A1 & \textbf{2.73} & 2.99 \\
UT\_Southern\_B1\_A1 & \textbf{2.30} & 3.37 \\
WA\_Olympic\_Peninsula\_C2\_A1 & \textbf{6.77} & 9.02 \\
WA\_Olympic\_Peninsula\_C2\_A2 & \textbf{5.28} & 7.47 \\
\midrule
Macro mean & \textbf{4.34} & 5.05 \\
\bottomrule
\end{tabular}
\end{table}
}
}

\clearpage
\subsection{Complementary LOEO elevation-error diagnostics}
\label{app:loeo_extended_metrics}

Table~\ref{tab:app_loeo_extended_metrics} reports per-holdout MAE, ME, and LE90 for the same LOEO runs summarized by RMSE in Table~\ref{tab:results_loeo_holdout_rmse}.

\begin{table}[h!]
\centering
\caption{LOEO per-holdout complementary elevation-error diagnostics (m).
RMSE is reported in Table~\ref{tab:results_loeo_holdout_rmse}; this table reports MAE, ME, and LE90 for the same held-out ecoregions and model configurations.
Bold indicates the lowest value within each MAE and LE90 row.
ME rows are not bolded: values closer to zero indicate smaller net signed bias, but because positive and negative errors can offset one another, ME is reported as a signed diagnostic rather than a ranking criterion.
The \emph{Average} row reports the unweighted macro mean across the eight holdouts.}
\label{tab:app_loeo_extended_metrics}
\footnotesize
\setlength{\tabcolsep}{4pt}
\resizebox{\textwidth}{!}{%
{\renewcommand{\arraystretch}{1.08}%
\begin{tabular}{l l c c c c c}
\toprule
Held-out ecoregion (LOEO) & Metric & \shortstack{Upsampled\\DEM baseline} & \shortstack{DEM-only\\residual} & \shortstack{DualBranch-FiLM\\(DEM+S1+S2)} & \shortstack{DualBranch-FiLM\\(DEM+AE)} & \shortstack{DualBranch-FiLM\\(DEM+S1+S2+AE)} \\
\midrule
Coastal Plains & MAE & 5.199 & 3.077 & 2.279 & \textbf{1.873} & 1.903 \\
 & ME & 5.110 & 2.801 & 1.966 & 1.402 & 1.247 \\
 & LE90 & 9.799 & 5.669 & 4.570 & \textbf{3.778} & 3.935 \\
\addlinespace[3pt]
Northern Appalachians & MAE & 7.058 & 2.903 & \textbf{2.351} & 2.691 & 2.652 \\
 & ME & 6.869 & 2.014 & 0.397 & 2.208 & 1.938 \\
 & LE90 & 13.163 & 6.196 & \textbf{5.054} & 5.298 & 5.387 \\
\addlinespace[3pt]
Southern Appalachians & MAE & 6.999 & 3.697 & 3.446 & 2.512 & \textbf{2.417} \\
 & ME & 6.846 & 0.652 & 0.258 & 0.948 & 0.283 \\
 & LE90 & 14.487 & 8.191 & 7.694 & 5.804 & \textbf{5.534} \\
\addlinespace[3pt]
Southern Plains & MAE & 1.096 & 1.401 & 1.100 & 0.749 & \textbf{0.633} \\
 & ME & 0.849 & 1.141 & 0.843 & 0.268 & 0.308 \\
 & LE90 & 2.040 & 2.181 & 1.811 & 1.426 & \textbf{1.243} \\
\addlinespace[3pt]
Temperate Plains & MAE & 1.800 & 1.109 & 1.059 & \textbf{0.758} & 0.807 \\
 & ME & 1.317 & $-$0.246 & $-$0.118 & $-$0.063 & $-$0.029 \\
 & LE90 & 5.133 & 2.496 & 2.353 & \textbf{1.741} & 1.882 \\
\addlinespace[3pt]
Upper Midwest & MAE & 6.028 & 2.596 & 2.679 & 2.051 & \textbf{1.911} \\
 & ME & 4.693 & $-$0.120 & 0.216 & $-$0.827 & $-$0.556 \\
 & LE90 & 10.944 & 4.736 & 4.942 & 3.594 & \textbf{3.499} \\
\addlinespace[3pt]
Western Mountains & MAE & 5.476 & 5.096 & 4.268 & 3.556 & \textbf{3.421} \\
 & ME & 2.782 & 1.239 & 0.047 & 0.705 & $-$0.026 \\
 & LE90 & 11.183 & 10.384 & 8.778 & 7.394 & \textbf{7.133} \\
\addlinespace[3pt]
Xeric & MAE & 2.276 & 2.231 & 2.119 & \textbf{1.664} & 1.876 \\
 & ME & $-$0.483 & $-$0.859 & $-$0.751 & $-$0.446 & $-$0.543 \\
 & LE90 & 4.607 & 4.329 & 4.135 & \textbf{3.449} & 3.935 \\
\midrule
Average & MAE & 4.491 & 2.764 & 2.413 & 1.982 & 1.952 \\
 & ME & 3.498 & 0.828 & 0.357 & 0.524 & 0.328 \\
 & LE90 & 8.919 & 5.523 & 4.917 & 4.061 & 4.069 \\
\bottomrule
\end{tabular}}}
\end{table}

\clearpage
\subsection{Complete terrain-derivative results}
\label{app:terrain_derivatives}

Table~\ref{tab:app_terrain_deriv_A3} reports the complete terrain-derivative results for all evaluated configurations; the main comparison is discussed in Section~\ref{subsec:results_terrain_derivatives}.

{

\begin{table*}[h!]
\centering
\caption{Terrain-derivative errors under the random split and LOEO.
Random-split metrics are computed over the fixed held-out AOI test set ($N=3927$ patches).
LOEO results are reported as macro mean $\pm$ sample standard deviation across eight held-out ecoregions.
Bold indicates the best (lowest) value within each panel among the listed models (based on unrounded metrics; apparent ties may occur after rounding).}
\label{tab:app_terrain_deriv_A3}
{\scriptsize
\setlength{\tabcolsep}{5pt}
\renewcommand{\arraystretch}{1.08}

\begin{subtable}[h!]{\textwidth}
\centering
\caption{Random split ($N=3927$).}
\begin{tabular}{>{\RaggedRight\arraybackslash}p{0.46\linewidth}cccc}
\toprule
Model & \shortstack{RMSE\\(Slope)} & \shortstack{RMSE\\(Curv.)} & \shortstack{MAE\\(Grad.)} & \shortstack{MAE\\(Aspect)} \\
\midrule
Upsampled DEM baseline & 0.153 & 0.0288 & 3.62 & 0.952 \\
DEM-only residual & 0.135 & 0.0274 & 2.72 & 0.887 \\
\addlinespace[3pt]
NaiveConcat(DEM+S1+S2) & 0.145 & 0.0291 & 3.51 & 1.002 \\
NaiveConcat(DEM+AE) & 0.144 & 0.0290 & 3.44 & 0.988 \\
NaiveConcat(DEM+S1+S2+AE) & 0.143 & 0.0283 & 3.33 & 0.972 \\
\addlinespace[3pt]
DualBranch-Concat(DEM+S1+S2) & 0.133 & 0.0268 & 2.66 & 0.874 \\
DualBranch-Concat(DEM+AE) & 0.131 & 0.0267 & 2.54 & 0.844 \\
DualBranch-Concat(DEM+S1+S2+AE) & 0.133 & 0.0270 & 2.65 & 0.881 \\
\addlinespace[3pt]
DualBranch-FiLM(DEM+S1+S2) & 0.134 & 0.0270 & 2.73 & 0.874 \\
DualBranch-FiLM(DEM+AE) & \textbf{0.131} & \textbf{0.0264} & \textbf{2.53} & \textbf{0.843} \\
DualBranch-FiLM(DEM+S1+S2+AE) & 0.132 & 0.0266 & 2.55 & 0.852 \\
\bottomrule
\end{tabular}
\end{subtable}

\vspace{6pt}

\begin{subtable}[h!]{\textwidth}
\centering
\caption{LOEO macro mean $\pm$ sample std (8 holdouts).}
\setlength{\tabcolsep}{4pt}
\begin{tabular}{>{\RaggedRight\arraybackslash}p{0.46\linewidth}cccc}
\toprule
Model & \shortstack{RMSE\\(Slope)} & \shortstack{RMSE\\(Curv.)} & \shortstack{MAE\\(Grad.)} & \shortstack{MAE\\(Aspect)} \\
\midrule
Upsampled DEM baseline & 0.166 $\pm$ 0.085 & 0.0311 $\pm$ 0.0174 & 4.23 $\pm$ 1.66 & 0.847 $\pm$ 0.284 \\
DEM-only residual & 0.151 $\pm$ 0.101 & 0.0319 $\pm$ 0.0241 & 3.65 $\pm$ 2.45 & 0.813 $\pm$ 0.249 \\
\addlinespace[3pt]
NaiveConcat(DEM+S1+S2) & 0.157 $\pm$ 0.089 & 0.0318 $\pm$ 0.0179 & 4.15 $\pm$ 1.60 & 0.889 $\pm$ 0.272 \\
NaiveConcat(DEM+AE) & 0.153 $\pm$ 0.090 & 0.0307 $\pm$ 0.0179 & 3.87 $\pm$ 1.55 & 0.861 $\pm$ 0.289 \\
NaiveConcat(DEM+S1+S2+AE) & 0.153 $\pm$ 0.089 & 0.0308 $\pm$ 0.0178 & 3.89 $\pm$ 1.54 & 0.852 $\pm$ 0.292 \\
\addlinespace[3pt]
DualBranch-Concat(DEM+S1+S2) & 0.146 $\pm$ 0.092 & 0.0293 $\pm$ 0.0180 & 3.28 $\pm$ 1.65 & 0.764 $\pm$ 0.282 \\
DualBranch-Concat(DEM+AE) & 0.144 $\pm$ 0.094 & 0.0294 $\pm$ 0.0192 & 3.20 $\pm$ 1.71 & 0.750 $\pm$ 0.275 \\
DualBranch-Concat(DEM+S1+S2+AE) & 0.143 $\pm$ 0.093 & 0.0288 $\pm$ 0.0189 & 3.16 $\pm$ 1.65 & 0.740 $\pm$ 0.275 \\
\addlinespace[3pt]
DualBranch-FiLM(DEM+S1+S2) & 0.146 $\pm$ 0.093 & 0.0291 $\pm$ 0.0184 & 3.28 $\pm$ 1.75 & 0.761 $\pm$ 0.274 \\
DualBranch-FiLM(DEM+AE) & \textbf{0.141 $\pm$ 0.092} & \textbf{0.0281 $\pm$ 0.0183} & \textbf{3.00 $\pm$ 1.59} & \textbf{0.718 $\pm$ 0.278} \\
DualBranch-FiLM(DEM+S1+S2+AE) & 0.142 $\pm$ 0.093 & 0.0286 $\pm$ 0.0184 & 3.08 $\pm$ 1.61 & 0.733 $\pm$ 0.281 \\
\bottomrule
\end{tabular}
\end{subtable}
}
\end{table*}

}

\begin{landscape}
{
\begin{figure}[p]
\centering
\includegraphics[width=\linewidth,keepaspectratio]{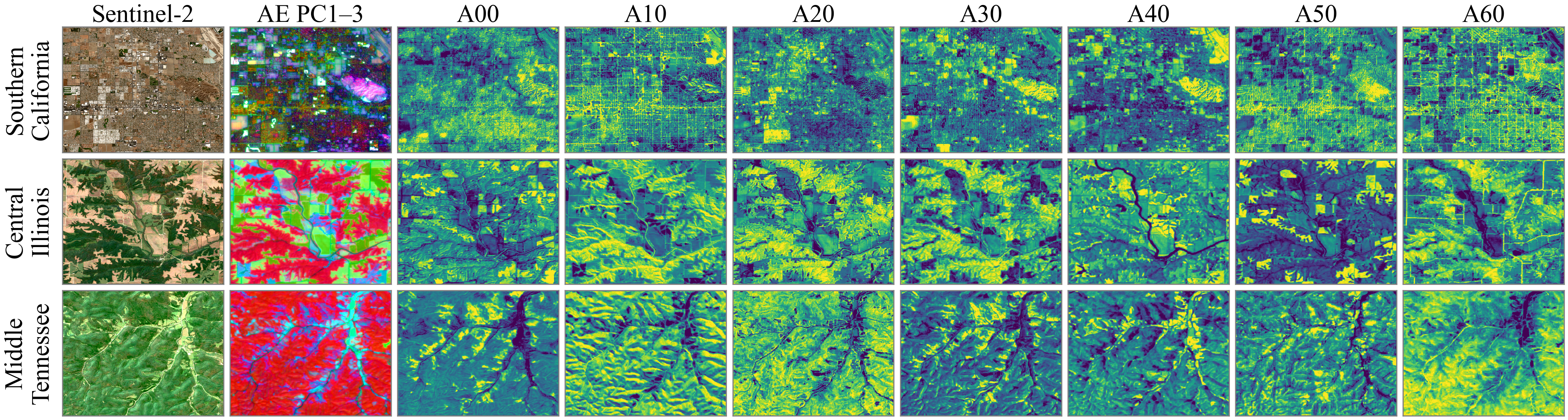}
\caption{\rev{Visualization of AlphaEarth embeddings at the three sites used in
Figs.~\ref{fig:qual_error_maps}--\ref{fig:qual_error_maps_c}: Southern California
(Xeric), Central Illinois (Temperate Plains), and Middle Tennessee (Southern
Appalachians). Each row shows the same $9\times7$\,km area as the corresponding
qualitative-comparison window in Figs.~\ref{fig:qual_error_maps}--\ref{fig:qual_error_maps_c}. From left to right, the panels show
the Sentinel-2 true-color composite, a false-color composite of the first three
principal components of the AlphaEarth embedding, and seven AlphaEarth bands
(A00, A10, A20, A30, A40, A50, A60). The displayed embedding bands exhibit
spatially coherent but distinct patterns, highlighting different landscape
structures and contrasts. Each band is a latent dimension of the full
64-dimensional embedding, with no predefined thematic interpretation.}}
\label{fig:ae_layers}
\end{figure}
}
\end{landscape}

\end{document}